\documentclass{article}

\PassOptionsToPackage{numbers, compress}{natbib}

\usepackage[main,final]{neurips_2026}

\usepackage[utf8]{inputenc} 
\usepackage[T1]{fontenc}    
\usepackage{hyperref}       
\usepackage{url}            
\usepackage{booktabs}       
\usepackage{amsfonts}       
\usepackage{nicefrac}       
\usepackage{microtype}      
\usepackage{xcolor}         
\usepackage{amsmath,amssymb,amsthm}
\usepackage{algorithm}
\usepackage[noend]{algpseudocode}
\usepackage{geometry}
\usepackage{graphicx}
\usepackage{cleveref}

\newtheorem{theorem}{Theorem}
\newtheorem{assumption}{Assumption}
\newtheorem{lemma}{Lemma}

\newtheorem{definition}{Definition}
\newtheorem{corollary}{Corollary}

\newtheorem{remark}{Remark}

\newcommand{\vPi}{\mathbf \Pi}
\newcommand{\vSigma}{\boldsymbol \Sigma}

\newcommand{\mk}{m_r}
\newcommand{\vh}{ h}
\newcommand{\vx}{ X}
\newcommand{\vy}{ Y}
\newcommand{\vO}{ \mathbf O}
\newcommand{\vN}{ \mathbf N}

\newcommand{\vz}{ Z}
\newcommand{\vZ}{ \mathbf Z}

\newcommand{\vX}{ \mathbf X}
\newcommand{\vY}{ \mathbf Y}

\newcommand{\vxi}{{\xi}}
\newcommand{\vu}{ U}
\newcommand{\vv}{ V}

\newcommand{\vM}{\mathbf M}
\newcommand{\vid}{\mathbf I}

\newcommand{\R}{\mathbb{R}}

\newcommand{\E}{\mathbb{E}}

\newcommand{\Vol}{\textup{Vol}}
\newcommand{\Per}{\textup{Per}}

\usepackage{xcolor}
\definecolor{burntorange}{rgb}{0.8, 0.33, 0.0}

\newcommand{\0}{\mathbb{0}}

\newcommand{\ba}[1]{\begin{align}#1\end{align}}

\usepackage{algorithm}

\newcommand{\MMD}{\mathrm{MMD}}

\newcommand{\Khat}{\widehat{K}}

\hypersetup{
    colorlinks=true,
    linkcolor=blue,
    citecolor=blue,
    urlcolor=blue
}

\title{Minimax-Optimal Kernel Two-sample Testing in Sub-quadratic Time}

\author{%
    Ikjun Choi \\
  Department of Statistics and Data Sciences\\
  University of Texas at Austin\\
  \texttt{ikjunchoi@utexas.edu} \\
  \And
  Shourya Pandey \\
  Department of Computer Science \\
  University of Texas at Austin \\
  \texttt{shouryap@utexas.edu} \\
  \And
  Purnamrita Sarkar \\
  Department of Statistics and Data Sciences \\
  University of Texas at Austin \\
  \texttt{purna.sarkar@austin.utexas.edu} \\
}

\begin{document}

\maketitle
\begin{abstract}
Kernel two-sample tests based on Maximum Mean Discrepancy (MMD) are widely used, but the standard quadratic time MMD statistic requires evaluating $\Theta(N^2)$ kernel pairs where $N$ is the pooled sample size. Several subquadratic-time approximated MMD tests have been proposed to alleviate this issue, but the existing methods either compromise the test power or assume additional distributional constraints to achieve power comparable to the quadratic-time MMD test. 

Motivated by this gap, we propose a subquadratic-time computational method to approximate the MMD test, achieving minimax rate-optimal power with minimal distributional assumptions. Building on ideas in fast kernel density estimation and exponentially convergent trapezoidal rule in numerical analysis, our approximation reduces all-pairs kernel summation to fast Fenwick-tree prefix-sum queries.

For fixed dimension, this yields subquadratic-time algorithms for product kernels on $\mathbb R^d$ constructed from common characteristic kernels, including Laplace, Mat\'ern, Gaussian, and inverse multiquadric kernels. The approximation error is controlled tightly enough to have the same power as the minimax-optimal quadratic-time unapproximated MMD test.  The same implementation remains subquadratic for the dimension $d=o(\log N/\log\log N)$, and can be paired with dimensionality-reduction algorithms when the signal is low-dimensional.
\end{abstract}

\section{Introduction}
Kernel two-sample testing \citep{gretton2009fast, gretton2012kernel} is a central nonparametric tool for deciding whether two samples come from the same distribution. Given samples
$X_1,\ldots,X_n\sim P$ and $Y_1,\ldots,Y_m\sim Q$, kernel tests based on the maximum mean discrepancy (MMD) compare the kernel mean embeddings of $P$ and $Q$ in a reproducing kernel Hilbert space. When the kernel is characteristic, the MMD is zero if and only if $P=Q$, making MMD tests broadly applicable without explicit density estimation. On top of its flexibility, the MMD test is known to be optimal against smooth alternatives from the perspective of the minimax testing framework \citep{kim2024differentially,li2024optimality,schrab2023mmdaggregated}.

Despite these guarantees, the standard MMD statistic costs \(\Theta(N^2d)\) for \(N=n+m\) samples in \(\mathbb R^d\).  Faster subsampling-based tests have been proposed \citep{gretton2012kernel,schrab2022efficient,yamada2019post,zaremba2013b}, but they either lose testing power or require quadratic time to achieve minimax optimality \citep[Proposition~2]{domingo2023compress}.  Other scalable methods exist \citep{chwialkowski2015fast,kirchler2020two}, but their computation--power tradeoffs are less fully characterized.  Random Fourier features \citep{choi2024computational}, kernel thinning \citep{domingo2023compress,dwivedi2021kernel} and Nystr\"om method \citep{chatalic2022nystrom,chatalic2025scalable} are notable exceptions showing subquadratic minimax optimality, yet under favorable distributional tail, kernel regularity, or spectral-decay assumptions. This leaves the basic question:

\textbf{\textit{Can one retain the minimax-optimal power of the quadratic MMD test while computing the statistic in genuinely subquadratic time under minimal distributional assumptions?}}

We answer this question affirmatively for a broad class of commonly used characteristic kernels. Our starting point is the observation that MMD computation reduces to evaluating a small number of kernel lower-triangular sums.  For kernels with \textit{separable} structure, these sums can be computed without explicitly forming the kernel matrix. 
In one dimension, this viewpoint was used by \citet{bodenham2023efficiently}, who reduce MMD computation to lower-triangular kernel sums. 
Using Fenwick trees \citep{fenwick1994new} and their multidimensional variants \citep{mishra2013new,wang2021near}, our algorithm runs in
\(O((2\log N)^{d}N)\) time and 
memory for fixed $d$, improving substantially over the naive $O(N^2d)$ computation when $N \gg d$. 

To go beyond exactly separable kernels, we introduce an approximation framework based on almost separable kernels. 
The approximation step is based on the exponentially convergent trapezoidal rule for analytic integrands on the real line, a classical principle in numerical approximation theory \citep{trefethen2014exponentially}. 
Consequently, for fixed $d$, products of Laplace, Mat\'ern, Gaussian, and inverse multiquadric kernels on $\mathbb R^d$ admit fast MMD computation with only polylogarithmic overhead in $N$.
The key statistical point is that the approximation error can be made small enough not to affect the testing rate. 

We also extend current lower and upper bounds on the minimax separation rate for two-sample testing to allow $d$ to grow with $n$. Interestingly, our analysis shows that when $d=\Omega(\log N)$, the rate does not go to zero. On the flip side, for $d=o(\log N/\log\log N)$ our Fenwick-tree-based algorithm takes subquadratic time for a broad family of kernels. In this regime, the lower and upper bounds match up to constant factors.

\textbf{Our contributions} can be summarized as follows:

\textbf{1.}$\quad$ We develop a \textit{fast exact algorithm} for MMD computation with orthantwise separable kernels. For product Laplace kernels and related \textit{separable} kernels (see Definition~\ref{def: separable kernel}), the algorithm computes the same quadratic MMD statistic in $O((2\log N)^dN)$ time, rather than $O(N^2d)$ time. 

\textbf{2.}$\quad$ We introduce an approximation framework for characteristic kernels and prove that Gaussian and inverse multiquadric kernels admit \textit{exponentially accurate} separable approximations, while half-integer Mat\'ern and Laplace kernels are exactly finite separable sums. 

\textbf{3.}$\quad$ We prove that the resulting approximated MMD permutation test has non-asymptotic level $\alpha$ and has the \textit{same} minimax separation rate as the \textit{quadratic-time MMD test}. In particular, for fixed dimension, our method achieves minimax-rate optimality in near-linear time for both Sobolev $L_2$ alternatives and MMD-separated alternatives. 

\textbf{4.}$\quad$ We also analyze the \textit{growing-dimensional} regime. The same implementation remains subquadratic when $d=o(\log N/\log\log N)$, and we show how the method can be combined with Principal Component Analysis when the signal lies in a low-dimensional latent subspace.

Taken together, these results show that the quadratic cost of the complete MMD statistic is not intrinsic for many standard kernels. By exploiting kernel structure and classical numerical approximation, one can compute a statistically faithful approximation to the full MMD test in subquadratic time without reducing the test to a weaker statistic. 

Section~\ref{sec:prelim} reviews two-sample testing, MMD, and permutation tests. Section~\ref{sec:fastmmd} develops the fast separable-kernel summation algorithm, Section~\ref{sec:optimality} proves approximation and minimax testing guarantees, Section~\ref{sec:pca} treats dimensionality reduction, and Section~\ref{sec:exps} presents experiments. Due to space constraints, we defer the related work section to Appendix~\ref{app:related}.

\section{Preliminaries}\label{sec:prelim}
\textbf{Notation.}
For $x\in\mathbb R^d$, $x_\ell$ is its $\ell^{th}$ coordinate and
$x\preceq y$ means $x_\ell\le y_\ell$ for all $\ell$.  
For functions, $\|\cdot\|_2$ and $\|\cdot\|_\infty$
denote the $L^2$ norm and essential supremum norm,
respectively. For vectors and matrices, $\|\cdot\|$
denotes the Euclidean norm and operator norm, respectively.
We write $\mathcal S_d^s(\mathcal R)$ for the Sobolev ball
with smoothness $s>0$ and radius $\mathcal R>0$,
defined in Equation \eqref{equation: Sobolev ball}.
Finally, $a_n\lesssim b_n$ means $a_n\le Cb_n$ for a constant independent of
$n$, and $a_n\asymp b_n$ means $a_n\lesssim b_n$ and $b_n\lesssim a_n$.
\subsection{Two-sample testing}\label{section: two sample testing problem}
Assume \(n,m\ge2\). Consider two distributions \(P,Q\) on a domain \(\mathbb S\), with independent
samples \(\mathbf X=\{X_i\}_{i=1}^n\sim P^{\otimes n}\) and
\(\mathbf Y=\{Y_j\}_{j=1}^m\sim Q^{\otimes m}\).  Let
\(\mathcal P(\mathbb S)\) denote the set of pairs of distributions on \(\mathbb S\).
For $\epsilon>0$, a distance $d(\cdot,\cdot)$,
and regularity classes
$\mathcal C_0,\mathcal C_1\subseteq\mathcal P(\mathbb S)$,
define
\(
\mathcal P_0
:=
\{(P,Q)\in\mathcal C_0:P=Q\},
\mathcal P_1(\epsilon)
:=
\{(P,Q)\in\mathcal C_1:d(P,Q)>\epsilon\}.
\)
The two-sample testing problem is the decision problem
\begin{align}\label{equation: two sample testing problem}
    H_0:(P,Q)\in\mathcal P_0
    \qquad\text{vs.}\qquad
    H_1:(P,Q)\in\mathcal P_1(\epsilon).
\end{align}
A test is a function
\(\varphi:\mathbb S^n\times\mathbb S^m\to\{0,1\}\), where
\(\varphi(\mathbf X,\mathbf Y)=1\) means rejecting \(H_0\).  Its type-I error
under \((P,Q)\in\mathcal P_0\) is
\(\mathbb P_{P^{\otimes n}\otimes Q^{\otimes m}}(\varphi=1)\), and its type-II
error under \((P,Q)\in\mathcal P_1(\epsilon)\) is
\(\mathbb P_{P^{\otimes n}\otimes Q^{\otimes m}}(\varphi=0)\). Unless stated
otherwise, we take \(\mathbb S=\mathbb R^d\) and assume balanced samples:
\(n\le m\le Cn\) for a universal constant \(C\ge 1\). In asymptotic statements, $m=m_n$ satisfies the above
balance condition. We suppress the dependence on $(n,m)$
in $\varphi$, $R$, $R^*$, and $\Phi$ when clear from context.

\textbf{Minimax testing framework.} Adopting the minimax testing framework pioneered by \citet{ingster1987minimax}, we characterize how $\varphi$ performs across different scenarios by considering a uniform guarantee for those errors of $\varphi$ over the entire classes $\mathcal P_0$ and $\mathcal P_1(\epsilon)$. For a given level $\alpha \in (0,1)$, we say $\varphi$ is a \textit{level}-$\alpha$ test if $\sup_{(P,Q) \in \mathcal P_0} \mathbb{P}_{P^{\otimes n}\otimes Q^{\otimes m}}[\varphi = 1] \leq \alpha$, and for such a non-asymptotic level-$\alpha$ test $\varphi$, we define the risk function as the worst-case type II error, i.e., $R(\varphi; \epsilon) = \sup_{(P,Q) \in \mathcal P_1(\epsilon)} \mathbb{P}_{P^{\otimes n}\otimes Q^{\otimes m}}[\varphi = 0].$
Then, we define the minimax risk as
\(
    R^*(\epsilon) = \inf_{\varphi\in\Phi(\alpha)} R(\varphi; \epsilon),
\)
where $\Phi(\alpha) = \{\varphi: \sup_{(P,Q) \in \mathcal P_0} \mathbb{P}_{P^{\otimes n}\otimes Q^{\otimes m}}[\varphi = 1] \leq \alpha\}$ is the set of all level-$\alpha$ tests. 
For a given $\beta \in (0,1-\alpha)$, we define the \emph{uniform separation rate} \citep{baraud2002,schrab2023mmdaggregated} $\rho_n(\varphi;\beta,\mathcal C_1)$ of $\varphi$ and the \emph{minimax separation rate} $\epsilon_n^*$:
\begin{align*}
    \rho_n(\varphi;\beta,\mathcal C_1) = \inf\{\epsilon > 0: R(\varphi; \epsilon) \leq \beta\}, \quad \epsilon_n^*(\beta,\mathcal C_0,\mathcal C_1) = \inf\{\epsilon > 0: R^*(\epsilon) \leq \beta\}.
\end{align*}
If a test $\varphi$ satisfies $\rho_n \leq C\epsilon_n^*$ for some constant $C>0$, we say $\varphi$ is \emph{minimax rate optimal}.

\subsection{Maximum Mean Discrepancy}
Given a reproducing kernel Hilbert space (RKHS) $\mathcal H_k$ equipped with a bounded measurable positive definite kernel $k$, the MMD distance \citep{gretton2012kernel} between two distributions $P$ and $Q$ is defined as
$
\MMD(P,Q; k) := \|\mathbb E_{X\sim P}[k(X,\cdot)] - \mathbb E_{Y\sim Q}[k(Y,\cdot)]\|_{\mathcal H_k},
$
as a measure of discrepancy between two distributions $P$ and $Q$. If the kernel $k$ is characteristic \citep{sriperumbudur2010hilbert}, it is known that $\MMD(P,Q; k) = 0$ if and only if $P=Q$. An example of such a kernel is the Gaussian kernel: $k(x,y) = \frac{1}{\lambda\sqrt \pi}\exp(-|x-y|^2/\lambda^2)$ for some bandwidth $\lambda > 0$. This motivates two-sample tests that reject for large estimates of $\MMD^2(P,Q;k)$.
A standard unbiased estimator is
\begin{align*}
    \widehat{\MMD}^2(\mathbf X, \mathbf Y; k) &= \frac{1}{n(n-1)}\sum_{i\neq j} k(X_i, X_j) + \frac{1}{m(m-1)}\sum_{i\neq j} k(Y_i, Y_j) - \frac{2}{nm}\sum_{i,j} k(X_i, Y_j).
\end{align*}
Write $T_k(\mathbf X,\mathbf Y):=\widehat{\MMD}^2(\mathbf X,\mathbf Y;k)$.
Two standard calibration approaches are asymptotic calibration under the null hypothesis and permutation calibration. We adopt the latter to obtain non-asymptotic control of type I error. We use $\varphi$ for a generic test and $\Delta$ for the specific MMD-based tests considered below.

\textbf{Permutation test.} Given samples \(\mathbf X,\mathbf Y\), let \(\mathbf Z=(Z_1,\ldots,Z_{n+m})=(X_1,\ldots,X_n,Y_1,\ldots,Y_m)\). For a permutation \(\pi\), define \(\mathbf X_\pi=(Z_{\pi(1)},\ldots,Z_{\pi(n)})\), \(\mathbf Y_\pi=(Z_{\pi(n+1)},\ldots,Z_{\pi(n+m)})\), and \(T_k^\pi=T_k(\mathbf X_\pi,\mathbf Y_\pi)\). Given \(B\) uniformly sampled permutations, the MMD permutation test is \(\Delta^B_{\alpha}(\mathbf X,\mathbf Y;k)=\mathbf 1\{T_k>q_{1-\alpha,B}\}\), where \(q_{1-\alpha,B}\) is the \(\lceil(1-\alpha)(B+1)\rceil\)-th order statistic of \(\{T_k,T_k^{\pi_1},\ldots,T_k^{\pi_B}\}\). This test is exact level-\(\alpha\) under label exchangeability \citep{hoeffding1952largesample}, and has essentially the same power as the full permutation test once \(B\ge B^*\), where \(B^*\) is independent of \(n,d\) \citep{kim2022minimax,schrab2023mmdaggregated}.

\section{Fast MMD Computation with Separable Kernel}\label{sec:fastmmd}

A naive implementation of the MMD statistic requires $O(N^2d)$ time, which is prohibitive for large data. In this section, we present a fast algorithm for computing the MMD statistic equipped with a separable kernel, which reduces the time complexity to near-linear time $O(N\log^{(d-1)\vee 1} N)$ when $d$ is fixed. A first key observation is that the MMD statistic can be expressed as a kernel lower triangular sum \citep{bodenham2023efficiently}. Note that the estimator above can be rewritten as
\begin{align*}
\widehat{\MMD}^2(\mathbf X, \mathbf Y; k) = \frac{2}{n(n-1)} K_{XX} + \frac{2}{m(m-1)} K_{YY} - \frac{2}{nm} K_{XY},
\end{align*}
where $K_{XX} = \sum_{j< i} k(X_i,X_j)$, $K_{YY} = \sum_{j< i} k(Y_i,Y_j)$ and $K_{XY} = \sum_{i=1}^n \sum_{j=1}^m k(X_i,Y_j)$.
Note that the summands defining $K_{XX}, K_{YY}, K_{XY}$ form the lower triangular part of the kernel matrix of $\mathbf Z$, i.e., $\{k(Z_i,Z_j) : j<i\}$. 
Indeed, note that the lower-triangular sum $K_{ZZ} = \sum_{j<i} k(Z_i,Z_j)$ can be written as  $K_{ZZ} = K_{XX} + K_{YY} + K_{XY}$.
Therefore, we can compute the estimator as $\widehat{\MMD}^2(\mathbf X, \mathbf Y; k) = \frac{2}{n(n-1)} K_{XX} + \frac{2}{m(m-1)} K_{YY} - \frac{2}{nm} (K_{ZZ} - K_{XX} - K_{YY}).$
Observe that all $K_{XX}, K_{YY}, K_{ZZ}$ are kernel lower triangular sums, so the computation of the MMD statistic can be reduced to computing kernel lower triangular sums \citep{bodenham2023efficiently}. In what follows, we focus on computing $K_{ZZ}$ for kernels with the separable structure introduced below; the same algorithm applies to $K_{XX}$ and $K_{YY}$.

\subsection{Kernel matrix computation with separable kernel}
In this section, we describe how to compute the kernel lower triangular sum efficiently using the Fenwick data structure \citep{fenwick1994new}, which is a powerful tool for computing prefix sums and updating elements in logarithmic time. 
We start with a pedagogical example for the case of $d=1$, and then provide the full algorithm for arbitrary $d$. We first define a family of kernels which is compatible with the Fenwick data structure.

\begin{definition}[Piecewise Separable kernel, Orthantwise Separable kernel]\label{def: separable kernel}
For a one-dimensional kernel $k: \mathbb R \times \mathbb R \to \mathbb R$, we say $k$ is piecewise separable (PS) if it can be expressed as
\begin{align*}
k(x,y) = \mathbf 1\{y\leq x\} f_{-}(x)g_{-}(y) + \mathbf 1\{y> x\} f_{+}(x)g_{+}(y),
\end{align*}
where $f_{+}, f_{-}, g_{+}, g_{-}$ are some functions defined on $\mathbb R$. More generally, we call a kernel $k: \mathbb R^d \times \mathbb R^d \to \mathbb R$ orthantwise separable (OS) if it can be expressed as \begin{align}\label{eq:k-oskernel}
k(x,y) = \sum_{s\in \{+,-\}^d} \mathbf 1\{y\in Q_s(x)\} f_{s}(x)g_{s}(y),
\end{align}
where $Q_s(x) = \{y\in \mathbb R^d: \text{sign}(y_i - x_i)\footnote{We define $\text{sign}(t)=+$ if $t> 0$, and $\text{sign}(t)=-$ if $t\leq 0$ for $t\in \mathbb R$.} = s_i, \forall i\}$ indicates which orthant $y$ is in with respect to $x$, and $f_s, g_s$ are some functions defined on $\mathbb R^d$ for each $s\in \{+,-\}^d$.
\end{definition}
For example, the one-dimensional Laplace kernel \(k(x,y)=\exp(-|x-y|/\sigma)\), with \(\sigma>0\), is PS with \(f_{+}=g_{-}=\exp(\cdot/\sigma)\) and \(f_{-}=g_{+}=\exp(-\cdot/\sigma)\). Since products of PS kernels are OS, the product Laplace kernel \(k(x,y)=\prod_{i=1}^d \exp(-|x_i-y_i|/\sigma_i)\), with \(\sigma_i>0\) for all \(i\), is OS. For such kernels, we compute the lower-triangular kernel sum \(K_{ZZ}=\sum_{1\le j<i\le N} k(z_i,z_j)=\sum_{i=1}^N C_i\), where \(C_i=\sum_{j<i}k(z_i,z_j)\), by iterating over rows. The key observation is that contributions from points in each orthant reduce to prefix sums, which Fenwick trees can update and query in logarithmic time. In one dimension, if \(z_1\le z_2\le z_3\le z_4\), then instead of computing \(C_4=\sum_{j=1}^3 k(z_4,z_j)\) directly, we use \(C_4=f_{-}(z_4)\sum_{j=1}^3 g_{-}(z_j)\), which is efficient once the prefix sum \(\sum_{j=1}^3 g_{-}(z_j)\) is stored.
\subsection{Fast algorithm with Fenwick structure}
For $d=1$, 
after computing ranks \(r_i\) in \(O(N\log N)\) time, the \(i\)-th row sum is
\[
C_i
=
f_-(z_i)\sum_{j<i}\mathbf 1\{z_j\le z_i\}g_-(z_j)
+
f_+(z_i)\sum_{j<i}\mathbf 1\{z_j>z_i\}g_+(z_j).
\]
Thus, rather than summing over all \(j<i\), it suffices to query prefix and suffix
sums of previously inserted values.  A Fenwick tree supports such prefix queries and
point updates in \(O(\log N)\) time.  Maintaining two trees for \(g_-\) and \(g_+\),
we compute the two sums above, add \(C_i\), and then insert
\(g_-(z_i)\) and \(g_+(z_i)\) at rank \(r_i\).  Correctness follows from the invariant
that, after \(i-1\) updates, the tree stores exactly the contributions of the first
\(i-1\) points.

A generalization of the above algorithm is straightforward for the multi-dimensional case. Suppose that there exists a multidimensional array structure $\texttt T=(\texttt{T[k]})_{k\in \{1,\dots, N\}^d}$ which can be updated and queried as follows: for $a=(a_1,\dots,a_d)$, we define query for $a$-th box prefix sum as $\texttt{T}.\texttt{query}(a):=\sum_{k_1=1}^{a_1}\cdots\sum_{k_d=1}^{a_d}\texttt{T}[k_1,\dots,k_d]$, and the update operation is defined as $\texttt{T}.\texttt{update}(a, v)$ which updates the $a$-th element of \texttt{T} as $\texttt{T[a]}+v$. For a weight function $g:\mathbb R^d\to\mathbb R$, after updates $\texttt{T}.\texttt{update}(r_j,g(z_j))$ for all $j<i$, the tree satisfies $\texttt{T}.\texttt{query}(r_i)=\sum_{j<i} \mathbf 1\{r_{j,1}\leq r_{i,1},\dots, r_{j,d}\leq r_{i,d}\} g(z_j)$, where $r_{i,k}$, $r_{j,k}$ are the coordinate-wise rank of $z_{i}$, $z_{j}$ in the $k$-th dimension, respectively. For an OS kernel, the $i$-th row sum can be expressed as
\begin{align*}
C_i=\sum_{s\in\{+,-\}^d}f_s(z_i)
\sum_{j<i}\mathbf 1\{z_j\in Q_s(z_i)\}g_s(z_j).
\end{align*}
For each orthant $s$, the inner sum is obtained from box-prefix queries, after which the data structure is updated with $g_s(z_i)$ at rank $r_i$.

 The direct implementation has time
\(O((4\log N)^dN)\) and memory \(O(N^d)\).  Appendix~\ref{sec:app:fenwick} gives the pseudocode of this algorithm and the
Fenwick data structure details; using symmetry, rank flips, and compressed trees improves this to
\(
O\!\left((2\log N)^{d}N\right)
\)
time and memory.

\subsection{Approximation with almost separable kernels}
In this section, we expand the class of kernels compatible with our algorithm. We consider kernels that can be approximated by a sum of PS or OS kernels incurring a small approximation error. 

\begin{definition}[Almost Piecewise Separable kernel, Almost Orthantwise Separable kernel]
    For a one-dimensional kernel $k: \mathbb R \times \mathbb R \to \mathbb R$, we say $k$ is $(R,\delta)$-almost piecewise separable ($(R,\delta)$-APS) if it can be approximated by a sum of $R$ piecewise separable kernels $\tilde k=\sum_{r=1}^R \tilde k_r$ such that $\sup_{x,y} |k(x,y) - \tilde k(x,y)| \leq \delta,$ for some $R\in \mathbb N$ and $\delta\geq0$.
    Similarly, we say a kernel $k: \mathbb R^d \times \mathbb R^d \to \mathbb R$ is $(R,\delta)$-almost orthantwise separable ($(R,\delta)$-AOS)\footnote{The $(R,\delta)$ characterization need not be unique. One can easily see that if $k$ is $(R,\delta)$-APS/AOS, it is also $(R',\delta')$-APS/AOS for any $R'\geq R$ and $\delta'\geq \delta$.} if it can be approximated by a sum of $R$ orthantwise separable kernels $\tilde k=\sum_{r=1}^R \tilde k_r$ such that $\sup_{x,y} |k(x,y) - \tilde k(x,y)| \leq \delta.$
\end{definition}
If \(k\) is \((R,\delta)\)-APS/AOS with approximation \(\tilde k=\sum_{r=1}^R \tilde k_r\), then \(\widehat{\MMD}^2(\mathbf X,\mathbf Y;\tilde k)\) can be computed in \(O(R\,2^d N\log^{(d-1)\vee 1}N)\) time, since \(\sum_{j<i}\tilde k(z_i,z_j)=\sum_{r=1}^R\sum_{j<i}\tilde k_r(z_i,z_j)\) reduces to \(R\) OS lower-triangular sums. Thus \(R\) controls computational cost, while \(\delta\) controls approximation quality; the next section studies this trade-off for common kernels.
\begin{table}[t]
\centering
\small
\renewcommand{\arraystretch}{1.3}
\setlength{\tabcolsep}{10pt}
\begin{tabular}{lcc}
\toprule
\textbf{Kernel} & \textbf{Shape of $k(x,y),~x,y\in \mathbb{R}$} & \textbf{$(R,\delta)$-APS approximation} \\
\midrule
Laplace 
& $\tfrac{1}{2} e^{-|x-y|}$ 
& $(1,0)$ \\

Mat\'ern $(\nu = p+\tfrac{1}{2})$ 
& $\frac{2^{1-\nu}}{\Gamma(\nu)}\!\left( \sqrt{2\nu}|x-y| \right)^\nu 
K_\nu\!\left(\sqrt{2\nu}|x-y| \right)$ 
& $(p+1,0)$ \\

Gaussian 
& $\tfrac{1}{\sqrt{\pi}} e^{-|x-y|^2}$ 
& $\big(\lceil 5\log(1/\delta)\rceil,\,\delta\big)^{\dagger}$ \\

Inverse multiquadric 
& $(1+|x-y|^2/c^2)^{-\gamma}$ 
& $\big(\lceil C_{\gamma}\log^3(1/\delta)\rceil,\,\delta\big)^{\dagger}$ \\
\bottomrule
\end{tabular}
\caption{$(R,\delta)$-APS approximations of characteristic kernels. 
$p\in\mathbb{Z}_{\ge 0}$, $K_\nu$ denotes the modified Bessel function of the second kind, and $\Gamma$ is the Gamma function. 
Constants $c>0$ and $\gamma>0$ are fixed, and $C_\gamma$ depends only on $\gamma$. 
The $(R,\delta)^{\dagger}$ approximation assumes $0<\delta<0.1$.}
\label{table: APS approximation of characteristic kernels}
\end{table}

\subsection{Quality of approximation for characteristic kernels}
We focus on characteristic kernels, for which \(\MMD(P,Q)=0\) iff \(P=Q\), a key property for two-sample testing.  \Cref{table: APS approximation of characteristic kernels} summarizes our \((R,\delta)\)-APS results for one-dimensional characteristic kernels, with details in \Cref{lemma: APS approximation of characteristic kernels}.  For multidimensional data, we use product kernels \(k(x,y)=\prod_{i=1}^d k_i(x_i,y_i)\), which remain characteristic when the factors are continuous, bounded, translation invariant, and characteristic \citep[Theorem~4]{szabo2018characteristic}.  The next theorem bounds the AOS approximation quality of such product kernels from the APS approximations of the one-dimensional factors, allowing dimension-dependent bandwidths \(\lambda_i>0\) and non-identical \(k_i\)'s.  The proof is in \Cref{proof: AOS approximation on product of characteristic kernels}.
\begin{theorem}[AOS kernel approximation on the product of characteristic kernels]\label{theorem: AOS approximation on product of characteristic kernels}
    Given bandwidth $\lambda=(\lambda_1,\dots,\lambda_d) \in (0,\infty)^d$, consider a product kernel scaled with bandwidth $\lambda$: 
    \(
    k_\lambda(x,y) = \prod_{i=1}^d (1/\lambda_i) k_i(x_i/\lambda_i,y_i/\lambda_i),
    \) where each $k_i$ is a one-dimensional characteristic $(R_i,\delta_i)$-APS kernel. Suppose that each $k_i$ is bounded by $U_{i}:=\sup_{x,y\in\mathbb R} |k_i(x,y)|< \infty$. 
    Suppose that there exists a fixed constant $\delta_0>0$ such that $\delta_i \leq \delta_0$ for all $i=1,\dots,d$. Then for any $(R_i,\delta_i)$-APS kernel $k_i$, the kernel $k_\lambda$ is an $(R,\delta)$-AOS kernel with 
    \begin{align*}
    R = \prod^d_{i=1}R_i, \quad \delta = \frac{(U+\delta_0)^{d-1} d}{\lambda_1\cdots\lambda_d}\delta_{\max},
    \end{align*}
    where $U = \max_{i=1,\dots,d} U_i$ and $\delta_{\max} := \max_{i=1,\ldots,d} \delta_i.$
\end{theorem}

Table~\ref{table: APS approximation of characteristic kernels} lists the most common characteristic kernels in the literature \citep{domingo2023compress,gorham2017measuring,li2024optimality,muandet2017kernel,schrab2023mmdaggregated,simon2018kernel}. We show that they are PS or APS kernels with exponential decay of the approximation error $\delta<0.1$. Appendix~\ref{sec: details on table} elaborates with a precise lemma statement with arbitrary $\delta$ in terms of $R$, which allows us to achieve a good approximation with a small $R$.

\section{Optimality of the Approximated MMD Test}
\label{sec:optimality}
In this section, we discuss the performance of the approximated MMD test, and show that the approximated MMD test achieves minimax rate optimality under various settings.
We first quantify the level and the power of the approximated MMD test in the following lemma, which illustrates that the approximated MMD test has the same level $\alpha$ and almost equal power as the original MMD test if the approximation error $\delta$ decays sufficiently fast. We provide the proof of this lemma in \Cref{proof: test error of the approximated kernel}.

\begin{lemma}[Test error of the approximated MMD test]
\label{lemma: test error of the approximated kernel}
Suppose that the characteristic kernel $k_\lambda$ is a $(R,\delta)$-APS or $(R,\delta)$-AOS kernel with approximation $\tilde k_\lambda$, given bandwidth $\lambda\in(0,\infty)^d$. For $B\in \mathbb N$ and $\alpha\in(0,1)$, define an MMD permutation test $\Delta^{B,\lambda}_{\alpha}(\mathbf X, \mathbf Y; k)=\mathbf 1\{T_{k_\lambda}(\mathbf X, \mathbf Y)>q_{1-\alpha,B}(k)\}$ where $T_{k_\lambda}(\mathbf X, \mathbf Y):=\widehat{\MMD}^2(\mathbf X, \mathbf Y; k_\lambda)$, and define an approximated test $\tilde \Delta^{B,\lambda}_{\alpha}(\mathbf X, \mathbf Y; k):= \Delta^{B,\lambda}_{\alpha}(\mathbf X, \mathbf Y; \tilde k)$ by replacing $k$ with $\tilde k$. Then, the test $\Delta^{B,\lambda}_{\alpha}(\mathbf X, \mathbf Y; \tilde k)$ is a non-asymptotic level-$\alpha$ test, i.e., $\mathbb P_{H_0}\big(\Delta^{B,\lambda}_{\alpha}\big(\mathbf X, \mathbf Y; \tilde k\big)=1\big) \leq \alpha$
for any $n$ and $B$.
In addition, the power of the approximated test satisfies
\begin{align*}
    \mathbb P_{H_1}\Big(
T_{k_\lambda}(\mathbf X, \mathbf Y)-8\delta
>
q_{1-\alpha,B}(k)
\Big)\leq\mathbb P_{H_1}\Big(\Delta^{B,\lambda}_{\alpha}\big(\mathbf X, \mathbf Y; \tilde k\big)=1\Big)\leq
\mathbb P_{H_1}\Big(
T_{k_\lambda}(\mathbf X, \mathbf Y)+8\delta
>
q_{1-\alpha,B}(k)
\Big).
\end{align*}
\end{lemma}
\subsection{Classical regime: fixed dimension}
We first consider the fixed-dimensional setting, where \(d\) does not grow with
\(n\).  We show that the approximated MMD test with any product kernel from
\Cref{lemma: APS approximation of characteristic kernels}, and with a suitable
bandwidth, achieves minimax-rate optimality in near-linear time.
For \(L_2\)-separation, assume \(P\) and \(Q\) have densities \(p,q\) satisfying
\(
\mathcal C_1
=
\{(P,Q):p-q\in\mathcal S^s_d(\mathcal R),\ 
\|p\|_\infty,\|q\|_\infty\le M\},
\)
where \(M<\infty\) and
\begin{align}\label{equation: Sobolev ball}
   \mathcal S^s_d(\mathcal R)
   =
   \bigg\{
   f\in L^1(\mathbb R^d)\cap L^2(\mathbb R^d):
   \int_{\mathbb R^d}\|\xi\|_2^{2s}|\hat f(\xi)|^2 d\xi
   \le (2\pi)^d\mathcal R^2
   \bigg\}.
\end{align}
Here \(\hat f(\xi)=\int_{\mathbb R^d}f(x)e^{-ix^\top \xi}dx\) and \(s>0\) is
the smoothness parameter.\footnote{A smoothness condition such as a Sobolev,
H\"older, or Nikol'skii constraint is necessary for nontrivial \(L_2\) minimax
testing; without it, the minimax separation rate remains vacuous.}
As shown in \citet{li2024optimality,schrab2023mmdaggregated}, the minimax
separation rate is \(\epsilon_n^*\asymp n^{-2s/(4s+d)}\).  The next theorem
shows that the approximated MMD test attains this rate up to constants, provided
\(\delta\lesssim n^{-4s/(4s+d)}\), while remaining near-linear time; see the proof in \Cref{proof: L2 optimality of approximated MMD test}. We remark that the total computational cost of the approximated MMD test is $O\big((B+1)R2^{d}N\log^{(d-1)\vee1}N\big)$, where $B$ is the number of permutations and $R$ is the number of orthantwise separable terms.
\begin{theorem}\label{theorem: L2 optimality of approximated MMD test}
Consider the two-sample testing problem defined in \Cref{equation: two sample testing problem} with $\mathcal C_1$ defined as above. Assume that $\alpha\in(0,e^{-1})$ and $\beta\in(0,1-\alpha)$, and $B\geq 3\alpha^{-2}(\log(8/\beta)+\alpha(1-\alpha))$. Consider the product kernel $k_\lambda$ defined in \Cref{theorem: AOS approximation on product of characteristic kernels} with each $k_i$ being Laplace, Gaussian, Mat\'ern with half-integer $\nu=p+1/2$ where $p\in\mathbb Z_{\geq 0}$, or inverse multiquadric kernel with $\gamma>1/2$ in \Cref{lemma: APS approximation of characteristic kernels}. With the choice of $\lambda^*_i=N^{-2/(4s+d)}$ for $i=1,\dots,d$, there exists a $\tilde k_{\lambda^*}$ which is an $(R,\delta)$-AOS approximation of $k_{\lambda^*}$ with
$$
R\leq C_R(p+1)^{m_k} \log^{3h_k+g_k}N,\quad \delta\leq CN^{-4s/(4s+d)},
$$
where $C_R=C_R(p,\gamma,s,d)>0$ and $C>0$ are constants independent of $N$, and $l_k$, $m_k$, $g_k$, $h_k$ denote the number of Laplace, Mat\'ern, Gaussian, and inverse multiquadric kernels producted in the kernel $k_\lambda$, respectively. The corresponding approximated test $\tilde \Delta^{B,\lambda^*}_{\alpha}$ with such $\tilde k_{\lambda^*}$ is minimax rate optimal, i.e.,
$$
\rho_n(\tilde \Delta^{B,\lambda^*}_{\alpha};\beta,\mathcal C_1) \leq C(\alpha,\beta,d,s,M,\mathcal R)\epsilon_n^*(\beta,\mathcal C_1).
$$

\end{theorem}

\begin{remark}
The bandwidth choice in
\Cref{theorem: L2 optimality of approximated MMD test}
assumes knowledge of the smoothness parameter $s$. We remark that the adaptive method proposed in \citet{schrab2023mmdaggregated} may be extended to our algorithm to achieve minimax optimality up to an iterated logarithmic factor while maintaining near-linear computational complexity; see the discussion in \Cref{discussion: adaptive method}.
\end{remark}

\begin{remark}
A similar near-linear-time minimax rate optimality guarantee also holds with respect to the MMD metric. This is closely related to the result of \citet{domingo2023compress}, which establishes minimax optimality for more general characteristic kernels under suitable distributional tail decay assumptions. In our setting, we focus on products of the characteristic kernels listed in \Cref{table: APS approximation of characteristic kernels} and obtain a near-linear-time guarantee for this class without imposing such tail decay assumptions. We display the details of this claim and its proof in \Cref{proof: MMD optimality of approximated MMD test} below.
\end{remark}

\subsection{Growing dimension regime}
We generalize the problem to the setting where the dimension of the data can grow with $n$. Given a growing sequence $d=d_n\rightarrow \infty$, we observe the sequence of two sets of i.i.d. samples in triangular array form, $\mathbf X^{(n)}:=\{X^{(n)}_i\}_{i=1}^n$ and $\mathbf Y^{(n)}:=\{Y^{(n)}_j\}_{j=1}^m$ drawn from $(P^{(n)})^{\otimes n}$ and $(Q^{(n)})^{\otimes m}$ defined on $\mathbb R^{d_n}$, respectively. We define $\mathcal P(\mathbb R^{d_n}),$ $\mathcal P^{(n)}_0$ and $\mathcal P^{(n)}_1(\epsilon_n)$ with constraint $\mathcal C^{(n)}_1$ and corresponding testing problem in a similar manner to \Cref{section: two sample testing problem}. 
We study the minimax separation rate \(\epsilon_n^*\) as a function of \(n\) and the growing dimension \(d_n\), and ask whether it is achievable in subquadratic time.  To compare function classes across dimensions, we scale the constraints as \(M_d=M^d\) and \(\mathcal R_d=\mathcal R d^{s/2}\), reflecting the exponential growth of density bounds and the \(d^{s/2}\) Sobolev scaling of the standard Gaussian.  We then derive lower and upper bounds on \(\epsilon_n^*\), tight up to constant factors, for MMD tests with product Gaussian or Laplace kernels. We provide the proof in \Cref{proof: minimax L2 two sample testing in high dimension}.
\begin{lemma}\label{lemma: minimax L2 two sample testing in high dimension}
 Consider the two-sample testing problem defined above, i.e. testing between $\mathcal P^{(n)}_0$ and $\mathcal P^{(n)}_1(\epsilon_n)$ with constraint $\mathcal C^{(n)}_1=\{(P,Q): p-q\in\mathcal S^s_{d_n}(\mathcal R_d),~ \|p\|_\infty,\|q\|_\infty\leq M^d\}$, where $s\geq1, ~\mathcal R>1, M>4$. For $\alpha,\beta,\eta\in(0,1)$ such that $\alpha+\beta+\eta<1$, there exists a constant $C(\alpha,\beta,\eta,s,M)>0$ such that the minimax separation rate ${\epsilon_n^{(n)}}^*$ satisfies
 $$
{\epsilon_n^{(n)}}^*(\beta,\mathcal C^{(n)}_1) \geq C(\alpha,\beta,\eta,s,M) (M^s\mathcal R)^{\frac{d}{4s+d}}N^{-\frac{2s}{4s+d}} \wedge c,
 $$
 where $c>0$ is a universal constant independent of $N$ and $d$.
 Also, assume that $\alpha\in(0,1/2)$ and $B\in\mathbb N$ satisfies
$B\geq 3\alpha^{-2}(\log(8/\beta)+\alpha(1-\alpha))$. With the choice of bandwidth $\lambda_i^*=4\big(M^{d/2}\mathcal R^{-2}N^{-1}\big)^{2/(4s+d)}$, there exists a constant $C(\alpha,\beta,s,M)>0$ such that the uniform separation rate $\rho_n(\Delta^{B,\lambda^*}_{\alpha};\beta,\mathcal C^{(n)}_1)$ of the MMD test equipped with the product Gaussian kernel or the product Laplace kernel is upper bounded by
 \begin{align*}
    \rho_n(\Delta^{B,\lambda^*}_{\alpha};\beta,\mathcal C^{(n)}_1)\leq C(\alpha,\beta,s,M)(M^s\mathcal R)^{\frac{d}{4s+d}}N^{-\frac{2s}{4s+d}}.
\end{align*}
\end{lemma}
We observe that where both the lower and upper bounds become nontrivial, i.e. ${\epsilon_n^{(n)}}^*,\rho_n\rightarrow 0,$ is the regime $d=o(\log N).$ In this case, the MMD test with the product Gaussian kernel or the product Laplace kernel is minimax rate optimal up to a constant factor. We note that the product Laplace kernel is OS and the approximated MMD test with the product Laplace kernel can be implemented within $O(N\log^d N)$ time without loss of power. Since this becomes subquadratic when $d=o(\log N/\log\log N)$, we proved the existence of a subquadratic minimax optimal test except the intermediate regime between $d=\Omega(\log N/\log\log N)$ and  $d=o(\log N)$.

\section{Latent Low-Dimensional Signal Model}
\label{sec:pca}
We consider the following latent low-dimensional signal model. Let
\(
\vM \in \mathbb{R}^{d \times r}\), 
\(\vM^\top \vM = \vid_r\) and 
\(r < d,
\)
so that the columns of \(\vM\) form an orthonormal basis for a \(r\)-dimensional signal subspace of \(\mathbb{R}^d\). We observe two \(d\)-dimensional random vectors \(\vx\) and \(\vy\) of the form
\ba{\label{eq:XY}
\vx = \vM \vu + \vxi,
\qquad
\vy = \vM \vv + \vxi',
}
where \(\vu,\vv \in \mathbb{R}^r\) are arbitrary latent random vectors, and \(\vxi,\vxi' \in \mathbb{R}^d\) are mean zero noise random vectors. We assume that \(\vu\), \(\vv\), \(\vxi\), and \(\vxi'\) are all independent. We also assume that $\vxi$ and $\vxi'$ have the same distribution.
In this model, the difference between the laws of \(\vx\) and \(\vy\) is entirely driven by the low-dimensional latent variables \(\vu\) and \(\vv\) through the subspace spanned by \(\vM\), while the ambient noise is shared across the two populations. 

\begin{remark}\label{remark: same M reason}
If the populations had unrelated bases \(\vM_{\vx}\) and \(\vM_{\vy}\), then the latent
coordinates would only be defined up to independent rotations; for example,
\(
    \vM_{\vx}\vu
    =
    (\vM_{\vx}\vO)(\vO^\top \vu)
\)
for any orthonormal \(\vO\in\mathbb R^{r\times r}\).  Thus differences between the
observed laws could reflect either differences between the latent variables or a
misalignment of the two subspaces.  We therefore set \(\vM_{\vx}=\vM_{\vy}=\vM\)
and test for differences in the latent laws.
\end{remark}

\textbf{Algorithm~\ref{alg:pca-mmd}.} We handle the latent low-dimensional setting by first estimating the shared signal subspace via sample-splitting and doing Principal Component Analysis (PCA) on one half, and then applying the fast MMD permutation test to the held-out data projected on the principal components (for detailed pseudocode and proofs, see Appendix Section~\ref{sec:app-dimred}).

\begin{assumption}[Strong regularity]
\label{ass:strong-regularity}
Let $\mathbf W\in\mathbb R^q$ have mean
$\mu_{\mathbf W}$ and positive definite covariance
matrix $\Sigma_{\mathbf W}$.
We say that $\mathbf W$ satisfies strong regularity
if there exist universal constants $C_{\rm SR}>0$ and $\eta>0$
such that, for every orthogonal projection
$\Pi$ on $\mathbb R^q$ and every
$t>C_{\rm SR}\operatorname{rank}(\Pi)$,
\begin{align*}
\Pr\!\left(
\|\Pi\Sigma_{\mathbf W}^{-1/2}
(\mathbf W-\mu_{\mathbf W})\|_2^2>t
\right)
\le C_{\rm SR}t^{-1-\eta}.
\end{align*}
\end{assumption}
\begin{lemma}\label{lem:pca}
    Let $\xi,\xi'$ both have the isotropic standard Gaussian distribution. Assume that $\vx$ and $\vy$ satisfy the strong regularity with $\eta>0$. 
    Let \(p_M,q_M\) be the densities of \(\vM^\top X\) and \(\vM^\top Y\). Assume $p_M-q_M\in\mathcal S_r^s(\mathcal R)$ for some $s\geq1$ with $\eta>4s/r$, and $\|p_M-q_M\|_2\geq C_rN^{-2s/(4s+r)}$ for a fixed constant $C_r>0.$
    Let $\vSigma_{\vu}:=\operatorname{Cov}(\vu)$ and $\vSigma_{\vv}:=\operatorname{Cov}(\vv)$, and define $\lambda:=\max\{\|\vSigma_{\vu}\|,\|\vSigma_{\vv}\|\}$ and $\gamma:=\min\{\lambda_r(\vSigma_{\vu}),\lambda_r(\vSigma_{\vv})\}>0$. Assume that, for some constant $\mk>0$, $\max\{\mathbb E\|\vu\|_2^2,\mathbb E\|\vv\|_2^2\}\leq\mk^2$. Fix $\zeta\in(0,1)$, and let $\hat\vM$ be the estimated orthonormal basis obtained from Algorithm~\ref{alg:pca-mmd} with $n_{\rm pca}=\lfloor n/2\rfloor$ and $m_{\rm pca}=\lfloor m/2\rfloor$. There exists a constant $C_{\rm PCA}>0$, depending only on $r,s,\eta,C_{\rm SR},\lambda,\gamma,\mk,C_r,\zeta$ and the fixed sample-size balance constant, such that, whenever $n\geq C_{\rm PCA}d^{\eta(4s+r)/(\eta r-4s)},$
we have
\begin{align*}
\Pr\left(\|p_{\hat M}-q_{\hat M}\|_2\geq\frac12\|p_M-q_M\|_2\right)\geq1-\zeta,
\end{align*}
where $p_{\hat M},q_{\hat M}$ denote the densities of $\hat\vM^\top\vx,\hat\vM^\top\vy$, conditional on the PCA subsamples. The same conclusion holds after the common centering by $\bar\vZ^{\rm pca}$ used in Algorithm~\ref{alg:pca-mmd}.
\end{lemma}
\begin{remark}[Interpreting the strong regularity condition]
Assumption~\ref{ass:strong-regularity} controls the
polynomial tails of whitened projections of a random
vector.  In particular, taking $\vPi$ to be rank one shows that every one-dimensional
whitened projection has moments of order $p<2(1+\eta)$, i.e. \(\eta=1\) corresponds roughly to existence of four  moments and larger \(\eta\) to lighter tails.
In the latent model \eqref{eq:XY}, independent
standard Gaussian noise preserves this condition:
if $\vu$ and $\vv$ satisfy the assumption, then
$\vx$ and $\vy$ also satisfy it, up to a change of constants.
\end{remark}

\begin{remark}[A concrete interpretation of \Cref{lem:pca}]
Take \(s=1\), \(r=10\), and \(\eta=2\). Then \(\eta>4s/r\), and Assumption~\ref{ass:strong-regularity} gives moments of all orders \(p<6\) for whitened projected norms.  \Cref{lem:pca} implies that PCA is accurate at the testing scale when \(n=\Omega(d^{7/4})\).  Thus, for a ten-dimensional latent signal with moderately heavy-tailed observations, polynomial sample size in \(d\) suffices for the projected MMD test to behave as if the true subspace were known.
\end{remark}
Although we take \(\xi,\xi'\) to be standard Gaussian, the results extend to different noise laws under mild regularity conditions. For proofs, see Appendix~\ref{sec:app-dimred}.

\section{Experiments}\label{sec:exps}
We compare our approximation method with the complete MMD test and standard subquadratic baselines: linear MMD \citep{gretton2012kernel}, block MMD \citep{zaremba2013b}, incomplete \(U\)-statistics \citep{schrab2022efficient,yamada2019post},
random Fourier feature (RFF) MMD, Nystr\"om AKRLS
\citep{chatalic2025scalable}, Compress Then Test (CTT) with $g=3$
\citep{domingo2023compress}, and a CDQ implementation adapted to AOS/APS kernels \citep{langrene2021fast}.  In each scenario, we run permutation two-sample tests with both Laplace and Gaussian kernels, varying \(n=m\) from \(500\) to \(4500\).  Each test uses \(B=99\) permutations and level \(\alpha=0.05\); empirical power is averaged over \(100\) trials.   The Laplace kernel is PS, whereas the Gaussian kernel is approximated by an APS kernel with \(R_i=3\) per dimension, using the construction in \Cref{proof: Gaussian APS approximation guarantee}.  Block MMD uses block size \(n^{1/2}\), and incomplete \(U\)-statistics use \(R=100\) superdiagonals, RFF MMD uses $\sqrt{n}$ random Fourier features,
Nystr\"om AKRLS uses $\sqrt{n}$ landmark points,
and CTT uses compression level $g=3$. All experiments were run on an Apple MacBook Pro M3 Max with a 30-core GPU and 36GB RAM. Appendix~\ref{sec:additional-experiments} contains additional experiments, which provide further insights into the performance of our method. The code that reproduces our numerical results can be found at \url{https://github.com/ikjunchoi/fenwick-mmd}.

\begin{figure}[t]
    \centering
    \includegraphics[width=1\textwidth]{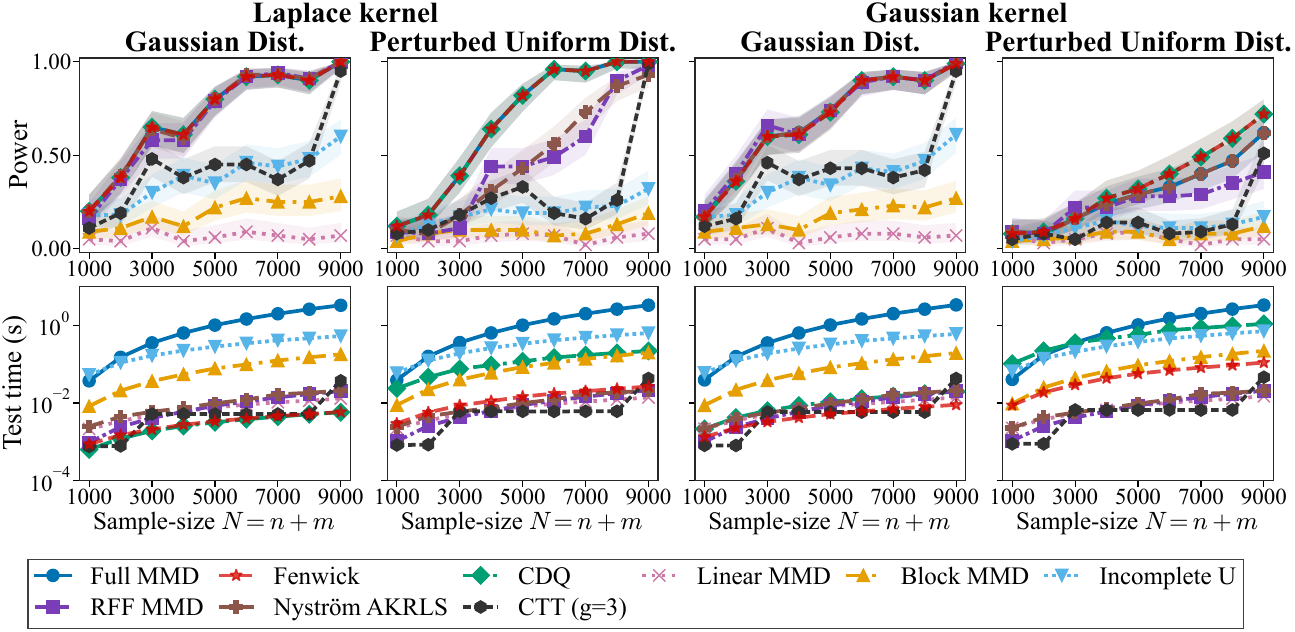}
    \caption{MMD permutation two-sample testing experiments. The left (right) half uses the Laplace (Gaussian) kernel. The powers are averaged over 100 iterations, and the permutation test is run with $B=99$ permutations.}
    \label{fig:simulation}
\end{figure}

\textbf{Scenarios.} We first take a simple \textbf{gaussian mean shift} (GMS) alternative, where we generate $X_i\sim N(0,1)$ and $Y_i\sim N(0.1,1)$ for $i\in [n]$. We also consider a more complex alternative \textbf{perturbed uniform} (PU), mimicking the lower bound construction for Sobolev alternatives (see \Cref{appendix: A framework for minimax lower bound analysis}). Specifically, we consider the alternative density $f_\theta(u)=\mathbf{1}_{[0,1]^d}(u)+c_d P^{-s}\sum_{\nu \in \{1,\dots,P\}^d}\theta_\nu\prod_{i=1}^dG(Pu_i-\nu_i),$ where $\theta_\nu$ are fixed $\{1,-1\}^{P^d}$, and $G$ is a smooth bump function defined as
$
G(u)=\exp(-{1}/(1-(4u+3))^2)\mathbf{1}_{(-1,-1/2)}(u)-\exp(-{1}/({1-(4u+1)^2})\mathbf{1}_{(-1/2,0)}(u).
$
We use the parameter $P=2$ and $s=0.2$ for this experiment, and $c_d$ is automatically chosen to make $f_\theta$ a nonnegative density. For the gaussian mean shift we use $d=1$ and for the perturbed uniform $d=2$. To measure the runtime, we repeat the permutation test 21 times and report the median.

Figure~\ref{fig:simulation} compares nine MMD-based two-sample testing methods. The top (bottom) row contains power (time) in $Y$ axis across number of samples $N$ on $X$ axis. The left (right) half uses the Laplace (Gaussian) kernel. The two families are GMS and PU.
The figure shows that Fenwick retains power close to Full MMD while achieving much lower runtime, particularly for the Laplace kernel. CDQ also tends to have high power and good runtime, however its significantly slower than Fenwick when $d=2$ showing a worse dependence on $d$. Incomplete U-statistics and Block MMD are faster than Full MMD, but their power is generally lower, especially in the perturbed uniform setting. Linear MMD is the fastest or among the fastest methods, but it has the weakest power across most settings.

\textbf{PCA-MMD.}
For $n=m$ from $500$ to $4500$,
we generate balanced samples in ambient dimension \(d=100\).  The
signal dimension is \(k=2\).  In each trial, we set $\vM$ to be a random orthonormal matrix
\(M\in\mathbb{R}^{d\times k}\) 
and generate from Equation~\eqref{eq:XY}. $U,V$ come from the GMS or PU families. The $\xi,\xi'$ are isotropic Gaussians with $\sigma=0.1$ for GMS and $\sigma=0.05$ for PU.
In the experiments, we estimate the top \(k\) principal components from the
pooled sample \(X\cup Y\), project both samples onto these components, and run
the MMD permutation test on the projected \(k\)-dimensional data. The sample-splitting version in Algorithm~\ref{alg:pca-mmd} is used for the
theoretical analysis; in the reported simulations, PCA is performed on the full
pooled sample. Then, we use half of the samples to select the bandwidth via the max-ratio criterion \citep{gretton2012optimal} and the remaining half for testing.

\begin{figure}[t]
    \centering
    \includegraphics[width=1\textwidth]{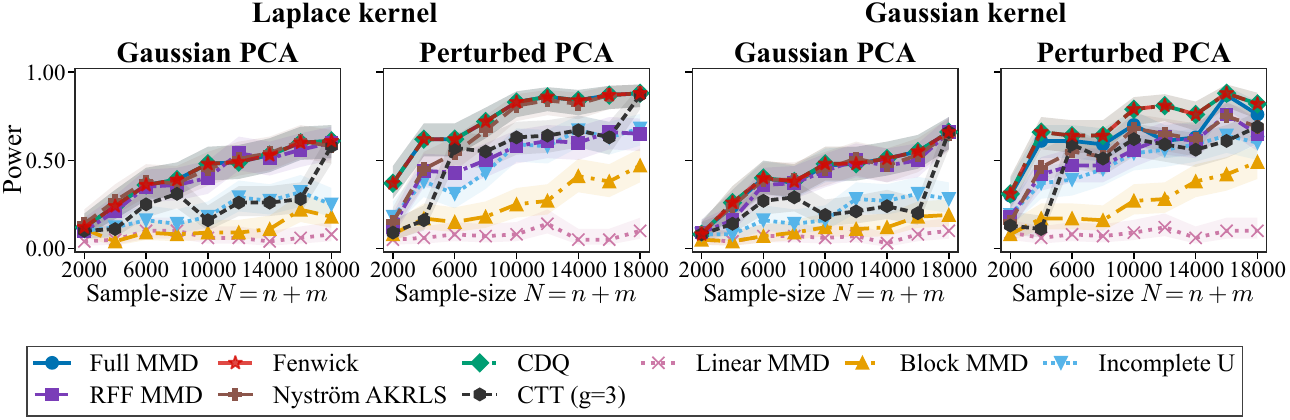}
    \caption{MMD permutation two-sample testing experiments with dimension reduction via PCA.}
    \label{fig:simulationpca}
\end{figure}

\Cref{fig:simulationpca} shows PCA-MMD power versus sample size. In the Gaussian PCA setting, Fenwick and CDQ closely match Full MMD and reach high power quickly, while Linear MMD remains weak. In the perturbed PCA setting, Fenwick and CDQ again track Full MMD most closely, whereas Block MMD, Incomplete U-statistics, and Linear MMD lose substantial power.

\section{Conclusion}
We propose a subquadratic MMD two-sample test that preserves the statistical strength of the full quadratic-time statistic.  The method exploits orthantwise separability and Fenwick-tree prefix-sum queries to compute exact MMD sums for product Laplace-type kernels, and uses separable expansions to approximate Gaussian and inverse multiquadric kernels efficiently.  With sufficiently accurate approximation, the resulting permutation test is finite-sample level-\(\alpha\) and achieves the same minimax-rate optimality as full MMD in fixed or slowly growing dimension. Our algorithm relies on product or almost-separable kernels, and its complexity still grows exponentially in \(d\) through the number of orthants.  It is also designed for offline computation, since rank compression requires access to the full dataset.  For \(L_2\) testing, the guarantees depend on the unknown \(s\), although the aggregation method of \citet{schrab2023mmdaggregated} can be applied.  Finally, the empirical evaluation is preliminary and should be expanded to more datasets, kernels, dimensions, and scalable MMD baselines.

\paragraph{AI use statement.} The authors used AI-assisted tools to explore related work and ideas, which introduced them to Fenwick trees. The authors used AI-assisted tools to check calculations and proofs as well as for polishing the writing and code. The authors take full responsibility for the final manuscript, mathematical claims, and experimental results.

\section*{Acknowledgements and Disclosures}
The authors thank Arthur Gretton,  Ilmun Kim, and Lester Mackey for beneficial discussions. PS and SP gratefully acknowledge NSF grants 2217069 and CCF-2505865. IC acknowledges partial support from the NIH Grant R01 NS121913.

\bibliographystyle{plainnat}
\bibliography{references}
\appendix

\paragraph{Appendix roadmap.}
\begin{enumerate}
    \item Appendix~\ref{app:related} reviews related work on scalable kernel two-sample testing.
    \item Appendix~\ref{appendix: A framework for minimax lower bound analysis} gives the general minimax lower-bound framework used in the growing-dimensional analysis.
    \item Appendix~\ref{sec:app:proofs} contains the main proofs for theorems in Section 4 and Section 5, including kernel approximation, test validity, fixed-dimensional optimality, and growing-dimensional bounds.
    \item Appendix~\ref{appendix: extensions on theorem 2} provides possible extensions on \Cref{theorem: L2 optimality of approximated MMD test}, including discussion on adaptive method for unknown Sobolev smoothness $s$ and MMD optimality result.
    \item Appendix~\ref{sec:app:fenwick} gives the full Fenwick-tree algorithms, including time and memory improvements via rank ordering, auxiliary ranks, and compressed trees.
    \item Appendix~\ref{sec:app-dimred} provides the PCA-MMD pseudocode and the proofs for the latent low-dimensional model.
    \item Appendix~\ref{sec:additional-experiments} reports additional experiments on dimension and approximation budget, PCA, and a Gaussian-grid benchmark.
\end{enumerate}
\section{Literature review}
\label{app:related}
Kernel two-sample testing \citep{gretton2012kernel} is known to be optimal from the minimax perspective \citep{kim2024differentially,li2024optimality,schrab2023mmdaggregated}, but it requires quadratic time complexity to compute its test statistic due to its pairwise kernel evaluation. To address this computational challenge, several computationally efficient kernel-based methods have been proposed \citep{gretton2012kernel,schrab2022efficient,yamada2019post,zaremba2013b}. However, these methods are either suboptimal in terms of testing power, or they eventually require quadratic time to achieve minimax optimality \citep[Proposition 2]{domingo2023compress}. With this context in mind, whether kernel-based two-sample testing can achieve minimax optimality within subquadratic time complexity has only been partially understood in the literature. We also note that there are more proposed computationally efficient methods \citep{chwialkowski2015fast,kirchler2020two} in the literature, yet their tradeoff between computational efficiency and testing power is not fully understood.
Some notable exceptions are based on random Fourier features \citep{choi2024computational}, kernel thinning \citep{domingo2023compress,dwivedi2021kernel}, and Nystr\"om approximation \citep{chatalic2022nystrom,chatalic2025scalable}. Random Fourier features achieve subquadratic minimax optimality for Sobolev $L_2$ separation under bounded-support and sufficient smoothness assumptions. Kernel thinning achieves near-linear-time minimax optimality for MMD separation under suitable distributional tail and kernel regularity assumptions. Nystr\"om approximation achieves subquadratic minimax optimality for MMD separation under sufficiently fast polynomial spectral decay of the relevant kernel covariance operator. In contrast, while we restrict attention to a narrower class of product kernels, our method achieves near-linear-time minimax optimality for both $L_2$ and MMD separation without requiring such support, tail, or spectral-decay assumptions. We therefore view these methods as complementary rather than uniformly superior to one another.

\paragraph{Gain over \citet{bodenham2023efficiently}.}
Our work builds on \citet{bodenham2023efficiently}, who develop an exact near-linear-time MMD computation for the univariate Laplace kernel and projection-based approximations for multivariate data. We extend this computational approach to multivariate OS kernels using multidimensional Fenwick trees and introduce the AOS framework with explicit approximation guarantees for several characteristic kernels. Beyond this computational extension, we establish non-asymptotic approximation-to-power guarantees and minimax optimality under both $L_2$ and MMD separation, derive minimax bounds in growing dimensions, and provide a theoretical analysis of PCA-MMD under a latent low-dimensional signal model.

\section{A common framework for minimax lower bound analysis}\label{appendix: A framework for minimax lower bound analysis}

For completeness, we briefly review a standard framework for deriving lower bounds on the minimax separation rate $\epsilon_n^*$. We take a Bayesian approach, which is used as a standard tool in the literature to derive the lower bound for the minimax risk \citep{albert2022adaptive,butucea2007goodness,ingster1987minimax,li2024optimality,schrab2023mmdaggregated}. 
In particular, we recall \citet[Lemma 5]{albert2022adaptive}, which is tailored for the two-sample testing problem.
\begin{lemma}[{\citealp[][Lemma 5]{albert2022adaptive}}]\label{lemma: lower bound for two sample testing}
    Let $\alpha,\beta\in(0,1)$ and $\eta\in[0,1)$ be such that $\alpha + \beta +\eta < 1.$ Let us denote
    $$
    R^*(\epsilon_n) = \inf_{\varphi_n\in \Phi(\alpha)} \sup_{(P,Q)\in \mathcal P_1(\epsilon_n,\mathcal C)} \mathbb{P}_{P\otimes Q}[\varphi_n = 0],
    $$
    where $\Phi(\alpha) = \{\varphi_n: \sup_{(P,Q) \in \mathcal P_0} \mathbb{P}_{P\otimes Q}[\varphi_n = 1] \leq \alpha\}$ is the set of all level-$\alpha$ tests. Let $\underline{\epsilon}>0$ and consider a probability measure $\mu_{\underline{\epsilon}}$ defined on the set of paired distributions $\mathcal P(\mathbb S)$ such that $\mu_{\underline{\epsilon}}(\mathcal P_1(\underline{\epsilon}, \mathcal C)) \geq 1-\eta$. Define the associated mixture measure for every measurable set $A$ in $\mathbb S^n \times \mathbb S^m$ as
$$
\mathbb P_{\mu_{\underline{\epsilon}}}(A) = \int_{\mathcal P(\mathbb S)} \mathbb P_{P\otimes Q}(A) d\mu_{\underline{\epsilon}}(P,Q).
$$
Assume there exists a distribution $P_0$ such that its pair with itself $(P_0, P_0)$ is in $\mathcal P_0$, and the mixture measure $\mathbb P_{\mu_{\underline{\epsilon}}}$ is absolutely continuous with respect to $\mathbb P_{P_0\otimes P_0}$, and verifies
$$
\mathbb E_{P_0\otimes P_0}\bigg[\bigg(\frac{d\mathbb P_{\mu_{\underline{\epsilon}}}(\mathbf X, \mathbf Y)}{d\mathbb P_{P_0\otimes P_0}(\mathbf X, \mathbf Y)}\bigg)^2\bigg] < 1+4(1-\alpha-\beta-\eta)^2,
$$
where $\frac{d\mathbb P_{\mu_{\underline{\epsilon}}}}{d\mathbb P_{P_0\otimes P_0}}$ is the Radon-Nikodym derivative of $\mathbb P_{\mu_{\underline{\epsilon}}}$ with respect to $\mathbb P_{P_0\otimes P_0}$. Then, for all $\epsilon \leq \underline{\epsilon}$, we have $R^*(\epsilon_n) > \beta$, which implies that 
$$
\epsilon_n^* \geq \underline{\epsilon}.
$$
\end{lemma}

We provide a proof sketch here. See \citet{albert2022adaptive} for the original proof for the independent testing case. By assumption $\mu_{\underline{\epsilon}}(\mathcal P_1(\underline{\epsilon}, \mathcal C)) \geq 1-\eta$, we have
\begin{align*}
    \mathbb P_{\mu_{\underline{\epsilon}}}[\varphi_n = 0] &= \int_{\mathcal P(\mathbb S)} \mathbb P_{P\otimes Q}[\varphi_n = 0] d\mu_{\underline{\epsilon}}(P,Q)\\
    &\leq \int_{\mathcal P_1(\underline{\epsilon}, \mathcal C)} \mathbb P_{P\otimes Q}[\varphi_n = 0] d\mu_{\underline{\epsilon}}(P,Q) + \mu_{\underline{\epsilon}}(\mathcal P_1^c(\underline{\epsilon}, \mathcal C))\\
    &\leq \sup_{(P,Q)\in \mathcal P_1(\underline{\epsilon}, \mathcal C)} \mathbb P_{P\otimes Q}[\varphi_n = 0] + \eta,
\end{align*}
which implies 
$$
\sup_{(P,Q)\in \mathcal P_1(\underline{\epsilon}, \mathcal C)} \mathbb P_{P\otimes Q}[\varphi_n = 0] \geq \mathbb P_{\mu_{\underline{\epsilon}}}[\varphi_n = 0] - \eta.
$$
Therefore,
\begin{align*}
    R^*(\underline{\epsilon}) &= \inf_{\varphi_n\in \Phi(\alpha)} \sup_{(P,Q)\in \mathcal P_1(\underline{\epsilon},\mathcal C)} \mathbb{P}_{P\otimes Q}[\varphi_n = 0]\\
    &\geq \inf_{\varphi_n\in \Phi(\alpha)} \Big\{\mathbb P_{\mu_{\underline{\epsilon}}}[\varphi_n = 0] - \eta\Big\}\\
    &\geq 1 - \eta - \sup_{\varphi_n\in \Phi(\alpha)} \Big\{\mathbb P_{P_0\otimes P_0}[\varphi_n = 1] + \Big(\mathbb P_{\mu_{\underline{\epsilon}}}[\varphi_n = 1] - \mathbb P_{P_0\otimes P_0}[\varphi_n = 1]\Big)\Big\}\\
    &\geq 1 - \eta - \alpha - \sup_{\varphi_n\in \Phi(\alpha)} \Big|\mathbb P_{P_0\otimes P_0}[\varphi_n = 1] - \mathbb P_{\mu_{\underline{\epsilon}}}[\varphi_n = 1]\Big|\\ 
    &\geq 1 - \eta -\alpha -\mathrm{TV} (\mathbb P_{\mu_{\underline{\epsilon}}}, \mathbb P_{P_0\otimes P_0})\\
    &\geq 1 - \eta -\alpha - \frac{1}{2}\Bigg(\int \bigg(\frac{d\mathbb P_{\mu_{\underline{\epsilon}}}(\mathbf x, \mathbf y)}{d\mathbb P_{P_0\otimes P_0}(\mathbf x, \mathbf y)}\bigg)^2 d\mathbb P_{P_0\otimes P_0}(\mathbf x, \mathbf y) - 1\Bigg)^{1/2}\\
    &> \beta,
\end{align*}
provided that 
\begin{align}\label{equation: chi-squared bound_}
    \mathbb E_{P_0\otimes P_0}\bigg[\bigg(\frac{d\mathbb P_{\mu_{\underline{\epsilon}}}(\mathbf X, \mathbf Y)}{d\mathbb P_{P_0\otimes P_0}(\mathbf X, \mathbf Y)}\bigg)^2\bigg] < 1+4(1-\alpha-\beta-\eta)^2.
\end{align}
Since $\mathcal P_1(\underline{\epsilon}, \mathcal C)\subseteq\mathcal P_1(\epsilon_n, \mathcal C) $ for all $\epsilon_n \leq \underline{\epsilon}$, we have $R^*(\epsilon_n) \geq R^*(\underline{\epsilon}) > \beta$ for all $\epsilon_n \leq \underline{\epsilon}$, which implies $\epsilon_n^* \geq \underline{\epsilon}$.

Therefore, in order to derive the lower bound for $\epsilon_n^*$, it suffices to find a distribution $P_0$ and a probability measure $\mu_{\underline{\epsilon}}$ satisfying the conditions in \Cref{lemma: lower bound for two sample testing}. A straightforward way to construct such $\mu_{\underline{\epsilon}}$ is to consider a mixture over a family of paired distributions where one distribution is fixed as $P_0$ and the other distribution varies in a family of distributions that are separated from $P_0$ by more than $\underline{\epsilon}$ with respect to the distance of interest. In other words, we consider a family of paired distributions $\{(Q_{a_n}, P_0)\}_{a_n \in \Lambda_n}$, where $\Lambda_n$ is an index set, and we construct $\mu_{\underline{\epsilon}}$ as assigning a prior distribution $\nu_{\underline{\epsilon}}$ on $\Lambda_n$. In that case, note that the second moment condition in \Cref{equation: chi-squared bound_} can be simplified as follows. Suppose that $Q_{a_n}$ is absolutely continuous with respect to $P_0$ for each $a_n \in \Lambda_n$, and then
\begin{align*}
    \frac{d\mathbb P_{Q_{a_n}\otimes P_0}}
    {d\mathbb P_{P_0\otimes P_0}}(\mathbf X,\mathbf Y)
    &=
    \frac{d\left(Q_{a_n}^{\otimes n}\otimes P_0^{\otimes m}\right)}
    {d\left(P_0^{\otimes n}\otimes P_0^{\otimes m}\right)}(\mathbf X,\mathbf Y) \\
    &=
    \frac{dQ_{a_n}^{\otimes n}}{dP_0^{\otimes n}}(\mathbf X)
    \frac{dP_0^{\otimes m}}{dP_0^{\otimes m}}(\mathbf Y) \\
    &=
    \prod_{i=1}^n \frac{dQ_{a_n}}{dP_0}(X_i) \prod_{j=1}^m \frac{dP_0}{dP_0}(Y_j) \\
    &=
    \prod_{i=1}^n \frac{dQ_{a_n}}{dP_0}(X_i).
\end{align*}
Therefore, if $P_0$ and $Q_{a_n}$ have densities $p_0$ and $q_{a_n}$ with respect to the Lebesgue measure, we obtain
\begin{equation*}
    \begin{aligned}
    \mathbb E_{P_0\otimes P_0}\bigg[\bigg(\frac{d\mathbb P_{\mu_{\underline{\epsilon}}}(\mathbf X, \mathbf Y)}{d\mathbb P_{P_0\otimes P_0}(\mathbf X, \mathbf Y)}\bigg)^2\bigg]&= \mathbb E_{P_0^{\otimes n}}\Bigg[\Bigg(\mathbb E_{A_n \sim \nu_{\underline{\epsilon}}} \bigg[\prod_{i=1}^n \frac{dQ_{A_n}}{dP_0}(X_i)\bigg]\Bigg)^2\Bigg]\\
        &= \mathbb E_{\mathbf p_0}\Bigg[\Bigg(\frac{\mathbf q(\mathbf X)}{\mathbf p_0(\mathbf X)}\Bigg)^2\Bigg],
    \end{aligned}
\end{equation*}
where we denote $\mathbf p_0(\mathbf x) = \prod_{i=1}^n p_0(x_i)$ and $\mathbf q(\mathbf x) = \mathbb E_{A_n \sim \nu_{\underline{\epsilon}}} \big[\prod_{i=1}^n q_{A_n}(x_i)\big]$.
Note that the above construction can be extended to the growing $d$ setting in a straightforward manner, and the condition in \Cref{equation: chi-squared bound_} is then simplified as
\begin{align}\label{equation: chi-squared bound}
\mathbb E_{\mathbf p_0^{(n)}}\Bigg[\Bigg(\frac{\mathbf q^{(n)}(\mathbf X^{(n)})}{\mathbf p_0^{(n)}(\mathbf X^{(n)})}\Bigg)^2\Bigg] < 1 + 4(1-\alpha-\beta-\eta)^2.
\end{align}

\paragraph{General recipe for the construction of $\{q_{a_n}^{(n)}\}_{a_n \in \Lambda_n}$} Now, we introduce a general way of construction of $\{q_{a_n}^{(n)}\}_{a_n \in \Lambda_n}$, which is widely used in the literature;
see, for example, \citet{schrab2023mmdaggregated,li2024optimality}. Given $p_0^{(n)}$,  we construct $q_{a_n}^{(n)}$ as follows. First, assume there is a cube $U_d \in \mathbf R^d$ such that $\inf_{x\in U_d} p_0^{(n)}(x) \geq c_0 > 0$ for some constant $c_0$ that does not depend on $n$. For ease of analysis, we assume $U_d = [0,1]^d$. If such cube is $x_0+l[0,1]^d$ for some $x_0 \in \mathbb R^d$ and $l>0$, we can simply replace $x$ by $(x-x_0)/l$ in the following construction.

For each $n$, choose a positive integer $b_n$, and let
$$
\mathcal K_n = \{0,1,2,\dots, b_n-1\}^d,\quad B_n:=|\mathcal K_n|=b_n^d.
$$
We partition $U_d$ into $B_n$ cubes 
$$
U_{n,k} = \prod_{j=1}^d \bigg(\frac{k_j}{b_n}, \frac{k_j+1}{b_n}\bigg),\quad k=(k_1,\dots, k_d) \in \mathcal K_n.
$$
\begin{assumption}\label{assumption: bump functions}
Now, consider a family of measurable ``bump'' functions $\{\psi_{n,k}\}_{k\in \mathcal K_n}$ such that
\begin{enumerate}
    \item $\mathrm{supp}(\psi_{n,k}) \subset U_{n,k}$ for each $k\in \mathcal K_n$.
    \item $\int \psi_{n,k}(x) dx = 0$ for each $k\in \mathcal K_n$.
    \item $\mathrm{supp}(\psi_{n,k})$ are disjoint for different $k\in \mathcal K_n$.
    \item (Additional) the shape of $\psi_{n,k}$ for different $k$ is the same, i.e., there exists a function $\psi_n$ such that $\psi_{n,k}(x) = \psi_n(b_nx-k)$ for each $k\in \mathcal K_n$.
\end{enumerate}
\end{assumption}
We will justify the existence of such family of functions later. Let $a_n=(a_{n,k})_{k\in \mathcal K_n} \in \{-1,1\}^{B_n}$, and we assign a prior $\nu_n$ on $\{-1,1\}^{B_n}$ as the uniform distribution, i.e., define $A_n = (A_{n,k})_{k\in \mathcal K_n}$, where $A_{n,k}$ are i.i.d. Rademacher random variables, and let $\nu_n$ be the distribution of $A_n$. We construct $q_{a_n}^{(n)}$ as
\begin{align}\label{equation: perturbation densities}
q_{a_n}^{(n)}(x) := p_0^{(n)}(x) + \omega_n \sum_{k\in \mathcal K_n} a_{n,k} \psi_{n,k}(x),
\end{align}
where $\omega_n > 0$ is a sequence of perturbation level that will be specified later.
Then, define the $n$-sample product densities as
\begin{align*}
\mathbf p_0^{(n)}(\mathbf x^{(n)}) = \prod_{i=1}^n p_0^{(n)}(x_i^{(n)}),\quad \mathbf q_{a_n}^{(n)}(\mathbf x^{(n)}) = \prod_{i=1}^n q_{a_n}^{(n)}(x_i^{(n)}),
\end{align*}
and the mixture distribution as
\begin{align*}
\mathbf q^{(n)}(\mathbf x^{(n)}) = \mathbb E_{A_n \sim \nu_n} \big[\mathbf q_{A_n}^{(n)}(\mathbf x^{(n)})\big] = 2^{-B_n} \sum_{a_n \in \{-1,1\}^{B_n}} \mathbf q_{a_n}^{(n)}(\mathbf x^{(n)}).
\end{align*}
\paragraph{Further analysis of the $\chi^2$-divergence bound}
Getting back to the $\chi^2$-divergence bound in \eqref{equation: chi-squared bound}, we derive an upper bound for the left-hand side under the above construction. 
\begin{assumption}\label{assumption: nonnegative perturbation densities}
    Every $q_{a_n}^{(n)}$ defined in \Cref{equation: perturbation densities} is a valid density function, i.e., $q_{a_n}^{(n)} \geq 0$ a.e. and $\int q_{a_n}^{(n)}(x) dx = 1$ for each $a_n \in \{-1,1\}^{B_n}$.
\end{assumption}
For each $k\in \mathcal K_n$, define $$v_{n,k} := \int \frac{\psi_{n,k}(x)^2}{p_0^{(n)}(x)} dx.$$ Here and below, quotients with denominator $p_0^{(n)}(x)$ or $p_0^{(n)}(x)^2$ are set to zero where $p_0^{(n)}(x)=0$.
Now, we claim that
\begin{align}\label{equation: chi-squared bound final}
    \mathbb E_{\mathbf p_0^{(n)}}\Bigg[\Bigg(\frac{\mathbf q^{(n)}(\mathbf X^{(n)})}{\mathbf p_0^{(n)}(\mathbf X^{(n)})}\Bigg)^2\Bigg] \leq \exp\bigg(\frac{1}{2}B_n n^2 \omega_n^4 \max_{k\in \mathcal K_n} v^2_{n,k}\bigg),
\end{align}
which has been shown in the previous literature, e.g., see \citet{li2024optimality,ingster1987minimax}. For completeness, we provide a proof of \Cref{equation: chi-squared bound final} in \Cref{appendix: proof of chi-squared bound final}.
With \Cref{equation: chi-squared bound} in place, if we have
\begin{align}\label{equation: chi-squared bound final condition}
b_n^d n^2 \omega_n^4 \max_{k\in \mathcal K_n} v^2_{n,k} \leq c(\alpha,\beta,\eta),
\end{align}
where $c(\alpha,\beta,\eta) = 2\log(1+4(1-\alpha-\beta-\eta)^2)$,
then, provided that $\mu_{\underline{\epsilon}}(\mathcal P_1(\underline{\epsilon},\mathcal C))\geq1-\eta$ also holds, \Cref{lemma: lower bound for two sample testing} gives $R^*(\epsilon_n)>\beta$ for all $0<\epsilon_n\leq\underline{\epsilon}$. The remaining task is to choose the bump functions and perturbation parameters satisfying \Cref{assumption: bump functions} and \Cref{assumption: nonnegative perturbation densities}, so that the paired alternatives belong to $\mathcal P_1(\underline{\epsilon},\mathcal C)$ with prior probability at least $1-\eta$.

\subsection{Proof of \Cref{equation: chi-squared bound final}}\label{appendix: proof of chi-squared bound final}
Let us denote 
$$
\zeta_{n,k}(x) :=\frac{\psi_{n,k}(x)}{p_0^{(n)}(x)}.
$$

Then, 
$$
\frac{\mathbf q^{(n)}(\mathbf X^{(n)})}{\mathbf p_0^{(n)}(\mathbf X^{(n)})}=\mathbb E_{A_n \sim \nu_n} \bigg[\prod_{i=1}^n \bigg(1 + \omega_n \sum_{k\in \mathcal K_n} A_{n,k} \zeta_{n,k}(X_i^{(n)})\bigg)\bigg].
$$
Let $A_n'$ be an independent copy of $A_n$. Note that
$$
\mathbb E_{\mathbf p_0^{(n)}}\Bigg[\Bigg(\frac{\mathbf q^{(n)}(\mathbf X^{(n)})}{\mathbf p_0^{(n)}(\mathbf X^{(n)})}\Bigg)^2\Bigg] = \mathbb E_{A_n, A_n' \sim \nu_n} \Bigg[\mathbb E_{\mathbf p_0^{(n)}} \Bigg\{\prod_{i=1}^n \bigg(1 + \omega_n \sum_{k\in \mathcal K_n} A_{n,k} \zeta_{n,k}(X_i^{(n)})\bigg)\bigg(1 + \omega_n \sum_{k\in \mathcal K_n} A'_{n,k} \zeta_{n,k}(X_i^{(n)})\bigg)\Bigg\}\Bigg],
$$
and since $X_i^{(n)}$ are i.i.d. samples from $p_0^{(n)}$, we have
$$
\mathbb E_{\mathbf p_0^{(n)}}\Bigg[\Bigg(\frac{\mathbf q^{(n)}(\mathbf X^{(n)})}{\mathbf p_0^{(n)}(\mathbf X^{(n)})}\Bigg)^2\Bigg] = \mathbb E_{A_n, A_n' \sim \nu_n} \Bigg[\Bigg(\int \bigg(1 + \omega_n \sum_{k\in \mathcal K_n} A_{n,k} \zeta_{n,k}(x)\bigg)\bigg(1 + \omega_n \sum_{k\in \mathcal K_n} A'_{n,k} \zeta_{n,k}(x)\bigg)p_0^{(n)}(x) dx\Bigg)^n\Bigg].
$$
Now, we focus on the inner expectation. Note that
\begin{align*}
    \int p_0^{(n)}(x) dx &= 1,\\
    \int \zeta_{n,k}(x) p_0^{(n)}(x) dx &= \int \psi_{n,k}(x) dx = 0,\\
    \int \zeta_{n,k}(x) \zeta_{n,k'}(x) p_0^{(n)}(x) dx &= \int \frac{\psi_{n,k}(x) \psi_{n,k'}(x)}{p_0^{(n)}(x)} dx = 0, \quad \text{for } k\neq k',\quad(\because \text{supports are disjoint})\\
    \int \zeta_{n,k}(x)^2 p_0^{(n)}(x) dx &= \int \frac{\psi_{n,k}(x)^2}{p_0^{(n)}(x)} dx = v_{n,k}.
\end{align*}
Therefore,
$$
\int \bigg(1 + \omega_n \sum_{k\in \mathcal K_n} A_{n,k} \zeta_{n,k}(x)\bigg)\bigg(1 + \omega_n \sum_{k\in \mathcal K_n} A'_{n,k} \zeta_{n,k}(x)\bigg)p_0^{(n)}(x) dx = 1 + \omega_n^2 \sum_{k\in \mathcal K_n} A_{n,k} A'_{n,k} v_{n,k},
$$
and this implies
$$
\mathbb E_{\mathbf p_0^{(n)}}\Bigg[\Bigg(\frac{\mathbf q^{(n)}(\mathbf X^{(n)})}{\mathbf p_0^{(n)}(\mathbf X^{(n)})}\Bigg)^2\Bigg] = \mathbb E_{A_n, A_n' \sim \nu_n} \Bigg[\Bigg(1 + \omega_n^2 \sum_{k\in \mathcal K_n} A_{n,k} A'_{n,k} v_{n,k}\Bigg)^n\Bigg].
$$
Observe that
$$
1 + \omega_n^2 \sum_{k\in \mathcal K_n} A_{n,k} A'_{n,k} v_{n,k}=\int\frac{q_{A_n}^{(n)}(x) q_{A_n'}^{(n)}(x)}{p_0^{(n)}(x)^2}p_0^{(n)}(x) dx \geq 0,
$$
since we assume $q_{a_n}^{(n)}$ is a valid density function for each $a_n \in \{-1,1\}^{B_n}$. Since $1+x\leq e^x$ holds for every $x\in\mathbb R$ and the preceding display ensures $1+x\geq0$, we obtain
\begin{align*}
\mathbb E_{\mathbf p_0^{(n)}}\Bigg[\Bigg(\frac{\mathbf q^{(n)}(\mathbf X^{(n)})}{\mathbf p_0^{(n)}(\mathbf X^{(n)})}\Bigg)^2\Bigg] &\leq \mathbb E_{A_n, A_n' \sim \nu_n} \Bigg[\exp\bigg(n \omega_n^2 \sum_{k\in \mathcal K_n} A_{n,k} A'_{n,k} v_{n,k}\bigg)\Bigg]\\
&= \mathbb E_{\tilde A_{n,k}} \Bigg[\exp\bigg(n \omega_n^2 \sum_{k\in \mathcal K_n} \tilde A_{n,k} v_{n,k}\bigg)\Bigg],
\end{align*}
where $\tilde A_{n,k} = A_{n,k} A'_{n,k}$ for each $k\in \mathcal K_n$.
Observe that $\tilde A_{n,k} = A_{n,k} A'_{n,k}$ are again i.i.d. Rademacher random variables, and thus
\begin{align*}
\mathbb E_{\tilde A_{n,k}} \Bigg[\exp\bigg(n \omega_n^2 \sum_{k\in \mathcal K_n} \tilde A_{n,k} v_{n,k}\bigg)\Bigg] &= \prod_{k\in \mathcal K_n} \mathbb E_{\tilde A_{n,k}} \Bigg[\exp\bigg(n \omega_n^2 \tilde A_{n,k} v_{n,k}\bigg)\Bigg]\\ 
&= \prod_{k\in \mathcal K_n} \cosh(n \omega_n^2 v_{n,k}) \\
&\leq \prod_{k\in \mathcal K_n} \exp\bigg(\frac{1}{2} n^2 \omega_n^4 v_{n,k}^2\bigg) \\
&\leq \exp\bigg(\frac{1}{2}B_n n^2 \omega_n^4 \max_{k\in \mathcal K_n} v^2_{n,k}\bigg),
\end{align*}
where the first equality holds since $\tilde A_{n,k}$ are independent, the second equality holds since $\tilde A_{n,k}$ are Rademacher, and the inequality holds since $\cosh(x) \leq e^{x^2/2}$ for each $x\in \R$.

\section{Proofs of Theorems in Section 4 and Section 5}
\label{sec:app:proofs}
\subsection{Proof of \Cref{theorem: AOS approximation on product of characteristic kernels}}\label{proof: AOS approximation on product of characteristic kernels}
Now, we show the approximation error bound. Let us denote $\tilde k_i=\sum_{r_i=1}^{R_i} \tilde k_{i,r_i}$ as the $(R_i,\delta_i)$-APS approximation of $k_i$ for each $i=1,\ldots,d$. 
Note that we have the telescoping decomposition
$$
\prod^d_{i=1} a_i-\prod^d_{i=1} b_i=\sum_{i=1}^d(a_i-b_i)\bigg(\prod_{j=1}^{i-1} a_j\bigg)\bigg(\prod_{j=i+1}^d b_j\bigg),
$$
and thus
\begin{align*}
\bigg|\prod^d_{i=1} a_i-\prod^d_{i=1} b_i\bigg|&\le \sum_{i=1}^d|a_i-b_i|\bigg(\prod_{j=1}^{i-1} |a_j|\bigg)\bigg(\prod_{j=i+1}^d |b_j|\bigg)\\
&\le \sum_{i=1}^d|a_i-b_i|\bigg(\prod_{j=1}^{i-1} |a_j|\bigg)\bigg(\prod_{j=i+1}^d (|a_j|+|a_j-b_j|)\bigg)
\end{align*}
holds for any $a_i,b_i\in\mathbb R$ for $i=1,\ldots,d$. Let $A:=\{i\in[d]:\delta_i>0\}$ and $m:=|A|$. Plugging in $a_i=k_i(x_i,y_i)$ and $b_i=\tilde k_i(x_i,y_i)$, we have
\begin{align*}
\bigg|\prod^d_{i=1} k_i(x_i,y_i)-\prod^d_{i=1} \tilde k_i(x_i,y_i)\bigg| &\leq \sum_{i=1}^d\delta_i\bigg(\prod_{j=1}^{i-1} U_j\bigg)\bigg(\prod_{j=i+1}^d (U_j+\delta_j)\bigg)\\
&= \sum_{i\in A}\delta_i\bigg(\prod_{j=1}^{i-1} U_j\bigg)\bigg(\prod_{j=i+1}^d (U_j+\delta_j)\bigg)\\
&\leq \sum_{i\in A}\delta_i\bigg(\prod_{j\neq i} (U_j+\delta_j)\bigg)\\
&\leq\sum_{i\in A}\delta_i\bigg(\prod_{j\neq i,\,j\in A}(U+\delta_{\max})\prod_{j\neq i,\,j\in A^c}U_j\bigg)\\
&=\sum_{i\in A}\delta_i(U+\delta_{\max})^{m-1}\prod_{j\in A^c} U_j\\
&\leq\bigg(\prod_{j\in A^c} U_j\bigg)m\delta_{\max}(U+\delta_{\max})^{m-1}.
\end{align*}

Lastly, we check $\tilde k$ is indeed a sum of $\prod_{i=1}^d R_i$ many OS kernels. Note that
\begin{align*}
\prod_{i=1}^d \tilde k_i(x_i,y_i) = \prod_{i=1}^d \bigg(\sum_{r_i=1}^{R_i} \tilde k_{i,r_i}(x_i,y_i)\bigg) = \sum_{r_1=1}^{R_1}\cdots\sum_{r_d=1}^{R_d} \prod_{i=1}^d \tilde k_{i,r_i}(x_i,y_i),
\end{align*}
and thus it suffices to check that $\prod_{i=1}^d \tilde k_{i,r_i}(x_i,y_i)$ is an OS kernel for any $r_1,\ldots,r_d$. Observe that for each $r_1,\ldots,r_d$ and each $i$, $\tilde k_{i,r_i}(x_i,y_i)$ is PS kernel, and thus there exist functions $u_{+,r_i},u_{-,r_i},v_{+,r_i},v_{-,r_i}$ defined on $\mathbb R$ such that
\begin{align*}
\tilde k_{i,r_i}(x_i,y_i)=\mathbf 1\{y_i \leq x_i\}u_{+,r_i}(x_i)v_{+,r_i}(y_i)+\mathbf 1\{y_i > x_i\}u_{-,r_i}(x_i)v_{-,r_i}(y_i).
\end{align*}
Consider $s=(s_1,\ldots,s_d)\in\{+,-\}^d$, then we have
\begin{align*}
&\quad\prod_{i=1}^d \tilde k_{i,r_i}(x_i,y_i)\\
&=\prod_{i=1}^d \bigg(\mathbf 1\{y_i \leq x_i\}u_{+,r_i}(x_i)v_{+,r_i}(y_i)+\mathbf 1\{y_i > x_i\}u_{-,r_i}(x_i)v_{-,r_i}(y_i)\bigg)\\
&=\prod_{i=1}^d \bigg(\mathbf 1\{\mathrm{sign}(y_i-x_i)= -\}u_{+,r_i}(x_i)v_{+,r_i}(y_i)+\mathbf 1\{\mathrm{sign}(y_i-x_i)= +\}u_{-,r_i}(x_i)v_{-,r_i}(y_i)\bigg)\\
&=\sum_{s\in\{+,-\}^d}\prod_{i=1}^d \bigg(\mathbf 1\{\mathrm{sign}(y_i-x_i)= s_i\}u_{s^-_i,r_i}(x_i)v_{s^-_i,r_i}(y_i)\bigg)\\
&=\sum_{s\in\{+,-\}^d}\mathbf 1\{\mathrm{sign}(y_i-x_i)= s_i, \forall i\}\bigg(\prod_{i=1}^d u_{s^-_i,r_i}(x_i)\bigg)\prod_{i=1}^d\bigg(v_{s^-_i,r_i}(y_i)\bigg),
\end{align*}
where we use the notation $s^-_i$ to denote the opposite sign of $s_i$. We complete the proof by taking
$$
f_s(x)=\prod_{i=1}^d u_{s^-_i,r_i}(x_i),\quad g_s(y)=\prod_{i=1}^d v_{s^-_i,r_i}(y_i).
$$

\subsection{Details on \Cref{table: APS approximation of characteristic kernels}}\label{sec: details on table}

In this section we provide a detailed lemma which expands on Table~\ref{table: APS approximation of characteristic kernels} with general $\delta$.
\begin{lemma}[APS kernel approximation of characteristic kernels]\label{lemma: APS approximation of characteristic kernels}
    The following characteristic kernels allows APS approximation with the following $(R,\delta)$:
    \begin{enumerate}
        \item Laplace kernel: $k(x,y) = \frac{1}{2} e^{-|x-y|}$ is $(1,0)$-APS kernel.
        \item Mat\'ern kernel with half-integer parameter $\nu=p+1/2$: $k(x,y) = \frac{2^{1-\nu}}{\Gamma(\nu)}\big( \sqrt{2\nu}|x-y| \big)^\nu K_\nu\big(\sqrt{2\nu}|x-y| \big)$ is $(p+1,0)$-APS kernel, where $p$ is a non-negative integer, and $K_\nu$ is the modified Bessel function of the second kind.
        \item Gaussian kernel: $k(x,y) = \frac{1}{\sqrt{\pi}} e^{-|x-y|^2}$ is $\big(\lceil C_{\delta_0}\log(1/\delta)\rceil,\,\delta\big)$-APS kernel for any $\delta\in(0,\delta_0]$, where $\delta_0 \in (0,1)$ is a fixed constant and $C_{\delta_0}>0$ is a constant that depends on $\delta_0$.
        \item Inverse multiquadric kernel: $k(x,y) = (1+|x-y|^2/c^2)^{-\gamma}$ is $\big(\lceil C_{\gamma,\delta_0}\log^3(1/\delta)\rceil,\,\delta\big)$-APS kernel for any $\delta\in(0,\delta_0]$, where $\delta_0 \in (0,1)$ is a fixed constant and $C_{\gamma,\delta_0}>0$ is a constant that depends on $\gamma>0$ and $\delta_0 \in (0,1)$.
    \end{enumerate}
\end{lemma}

\subsection{Proof of \Cref{lemma: APS approximation of characteristic kernels}}\label{proof: APS approximation of characteristic kernels}

\subsubsection{Mat\'ern kernel with half-integer parameter $\nu=p+1/2$}\label{proof: Matern APS approximation guarantee}

\begin{proof}
Write $r=|x-y|$ and $\lambda=\sqrt{2\nu}=\sqrt{2p+1}$. For half-integer smoothness $\nu=p+1/2$, the Mat\'ern kernel admits the closed-form representation
\begin{align*}
k_\nu(x,y)=e^{-\lambda r}P_p(\lambda r),
\end{align*}
where $P_p(t)=\frac{p!}{(2p)!}\sum_{j=0}^p \frac{(p+j)!}{j!(p-j)!}(2t)^{p-j}$ is a polynomial of degree $p$. Hence there exist constants $c_0,\ldots,c_p$ such that
\begin{align*}
k_\nu(x,y)=e^{-\lambda |x-y|}\sum_{q=0}^p c_q |x-y|^q.
\end{align*}
We show that this kernel can be written as a sum of $p+1$ piecewise separable kernels. On the region $y\le x$, we have $|x-y|=x-y$, and therefore
\begin{align*}
k_\nu(x,y)&=e^{-\lambda(x-y)}\sum_{q=0}^p c_q (x-y)^q\\
&=e^{-\lambda x}e^{\lambda y}\sum_{q=0}^p c_q\sum_{\ell=0}^q\binom q\ell x^{q-\ell}(-y)^\ell\\
&=\sum_{\ell=0}^p\bigg[e^{-\lambda x}\sum_{q=\ell}^p c_q\binom q\ell(-1)^\ell x^{q-\ell}\bigg] e^{\lambda y}y^\ell.
\end{align*}
For each $\ell=0,\ldots,p$, define
\begin{align*}
f_{\ell,-}(x)&=e^{-\lambda x}\sum_{q=\ell}^p c_q\binom q\ell(-1)^\ell x^{q-\ell},\qquad
g_{\ell,-}(y)=e^{\lambda y}y^\ell.
\end{align*}
Similarly, on the region $\{y>x\}$, we have $|x-y|=y-x$, and hence
\begin{align*}
k_\nu(x,y)&=e^{-\lambda(y-x)}\sum_{q=0}^p c_q (y-x)^q\\
&=e^{\lambda x}e^{-\lambda y}\sum_{q=0}^p c_q\sum_{\ell=0}^q\binom q\ell y^{q-\ell}(-x)^\ell\\
&=\sum_{\ell=0}^p\bigg[e^{\lambda x}(-x)^\ell\bigg]\bigg[e^{-\lambda y}\sum_{q=\ell}^p c_q\binom q\ell y^{q-\ell}\bigg].
\end{align*}
For each $\ell=0,\ldots,p$, define
\begin{align*}
f_{\ell,+}(x)&=e^{\lambda x}(-x)^\ell,\qquad
g_{\ell,+}(y)=e^{-\lambda y}\sum_{q=\ell}^p c_q\binom q\ell y^{q-\ell}.
\end{align*}
Define 
\begin{align*}
k_\ell(x,y)=\mathbf 1\{y\le x\} f_{\ell,-}(x)g_{\ell,-}(y)+\mathbf 1\{y>x\} f_{\ell,+}(x)g_{\ell,+}(y),
\end{align*}
for each $\ell=0,\ldots,p$. We observe that $k_\nu(x,y)=\sum_{\ell=0}^p k_\ell(x,y)$ and this completes the proof.

\end{proof}

\subsubsection{Gaussian kernel}\label{proof: Gaussian APS approximation guarantee}

We use the trapezoidal rule \citep{trefethen2014exponentially} to approximate the Gaussian kernel. First, observe that the following lemma holds.
\begin{lemma}\label{lem:soe-gaussian}
Let $\rho\geq0$. For $a>0$, define
\begin{align}\label{eq:grho}
g_\rho(u)=\frac{1}{\sqrt\pi}\exp\!\big((a+iu)^2-2(a+iu)\rho\big).
\end{align}
Then
\begin{align*}
\int_{\mathbb R} g_\rho(u)\,du=e^{-\rho^2}.
\end{align*}
Moreover, for $T\geq1$, set $a=\pi T/4$ and consider the approximation
\begin{align}\label{eq:gaussiansum}
I_T(\rho)=\frac1T\sum_{j\in\mathbb Z}g_\rho\!\bigg(\frac jT\bigg),
\end{align}
then
\begin{align*}
\sup_{\rho\ge0}\big|e^{-\rho^2}-I_T(\rho)\big|\le 3e^{-\pi^2T^2/2}.
\end{align*}
\end{lemma}

\begin{proof}
First, note that
\begin{align}\label{equation: g_rho}
g_\rho(u)=\frac{1}{\sqrt\pi}e^{a^2-2a\rho}e^{-u^2}e^{2iu(a-\rho)}.
\end{align}
Hence
\begin{align*}
\int_{\mathbb R}g_\rho(u)\,du
&=e^{a^2-2a\rho}\int_{\mathbb R}e^{2iu(a-\rho)}\bigg(\frac{1}{\sqrt\pi}e^{-u^2}\bigg)du \\
&=e^{a^2-2a\rho}\mathbb E_{U\sim N(0,1/2)}\Big[e^{2iU(a-\rho)}\Big] \\
&=e^{a^2-2a\rho}e^{-(a-\rho)^2} \quad \big(\because \mathbb E_{X\sim N(0,\sigma^2)}[e^{itX}]=e^{-\sigma^2t^2/2}\big) \\
&=e^{-\rho^2}.
\end{align*}
Similarly, note that
\begin{align*}
\widehat g_\rho(\xi)
&=\frac{1}{\sqrt\pi}e^{a^2-2a\rho}\int_{\mathbb R}e^{-u^2}e^{iu(2a-2\rho-\xi)}du\\
&=e^{a^2-2a\rho}\int_{\mathbb R}e^{iu(2a-2\rho-\xi)}\bigg(\frac{1}{\sqrt\pi}e^{-u^2}\bigg)du \\
&=e^{a^2-2a\rho}e^{-(2a-2\rho-\xi)^2/4} \\
&=\exp\bigg(-\rho^2+\xi(a-\rho)-\frac{\xi^2}{4}\bigg)
\end{align*}

By Fourier inversion,
\begin{align*}
g_\rho(u)=\frac1{2\pi}\int_{\mathbb R}\widehat g_\rho(\xi)e^{iu\xi}\,d\xi.
\end{align*}
Thus
\begin{align*}
I_T(\rho)
&=\frac1T\sum_{j\in\mathbb Z}g_\rho\!\bigg(\frac jT\bigg) \\
&=\frac1{2\pi T}\int_{\mathbb R}\widehat g_\rho(\xi)\sum_{j\in\mathbb Z}e^{i\xi j/T}\,d\xi\\
&=\sum_{\ell\in\mathbb Z}\widehat g_\rho(2\pi T\ell), 
\end{align*}
where the last step uses the Poisson sum distribution identity:
\begin{align*}
\sum_{j\in\mathbb Z}e^{i\xi j/T}=2\pi T\sum_{\ell\in\mathbb Z}\delta(\xi-2\pi T\ell)
\end{align*}
where $\delta$ is the Dirac delta distribution. Since $\widehat g_\rho(0)=e^{-\rho^2},$
the discretization error is
\begin{align*}
&\quad I_T(\rho)-e^{-\rho^2}\\
&=\sum_{\ell\ne0}\widehat g_\rho(2\pi T\ell)\\
&=\sum_{\ell\geq 1}\widehat g_\rho(2\pi T\ell)+\sum_{\ell\leq -1}\widehat g_\rho(2\pi T\ell)\\
&=\sum_{\ell\geq 1}\widehat g_\rho(2\pi T\ell)+\sum_{p\geq 1}\widehat g_\rho(-2\pi Tp)\\
&=\sum_{\ell\geq 1}\exp\!\Big(-\rho^2+2\pi T\ell(a-\rho)-\pi^2T^2\ell^2\Big)+\sum_{p\geq 1}\exp\!\Big(-\rho^2-2\pi Tp(a-\rho)-\pi^2T^2p^2\Big)\\
&\leq \sum_{\ell\geq 1}\exp\!\Big(2\pi T\ell a-\pi^2T^2\ell^2\Big)+\sum_{p\geq 1}\exp\!\Big(-2\pi T p a\Big),\quad (\because -(\rho-\pi T p)^2\leq 0)
\end{align*}
Now set $a=\pi T/4$. Then, since $\ell(\ell-1/2)\geq \ell/2$ for all $\ell\geq 1$,
\begin{align*}
\sum_{\ell\geq 1}\exp\!\Big(2\pi T\ell a-\pi^2T^2\ell^2\Big)
&=\sum_{\ell\geq 1}\exp\!\Big(-\pi^2T^2\ell(\ell-1/2)\Big) \\
&\le \sum_{\ell\geq 1}\exp\!\Big(-\frac{\pi^2T^2\ell}{2}\Big) \\
&=\frac{e^{-\pi^2T^2/2}}{1-e^{-\pi^2T^2/2}}
\end{align*}

On the other hand,
\begin{align*}
\sum_{p\geq 1}\exp\!\Big(-2\pi T p a\Big)
&=\sum_{p\geq 1}\exp\!\Big(-\pi^2T^2p/2 \Big) \\
&=\frac{e^{-\pi^2T^2/2}}{1-e^{-\pi^2T^2/2}}
\end{align*}

Therefore, we combine the two bounds to get
\begin{align*}
\sup_{\rho\ge0}\big|e^{-\rho^2}-I_T(\rho)\big|\leq \frac{2q}{1-q},\quad \text{where } q=e^{-\pi^2T^2/2},
\end{align*}
which is bounded by $3q$, since we have $q\leq 1/3$ from the assumption $T\geq 1$. 

\end{proof}

\begin{lemma}\label{lem:truncated_soe_gaussian}
Let $\rho\geq0$, $T\geq1$, and $M>0$, and set $a=\pi T/4$ in the definition of $g_\rho$. Assume for simplicity that $MT\in\mathbb N$, and define
\begin{align*}
I_{T,M}(\rho)=\frac1T\sum_{|j|\le MT}g_\rho\!\bigg(\frac jT\bigg).
\end{align*}
If $M\ge\frac 34 \pi T$, then
\begin{align*}
\sup_{\rho\ge0}\big|e^{-\rho^2}-I_{T,M}(\rho)\big|\leq 4e^{-\pi^2T^2/2}.
\end{align*}
\end{lemma}

\begin{proof}
We decompose
\begin{align*}
\big|e^{-\rho^2}-I_{T,M}(\rho)\big|
&\le \big|e^{-\rho^2}-I_T(\rho)\big|+\big|I_T(\rho)-I_{T,M}(\rho)\big|.
\end{align*}
By Lemma~\ref{lem:soe-gaussian},
\begin{align*}
\sup_{\rho\ge0}\big|e^{-\rho^2}-I_T(\rho)\big|\le 2e^{-\pi^2T^2/2}.
\end{align*}

It remains to bound the truncation error arising from the truncation at $M$. Recall \Cref{equation: g_rho}:
\begin{align*}
g_\rho(u)=\frac1{\sqrt\pi}e^{a^2-2a\rho}e^{-u^2}e^{2iu(a-\rho)}=e^{-2a\rho}\cdot\frac{e^{a^2}}{\sqrt\pi}e^{-u^2}e^{2iu(a-\rho)}.
\end{align*}
We have
\begin{align*}
\sup_{\rho\ge0}|g_\rho(u)|\le \frac{e^{a^2}}{\sqrt\pi}e^{-u^2},
\end{align*}
provided that $a\rho\ge0$. 
Therefore
\begin{align*}
\big|I_T(\rho)-I_{T,M}(\rho)\big|
&\le \frac{e^{a^2}}{T\sqrt\pi}\sum_{|j|>MT}e^{-(j/T)^2}.
\end{align*}
Since $u\mapsto e^{-u^2}$ is decreasing on $[0,\infty)$,
\begin{align*}
\frac1T\sum_{|j|>MT}e^{-(j/T)^2}\le 2\int_M^\infty e^{-u^2}\,du.
\end{align*}
Observe that we have the inequality
\begin{align*}
\int_M^\infty e^{-u^2}\,du\le \frac{1}{M}\int_M^\infty ue^{-u^2}\,du\le \frac{e^{-M^2}}{2M}.
\end{align*}
Therefore, the above analysis gives
\begin{align*}
\big|I_T(\rho)-I_{T,M}(\rho)\big|&\le \frac{e^{a^2}}{\sqrt{\pi}} \cdot \frac{1}{T}\sum_{|j|>MT}e^{-(j/T)^2}\\
&\leq \frac{e^{a^2-M^2}}{\sqrt{\pi}M}.
\end{align*}
Note that the above function is decreasing with respect to $M$.
With $a=\pi T/4$ and $M\geq\frac{3\pi}{4}T$,
\begin{align*}
\big|I_T(\rho)-I_{T,M}(\rho)\big|&\le \frac{4}{3\pi^{3/2}T}e^{-\pi^2T^2/2}\\
&\le e^{-\pi^2T^2/2},
\end{align*}

Combining the two estimates gives
\begin{align*}
\sup_{\rho\ge0}\big|e^{-\rho^2}-I_{T,M}(\rho)\big|\leq 3e^{-\pi^2T^2/2}.
\end{align*}
\end{proof}

Now, we show that $I_{T,M}(|x-y|)$ is a sum of $2L+1$ real piecewise separable kernels. Recall \Cref{eq:grho}:
\begin{align}
g_\rho(u)&=\frac{1}{\sqrt\pi}\exp\!\big((a+iu)^2-2(a+iu)\rho\big)\\
&=\frac{1}{\sqrt\pi}e^{a^2-2a\rho}e^{-u^2}e^{2iu(a-\rho)},
\end{align}
and the definition of the truncated approximation:
$$
I_{T,M}(\rho)=\frac1T\sum_{|j|\le MT}g_\rho\!\bigg(\frac jT\bigg).
$$

Note that our choice is $a=\pi T/4$, and $M\geq \frac{3}{4}\pi T$. Let us define $L=MT\in\mathbb N$, and $u_j=j/T$. Pairing the $j$ and $-j$ terms in the truncated trapezoidal approximation gives the following equivalent real-valued expression:
\begin{align*}
I_{T,M}(\rho) &= \frac{e^{a^2-2a\rho}}{T\sqrt{\pi}}\bigg(1+2\sum_{j=1}^L e^{-u_j^2}\cos\big(2u_j(a-\rho)\big)\bigg)\\
&=\frac{e^{a^2}}{T\sqrt{\pi}}e^{-2a\rho}+\sum_{j=1}^L \frac{2e^{a^2-u_j^2}}{T\sqrt{\pi}}e^{-2a\rho}\cos\big(2u_j(a-\rho)\big).
\end{align*}
Define
\begin{align*}
A_0 = \frac{e^{a^2}}{T\sqrt{\pi}}, \qquad A_j = \frac{2e^{a^2-u_j^2}}{T\sqrt{\pi}}, \qquad j=1,\dots,L.
\end{align*}
With $\rho=|x-y|$, we rewrite $I_{T,M}(\rho)$ as
\begin{align*}
I_{T,M}(\rho) = h_0(x,y) + \sum_{j=1}^L h_j(x,y),
\end{align*}
where
\begin{align*}
h_0(x,y) = A_0 e^{-2a|x-y|}, \quad h_j(x,y) = A_j e^{-2a|x-y|}\cos\big(2u_j(a-|x-y|)\big),
\end{align*}
for $j=1,\dots,L$.

The first term can be easily seen to be a real piecewise separable kernel:
\begin{align*}
h_0(x,y) =
\begin{cases}
A_0 e^{-2ax}e^{2ay}, & x\geq y,\\
A_0 e^{2ax}e^{-2ay}, & x<y.
\end{cases}
\end{align*}

For the second term, we have two cases:
\begin{align*}
    h_j(x,y) =
\begin{cases}
A_j e^{-2ax}e^{2ay}\cos\bigl(2u_j(a-x+y)\bigr), & x\geq y,\\
A_j e^{2ax}e^{-2ay}\cos\bigl(2u_j(a+x-y)\bigr), & x<y.
\end{cases}
\end{align*}
On $x\geq y$, using $\cos(\alpha+\beta)=\cos\alpha\cos\beta-\sin\alpha\sin\beta$, this can be written as
\begin{align*}
h_j(x,y) = A_j e^{-2ax}\cos\bigl(2u_j(a-x)\bigr)e^{2ay}\cos(2u_jy) - A_j e^{-2ax}\sin\bigl(2u_j(a-x)\bigr)e^{2ay}\sin(2u_jy).
\end{align*}
On $x<y$, using $\cos(\alpha-\beta)=\cos\alpha\cos\beta+\sin\alpha\sin\beta$, this becomes
\begin{align*}
h_j(x,y) = A_j e^{2ax}\cos\bigl(2u_j(a+x)\bigr)e^{-2ay}\cos(2u_jy) + A_j e^{2ax}\sin\bigl(2u_j(a+x)\bigr)e^{-2ay}\sin(2u_jy).
\end{align*}

Therefore, for each $j=1,\dots,L$, $h_j$ is the sum of two real piecewise separable kernels. More explicitly, write
\begin{align*}
h_j(x,y)=h_{j,c}(x,y)+h_{j,s}(x,y),
\end{align*}
where
\begin{align*}
h_{j,c}(x,y) =
\begin{cases}
A_j e^{-2ax}\cos\bigl(2u_j(a-x)\bigr)e^{2ay}\cos(2u_jy), & x\geq y,\\
A_j e^{2ax}\cos\bigl(2u_j(a+x)\bigr)e^{-2ay}\cos(2u_jy), & x<y,
\end{cases}
\end{align*}
and
\begin{align*}
h_{j,s}(x,y) =
\begin{cases}
- A_j e^{-2ax}\sin\bigl(2u_j(a-x)\bigr)e^{2ay}\sin(2u_jy), & x\geq y,\\
A_j e^{2ax}\sin\bigl(2u_j(a+x)\bigr)e^{-2ay}\sin(2u_jy), & x<y.
\end{cases}
\end{align*}
Thus $I_{T,M}(\rho)$ is the sum of $1+2L=2L+1$ real piecewise separable kernels.

Now, we summarize the above analysis. First, by Lemma~\ref{lem:truncated_soe_gaussian}, we have
\begin{align*}
    \sup_{\rho\ge0}\big|e^{-\rho^2}-I_{T,M}(\rho)\big|\le 3e^{-\pi^2T^2/2}.
\end{align*}
with the choice of $M\geq \frac 34 \pi T$, by Lemma~\ref{lem:truncated_soe_gaussian}, and we showed that $I_{T,M}(\rho)$ is a sum of $2L+1$ real piecewise separable kernels, where $L=MT$.
The Gaussian kernel is $k(x,y)=\frac{1}{\sqrt\pi}e^{-(x-y)^2}$, and we take $\tilde k(x,y)=\frac{1}{\sqrt{\pi}}I_{T,M}(|x-y|)$ as the approximation.
Note that the above analysis gives
\begin{align*}
\sup_{x,y\in\mathbb R}\bigg|k(x,y)-\frac{1}{\sqrt{\pi}}I_{T,M}(|x-y|)\bigg|\le \frac{4}{\sqrt{\pi}}e^{-\pi^2T^2/2}.
\end{align*}

Given a target error $\delta>0$, it suffices to choose $T$ such that
\begin{align*}
    \frac{4}{\sqrt{\pi}}e^{-\pi^2T^2/2}\le \delta.
\end{align*}
A sufficient condition is
\begin{align*}
    T^2\geq \max\bigg\{1,\frac{2}{\pi^2}\log\bigg(\frac{4}{\sqrt{\pi}\delta}\bigg)\bigg\}.
\end{align*}
where the first term comes from $T\geq1$. Choose $T^2$ equal to the preceding maximum, and set
\begin{align*}
L=\left\lceil\frac{3\pi T^2}{4}\right\rceil=\left\lceil\max\left\{\frac{3\pi}{4},\frac{3}{2\pi}\log\frac{4}{\sqrt{\pi}\delta}\right\}\right\rceil,\qquad M=\frac LT.
\end{align*}
Then $MT=L\in\mathbb N$ and $M\geq3\pi T/4$.
This implies that in order to achieve an approximation error of at most $\delta$, it suffices to use 
$$
R=2\bigg\lceil\max\bigg\{\frac{3\pi}{4},\frac{3}{2\pi}\log\bigg(\frac{4}{\sqrt{\pi}\delta}\bigg)\bigg\}\bigg\rceil+1
$$
real piecewise separable kernels in the approximation. Furthermore, if $0<\delta\leq\delta_0<1$, note that
\begin{align*}
R&\leq \frac{3\pi}{2}+\frac{3}{\pi}\log\bigg(\frac{4}{\sqrt{\pi}\delta}\bigg)+2\\
&\leq \frac{3\pi}{2}+\frac{3}{\pi}\log \bigg(\frac{4}{\sqrt{\pi}}\bigg) +2 +\frac{3}{\pi}\log\bigg(\frac{1}{\delta}\bigg)\\
&\leq \bigg[\frac{3}{\pi}+\frac{\frac{3\pi}{2}+\frac{3}{\pi}\log (4/\sqrt \pi) +2}{\log(1/\delta)}\bigg]\log\bigg(\frac{1}{\delta}\bigg)\\
&\leq \bigg[\frac{4}{\pi}+\frac{\frac{3\pi}{2}+\frac{3}{\pi}\log (4/\sqrt \pi) +2}{\log(1/\delta_0)}\bigg]\log\bigg(\frac{1}{\delta}\bigg)\\
&\leq c(\delta_0)\log\bigg(\frac{1}{\delta}\bigg).
\end{align*}
For example, if $\delta_0=0.1$, then we note that $c(\delta_0)\leq 5$.

\subsubsection{Inverse multiquadric kernel}\label{proof: inverse multiquadric APS approximation guarantee}

The proof procedure is similar to that in \Cref{proof: Gaussian APS approximation guarantee}. Let
$$
K_{\gamma,c}(u)=\bigg(1+\frac{u^2}{c^2}\bigg)^{-\gamma},
$$
for $c>0$ and $\gamma>0$. Let us denote $A:=1+\frac{u^2}{c^2}$. By Gamma function identity, we have
\begin{align*}
A^{-\gamma}=\frac{1}{\Gamma(\gamma)}\int_0^\infty t^{\gamma-1}e^{-tA}\,dt,
\end{align*}
which implies that
\begin{align*}
K_{\gamma,c}(u) &= \frac{1}{\Gamma(\gamma)}\int_0^\infty t^{\gamma-1}e^{-t}e^{-\frac{t}{c^2}u^2}dt\\
    &=\frac{1}{\Gamma(\gamma)}\int_{-\infty}^\infty e^{\gamma s -e^s}e^{-u^2e^s/c^2}ds\quad (\text{by taking } t=e^s).
\end{align*}
Now, we apply the trapezoidal approximation to the above integral. For $T\geq 1$, define
\begin{align*}
I_T(u) = \frac{1}{\Gamma(\gamma)T}\sum_{j\in\mathbb Z} e^{\gamma j/T -  e^{j/T}}e^{-e^{j/T}u^2/c^2 },
\end{align*}
and observe that this is a Gaussian mixture,
\begin{align*}
I_T(u) = \sum_{j\in\mathbb Z} w_j e^{-\alpha_j u^2},
\end{align*}
where $w_j = \frac{1}{\Gamma(\gamma)T} \exp({\gamma j/T - e^{j/T}}),$ and $\alpha_j = e^{j/T}/c^2$. Now, consider a Fourier transform of the target function $F_A(s)=e^{\gamma s - Ae^s}$ in $K_{\gamma,c}(u)$:
\begin{align*}
\widehat F_A(\xi) &= \int_{-\infty}^\infty e^{\gamma s - Ae^s}e^{-i\xi s}ds\\
&=\int_{-\infty}^\infty e^{(\gamma - i\xi) s - Ae^s}ds\\
&=\int_0^\infty t^{\gamma - i\xi - 1}e^{-At}dt\quad (\text{by taking } t=e^s)\\
&=A^{-\gamma +i\xi}\Gamma(\gamma - i\xi).
\end{align*}
Then, 
\begin{align*}
I_T(u) &= \frac{1}{\Gamma(\gamma)T}\sum_{j\in\mathbb Z} e^{\gamma j/T - e^{j/T}}e^{-e^{j/T}u^2/c^2 }\\
    &=\frac{1}{\Gamma(\gamma)T}\sum_{j\in\mathbb Z} F_A(j/T)\\
    &=\frac{1}{2\pi \Gamma(\gamma)T}\int_{\mathbb R} \widehat F_A(\xi)\sum_{j\in\mathbb Z}e^{i\xi j/T}d\xi\\
    &=\frac{1}{\Gamma(\gamma)}\sum_{\ell\in\mathbb Z} \widehat F_A(2\pi T\ell),
\end{align*}
where the last step uses the Poisson sum distribution identity. Note that $\int_{\mathbb R}F_A(s)ds=\widehat F_A(0) = A^{-\gamma}\Gamma(\gamma)$. Hence, the discretization error is
\begin{align*}
    |I_T(u) - K_{\gamma,c}(u)|
    &=\bigg|I_T(u)-\frac1{\Gamma(\gamma)}\int_{\mathbb R}F_A(s)\,ds\bigg|\\
    &= \frac{1}{\Gamma(\gamma)}\bigg|\sum_{\ell\neq 0} \widehat F_A(2\pi T\ell)\bigg|\\
    &=\frac{1}{\Gamma(\gamma)}\bigg|\sum_{\ell \geq 1} \widehat F_A(2\pi T\ell)+\sum_{p \geq 1} \widehat F_A(-2\pi Tp)\bigg|\\
    &=\frac{1}{\Gamma(\gamma)}\bigg|\sum_{\ell \geq 1} A^{-\gamma + 2\pi i T\ell}\Gamma(\gamma - 2\pi i T\ell)+\sum_{p \geq 1} A^{-\gamma - 2\pi i Tp}\Gamma(\gamma + 2\pi i Tp)\bigg|\\
    &\leq \frac{1}{\Gamma(\gamma)}\bigg[\sum_{\ell \geq 1} A^{-\gamma}|\Gamma(\gamma - 2\pi i T\ell)|+\sum_{p \geq 1} A^{-\gamma}|\Gamma(\gamma + 2\pi i Tp)|\bigg]\\
    &\leq \frac{1}{\Gamma(\gamma)}\bigg[\sum_{\ell \geq 1} |\Gamma(\gamma - 2\pi i T\ell)|+\sum_{p \geq 1} |\Gamma(\gamma + 2\pi i Tp)|\bigg],
\end{align*}
provided that $A\geq 1$. 
Observe that $|\gamma\pm 2\pi i T\ell|\geq 2\pi$ for all $\ell\geq 1$. Also, note that $\arg(\gamma\pm 2\pi i T\ell)\in(-\pi/2,\pi/2)$, and hence we apply Stirling's formula for the gamma function (see e.g., \citet[Theorem C.1]{montgomery2006multiplicative}) to get
\begin{align*}
    |\Gamma(\gamma\pm2\pi i T \ell)|\leq C_\gamma \big(1+|\ell| T\big)^{\gamma -1/2}\exp\bigg(-\pi^2|\ell| T\bigg).
\end{align*}
 We obtain
\begin{align*}
    |I_T(u) - K_{\gamma,c}(u)|
    \leq \frac{2C_\gamma}{\Gamma(\gamma)}\sum_{\ell \geq 1} \big(1+\ell T\big)^{\gamma -1/2}\exp\big(-\pi^2\ell T\big).
\end{align*}
Now, observe that $C'_\gamma:=\sup_{x\geq1}(1+x)^{\gamma-1/2}\exp(-\pi^2x/2)<\infty$, hence
\begin{align*}
    |I_T(u) - K_{\gamma,c}(u)|
    &\leq \frac{2C_\gamma C'_\gamma}{\Gamma(\gamma)}\sum_{\ell \geq 1} \exp\bigg(-\frac{\pi^2}{2}\ell T\bigg)\\
    &=\frac{2C_\gamma C'_\gamma}{\Gamma(\gamma)} \cdot \frac{\exp(-\pi^2 T/2)}{1-\exp(-\pi^2 T/2)}\\
    &\leq C''_\gamma e^{-\pi^2 T/2},
\end{align*}
where $C''_\gamma = 4C_\gamma C'_\gamma/\Gamma(\gamma)$ is a constant depending only on $\gamma$.

We derive truncation error similarly. Let 
$L \in \mathbb N$ as a truncation parameter, and consider the truncated approximation
\begin{align*}
I_{T,L}(u) = \frac{1}{\Gamma(\gamma)T}\sum_{|j|\leq L} e^{\gamma j/T -  e^{j/T}}e^{-e^{j/T}u^2/c^2 }.
\end{align*}

Then, we have
\begin{align*}
|I_T(u)-I_{T,L}(u)|
&\leq \frac{1}{\Gamma(\gamma)T}
\sum_{|j|>L} e^{\gamma j/T-e^{j/T}}e^{-e^{j/T}u^2/c^2}\\
&\leq \frac{1}{\Gamma(\gamma)T}
\sum_{|j|>L} e^{\gamma j/T-e^{j/T}},
\end{align*}
where the last inequality follows from $e^{-e^{j/T}u^2/c^2}\le 1$.

We bound the two tails separately. For the positive tail, define
\[
C_{\gamma,+}:=\sup_{x\ge0}\exp\big((\gamma+1)x-e^x\big)<\infty.
\]
Then, for $j\ge1$,
\[
e^{\gamma j/T-e^{j/T}}
= e^{-j/T}\exp\big((\gamma+1)j/T-e^{j/T}\big)
\le C_{\gamma,+}e^{-j/T}.
\]
Hence
\begin{align*}
\frac1T\sum_{j>L}e^{\gamma j/T-e^{j/T}}
&\le \frac{C_{\gamma,+}}{T}\sum_{j>L}e^{-j/T}\\
&=\frac{C_{\gamma,+}}{T}\cdot \frac{e^{-(L+1)/T}}{1-e^{-1/T}}\\
&\le C'_{\gamma,+}e^{-L/T},
\end{align*}
where $C'_{\gamma,+}$ depends only on $\gamma$, since
$\inf_{T\ge1}T(1-e^{-1/T})>0$.

For the negative tail, writing $j=-m$, we get
\begin{align*}
\frac1T\sum_{j<-L}e^{\gamma j/T-e^{j/T}}
&=\frac1T\sum_{m>L}e^{-\gamma m/T-e^{-m/T}}\\
&\le \frac1T\sum_{m>L}e^{-\gamma m/T}\\
&=\frac1T\cdot \frac{e^{-\gamma(L+1)/T}}{1-e^{-\gamma/T}}\\
&\le C'_{\gamma,-}e^{-\gamma L/T},
\end{align*}
where $C'_{\gamma,-}$ depends only on $\gamma$, since
$\inf_{T\ge1}T(1-e^{-\gamma/T})>0$.

Therefore, if we put $\eta_\gamma=\min\{1,\gamma\}$, then there exists a constant
$C_{2,\gamma}>0$ depending only on $\gamma$ such that
\begin{align*}
\sup_{u\in\mathbb R}|I_T(u)-I_{T,L}(u)|
\le C_{2,\gamma} e^{-\eta_\gamma L/T}.
\end{align*}
Combining this with the discretization estimate gives
\begin{align}\label{eq:rq-finite-gaussian-mixture-error}
\sup_{u\in\mathbb R}|K_{\gamma,c}(u)-I_{T,L}(u)|
\le C_{1,\gamma}e^{-\pi^2T/2}+C_{2,\gamma} e^{-\eta_\gamma L/T},
\end{align}
for some constant $C_{1,\gamma}>0$ depending only on $\gamma$.

Now we choose $T$ and $L$ so that the two terms in
\eqref{eq:rq-finite-gaussian-mixture-error} are sufficiently small. Given
$0<\delta<1$, it suffices to take
\begin{align*}
T= \max\left\{1,\frac{2}{\pi^2}\log\left(\frac{3C_{1,\gamma}}{\delta}\right)\right\},
\end{align*}
and
\begin{align*}
L=\bigg\lceil \max\bigg\{1,\frac{T}{\eta_\gamma}
\log\left(\frac{3C_{2,\gamma}}{\delta}\right)\bigg\}\bigg\rceil.
\end{align*}
With these choices,
\begin{align*}
\sup_{u\in\mathbb R}|K_{\gamma,c}(u)-I_{T,L}(u)|
\le \frac{2\delta}{3}.
\end{align*}

It remains to convert the finite Gaussian mixture $I_{T,L}$ into a sum of
piecewise separable kernels. Recall that
\begin{align*}
I_{T,L}(|x-y|)
=
\sum_{|j|\le L}w_j e^{-\alpha_j(x-y)^2},
\end{align*}
where
\[
w_j=\frac{1}{\Gamma(\gamma)T}\exp(\gamma j/T-e^{j/T}),
\qquad
\alpha_j=\frac{e^{j/T}}{c^2}.
\]
By \Cref{proof: Gaussian APS approximation guarantee}, and by applying the
lemma to the rescaled variables $\sqrt{\alpha_j}x$ and $\sqrt{\alpha_j}y$,
for every $\varepsilon>0$ there exists a sum $\widetilde G_j$ of
$R_G(\varepsilon)$ real piecewise separable kernels such that
\begin{align*}
\sup_{x,y\in\mathbb R}
\left|
e^{-\alpha_j(x-y)^2}-\widetilde G_j(x,y)
\right|
\le \varepsilon,
\end{align*}
where, for every fixed $\delta_0\in(0,1)$ and $0<\varepsilon\le\delta_0$,
\begin{align*}
R_G(\varepsilon)\le C_G(\delta_0)\log\left(\frac1\varepsilon\right).
\end{align*}
The constant $C_G(\delta_0)$ is independent of $\alpha_j$.

Define
\begin{align*}
\widetilde K_{\gamma,c}(x,y)
=
\sum_{|j|\le L}w_j\widetilde G_j(x,y).
\end{align*}
Since each $\widetilde G_j$ is a sum of at most $R_G(\varepsilon)$ real piecewise separable kernels and scalar multiplication preserves piecewise separability, $\widetilde K_{\gamma,c}$ is a sum of at most $(2L+1)R_G(\varepsilon)$ real piecewise separable kernels.

We now bound the approximation error. First note that
\begin{align*}
\sum_{|j|\le L}w_j
\le \sum_{j\in\mathbb Z}w_j
=I_T(0)
\le 1+C_{1,\gamma}e^{-\pi^2T/2}
\le B_\gamma
\end{align*}
for some constant $B_\gamma>0$ depending only on $\gamma$. Hence
\begin{align*}
&\quad
\sup_{x,y\in\mathbb R}
\left|
K_{\gamma,c}(|x-y|)-\widetilde K_{\gamma,c}(x,y)
\right|\\
&\le
\sup_{x,y\in\mathbb R}
\left|
K_{\gamma,c}(|x-y|)-I_{T,L}(|x-y|)
\right|
+
\sum_{|j|\le L}w_j
\sup_{x,y\in\mathbb R}
\left|
e^{-\alpha_j(x-y)^2}-\widetilde G_j(x,y)
\right|\\
&\le \frac{2\delta}{3}+B_\gamma\varepsilon.
\end{align*}
Taking
\begin{align*}
\varepsilon=\frac{\delta}{3B_\gamma},
\end{align*}
we obtain
\begin{align*}
\sup_{x,y\in\mathbb R}
\left|
K_{\gamma,c}(|x-y|)-\widetilde K_{\gamma,c}(x,y)
\right|
\le \delta.
\end{align*}

Finally, we estimate the number of real piecewise separable kernels. With the
above choices,
\begin{align*}
T=O_\gamma\left(\log\frac1\delta\right),
\qquad
L=O_\gamma\left(\log^2\frac1\delta\right).
\end{align*}
Moreover,
\begin{align*}
R_G(\varepsilon)
\le C_G(\delta_0)\log\left(\frac{3B_\gamma}{\delta}\right)
=O_{\gamma,\delta_0}\left(\log\frac1\delta\right).
\end{align*}
Therefore the total number $R$ of real piecewise separable kernels satisfies
\begin{align*}
R
&\le (2L+1)R_G(\varepsilon)\\
&\le C_{\gamma,\delta_0}\left(\log\frac1\delta\right)^3,
\end{align*}
for all $0<\delta\le\delta_0<1$, where $C_{\gamma,\delta_0}$ depends only on
$\gamma$ and $\delta_0$. This completes the proof.

\subsection{Proof of \Cref{lemma: test error of the approximated kernel}}\label{proof: test error of the approximated kernel}
For $\Delta_{n,\alpha}^B(\mathbf X, \mathbf Y; \tilde k)$ to be level $\alpha$, it suffices to show that $B+1$ random variables
$\widehat{\MMD}^2(\mathbf Z;\tilde k), \widehat{\MMD}^2(\mathbf Z_{\pi_1};\tilde k), \dots, \widehat{\MMD}^2(\mathbf Z_{\pi_B};\tilde k)$ are exchangeable under the null hypothesis. Note that $\tilde k$ is a fixed bivariate function that does not depend on the data or permutations, hence the exchangeability of the above random variables directly follows from the reasoning of \citet[Appendix E.1]{schrab2023mmdaggregated} and \citet[Appendix C.1]{albert2022adaptive}.

Now we analyze the power of the approximated test. First, observe that
\begin{align*}
&|\widehat{\MMD}^2(\mathbf X, \mathbf Y; k) - \widehat{\MMD}^2(\mathbf X, \mathbf Y; \tilde k)|\\ \leq &\bigg|\frac{1}{n(n-1)}\sum_{i\neq j} (k(X_i, X_j) - \tilde k(X_i, X_j))\bigg| + \bigg|\frac{1}{m(m-1)}\sum_{i\neq j} (k(Y_i, Y_j) - \tilde k(Y_i, Y_j))\bigg|\\
 + &\bigg|\frac{2}{nm}\sum_{i,j} (k(X_i, Y_j) - \tilde k(X_i, Y_j))\bigg| \\
 \leq &\frac{1}{n(n-1)}\sum_{i\neq j} \big| k(X_i, X_j) - \tilde k(X_i, X_j)\big| + \frac{1}{m(m-1)}\sum_{i\neq j} \big|k(Y_i, Y_j) - \tilde k(Y_i, Y_j)\big|\\
 + &\frac{2}{nm}\sum_{i,j} \big|k(X_i, Y_j) - \tilde k(X_i, Y_j)\big|\\
    \leq &4\delta_n.
\end{align*}
Also, the similar bound holds for the permutation quantile. Denoting the empirical estimator with kernel $k$ as $T_k(\mathbf Z)$, note that for all permutation $\pi$, we have $|T_k(\mathbf Z_\pi) - T_{\tilde k}(\mathbf Z_\pi)| \leq 4\delta_n$. Observe that $q_{1-\alpha}$ is the $1-\alpha$ quantile of the empirical distribution of $T_k(\mathbf Z)$, which is the order statistic of $T_k(\mathbf Z)$. Note that for any $r\in \{1,\dots, N!\}$, the $r$-th order statistic of $T_k(\mathbf Z)$ and the $r$-th order statistic of $T_{\tilde k}(\mathbf Z)$ differ by at most $4\delta_n$, which implies that $|q_{1-\alpha}(k) - q_{1-\alpha}(\tilde k)| \leq 4\delta$. 

We now compare the rejection events. From the bounds
\begin{align*}
|T_k - T_{\tilde k}| \le 4\delta, \quad |q_{1-\alpha,B}(k)-q_{1-\alpha,B}(\tilde k)| \le 4\delta,
\end{align*}
we have the event inclusions
\begin{align*}
\big\{T_k - 8\delta > q_{1-\alpha,B}(k)\big\}
&\subseteq
\big\{T_{\tilde k} > q_{1-\alpha,B}(\tilde k)\big\}
\subseteq
\big\{T_k + 8\delta > q_{1-\alpha,B}(k)\big\}.
\end{align*}
Taking probabilities under $H_1$ yields
\begin{align*}
\mathbb P_{H_1}\Big(T_k - 8\delta > q_{1-\alpha,B}(k)\Big)
\le \mathbb P_{H_1}\Big(\Delta^B_{\alpha}(\mathbf X,\mathbf Y;\tilde k)=1\Big)
\le \mathbb P_{H_1}\Big(T_k + 8\delta > q_{1-\alpha,B}(k)\Big).
\end{align*}

\subsection{Proof of \Cref{theorem: L2 optimality of approximated MMD test}}\label{proof: L2 optimality of approximated MMD test}
We follow the proof of \citet{schrab2023mmdaggregated}. For simplicity, we write $T_k = \widehat{\MMD}^2(\mathbf X, \mathbf Y; k)$ and $T_{\tilde k} = \widehat{\MMD}^2(\mathbf X, \mathbf Y; \tilde k)$. Also, since the four one-dimensional kernels are translation invariant, note that such kernels $k_i$ admit the function $K_i$ which satisfies $k_i(x,y) = K_i(x-y)$. For each $i\in[d]$, let $a_i:=\int_{\mathbb R}K_i(u)\,du\in(0,\infty)$ and $a:=\prod_{i=1}^d a_i$. Define the normalized convolution kernel by
\begin{align*}
\varphi_\lambda(u):=\frac1a\prod_{i=1}^d\frac1{\lambda_i}K_i(u_i/\lambda_i),
\end{align*}
so that $\int_{\mathbb R^d}\varphi_\lambda(u)\,du=1$ and $k_\lambda(x,y)=a\varphi_\lambda(x-y)$. We apply the bounds of \citet{schrab2023mmdaggregated} to $k_\lambda/a$ and absorb the fixed normalization factors into the constants. Dependence on the fixed component kernels is suppressed throughout the statistical analysis.

 Note that we are interested in controlling the type II error as $\beta$, i.e.,
\begin{align*}
\mathbb P_{X,Y,\pi}\Big(T_{\tilde k} \leq q_{1-\alpha,B}(\tilde k)\Big)\leq \beta.
\end{align*}
From \Cref{proof: test error of the approximated kernel}, we have the event inclusion
\begin{align*}
\big\{T_{\tilde k} \leq q_{1-\alpha,B}(\tilde k)\big\}
\subseteq
\big\{T_k \leq q_{1-\alpha,B}(k)+8\delta\big\},
\end{align*}
and it suffices to show that
\begin{align*}
\mathbb P_{X,Y,\pi}\Big(T_k \leq q_{1-\alpha,B}(k)+8\delta\Big)\leq \beta.
\end{align*}
By applying \citet[Lemma 2]{schrab2023mmdaggregated}, it suffices to show that
\begin{align}\label{equation: sufficient condition for power guarantee}
\mathbb P_{X,Y,\pi}\bigg(\MMD^2(P,Q;k_\lambda) \geq \sqrt{\frac{2}{\beta}\mathrm{Var}_{X,Y}(T_k)}+q_{1-\alpha,B}(k)+8\delta\bigg)\geq 1-\frac{\beta}{2}.
\end{align}
With \citet[Proposition 4]{schrab2023mmdaggregated} in place, the above probability inequality holds if
\begin{align}\label{equation: sufficient condition for power guarantee a}
    \MMD^2(P,Q;k_\lambda) \geq \sqrt{\frac{2}{\beta}\mathrm{Var}_{X,Y}(T_k)}+C'_2(M,d)\sqrt{\kappa_2}\sqrt{\frac{2}{ \beta}}\frac{\log(1/\alpha)}{N\sqrt{\lambda_1\cdots\lambda_d}}+8\delta
\end{align}
holds for some constant $C'_2(M,d)>0$,
provided that $\alpha\in(0,e^{-1}),~ \beta\in(0,1-\alpha), ~B\geq 3\alpha^{-2}(\log(8/\beta)+\alpha(1-\alpha))$, and $\|p\|_\infty,\|q\|_\infty\leq M$, where $\kappa_2$ is defined as $\kappa_2 =\prod_{i=1}^d \int K_i(u)^2 du$.
Note that each $\int K_i(u)^2 du$ is finite:
\begin{enumerate}
\item For the Laplace kernel, we have $\int_{\mathbb R}K_i(u)^2\,du=\frac14\int_{\mathbb R}e^{-2|u|}\,du=\frac14$.
\item For the Matern kernel, we have $\int K_i(u)^2 du = \sqrt{\frac{2\pi}{p+1/2}}\frac{\Gamma(p+1)^2\Gamma(2p+3/2)}{\Gamma(p+1/2)^2\Gamma(2p+2)}$.
\item For the Gaussian kernel, we have $\int K_i(u)^2 du = \frac{1}{\pi}\int e^{-2u^2} du = \frac{1}{\sqrt{2\pi}}$.
\item For the inverse multiquadric kernel, we have $\int K_i(u)^2 du = c\int(1+t^2)^{-2\gamma} dt = c\sqrt{\pi}\frac{\Gamma(2\gamma-1/2)}{\Gamma(2\gamma)} < \infty$, since $\gamma>1/2$. 

\end{enumerate}
Since $d$ and the component kernels are fixed, $\kappa_2$ is a fixed kernel-dependent constant independent of $N$. We suppress this dependence and write $C_2(M,d):=C'_2(M,d)\sqrt{\kappa_2}$.

We note that the variance bound is provided in \citet[Proposition 3]{schrab2023mmdaggregated}:
\begin{align*}
\mathrm{Var}_{X,Y}(T_k) \leq C_1(M,d)\bigg(\frac{\|\psi\ast\varphi_\lambda\|_2^2}{N}+\frac{1}{N^2\lambda_1\cdots\lambda_d}\bigg),
\end{align*}
for some constant $C_1(M,d)>0$,
and the fact \citep[Appendix E.5]{schrab2023mmdaggregated} that $\MMD^2(P,Q;k_\lambda)$ can be written as
\begin{align*}
\MMD^2(P,Q;k_\lambda)=\frac a2\left(\|\psi\|_2^2+\|\psi\ast\varphi_\lambda\|_2^2-\|\psi-\psi\ast\varphi_\lambda\|_2^2\right),
\end{align*}
where $\psi=p-q$ and $\varphi_\lambda(x-y)=k_\lambda(x,y)/a$ (which is valid since the components in $k_\lambda$ are chosen in \Cref{lemma: APS approximation of characteristic kernels}, and thus $k_\lambda$ is translation invariant). With these in place, and assuming $\lambda_1\cdots\lambda_d\leq1$, which holds for the bandwidth choice below, the sufficient condition \eqref{equation: sufficient condition for power guarantee a} is implied by
\begin{align}\label{equation: sufficient condition for power guarantee b}
\|\psi\|_2^2\geq\|\psi-\psi\ast\varphi_\lambda\|_2^2+C_3(M,d)\frac{\log(1/\alpha)}{\beta N\sqrt{\lambda_1\cdots\lambda_d}}+\frac{16}{a}\delta,
\end{align}
for some constant $C_3(M,d)>0$, provided that $\alpha\in(0,e^{-1})$. Since there exists some constant  $S\in(0,1)$ \citep[Appendix E.6]{schrab2023mmdaggregated} satisfying
\begin{align*}
\|\psi-\psi\ast\varphi_\lambda\|_2^2- S\|\psi\|_2^2\leq C_4(d,s,\mathcal R)\sum_{i=1}^d \lambda_i^{2s},
\end{align*}
a sufficient condition for \eqref{equation: sufficient condition for power guarantee b} is
\begin{align*}
\|\psi\|_2^2  \geq  C_5(M,d,s,\mathcal R,\alpha,\beta)\bigg(\sum_{i=1}^d \lambda_i^{2s}+\frac{1}{N\sqrt{\lambda_1\cdots\lambda_d}}\bigg)+\frac{16}{a(1-S)}\delta.
\end{align*}

With the choice of $\lambda_i^* = N^{-\frac{2}{4s+d}}$ for $i=1,\dots,d$, the sufficient condition becomes
\begin{align*}
\|\psi\|_2^2  \geq  C_6(M,d,s,\mathcal R,\alpha,\beta) N^{-\frac{4s}{4s+d}}+\frac{16}{a(1-S)}\delta,
\end{align*}
which suffices if
\begin{align*}
\|\psi\|_2 \geq C_7(M,d,s,\mathcal R,\alpha,\beta) N^{-\frac{2s}{4s+d}}+\frac{4}{\sqrt{a(1-S)}}\sqrt{\delta},
\end{align*}
since $\sqrt{a+b}\leq \sqrt{a}+\sqrt{b}$ for all $a,b\geq 0$. This implies that the uniform separation rate of the approximated MMD test is 
\begin{align*}
\rho_n(\tilde \Delta_{n,\alpha}^{B,\lambda^*}; \beta, \mathcal C) \leq C_7(M,d,s,\mathcal R,\alpha,\beta) N^{-\frac{2s}{4s+d}}+\frac{4}{\sqrt{a(1-S)}}\sqrt{\delta}.
\end{align*}
Therefore, if there exists some constant $C>0$ such that $\delta$ satisfies 
$$
\delta \leq CN^{-\frac{4s}{4s+d}},
$$
then the approximated MMD test is minimax rate optimal. 

Now, note that if each $k_i$ admits $(R_i,\delta_i)$-APS approximation where $\delta_i$ is uniformly upper bounded by a constant $\delta_0$, then 
by \Cref{theorem: AOS approximation on product of characteristic kernels}, the product kernel $k_\lambda$ admits an $(R,\delta)$-AOS approximation with
\begin{align*}
    R = \prod_{i=1}^d R_i, \quad \delta = \frac{(U+\delta_0)^{d-1} d}{\lambda_1\cdots\lambda_d}\delta_{\max},
\end{align*}
where $\delta_{\max} = \max_{i=1,\dots,d}\delta_i$, and $U = \max_{i=1,\dots,d} U_i$. With any fixed constant $C'\in(0,1]$, choose $\delta_i=C'N^{-\frac{4s+2d}{4s+d}}$ and $\lambda_i = N^{-\frac{2}{4s+d}}$ for $i=1,\dots,d$. Let $\delta_0=0.5$, and observe that $\delta_i\leq C'/N\leq 1/4<\delta_0$, since $(4s+2d)/(4s+d)>1$ and $N=n+m\geq 4$. From $U\leq 1$ provided that we are considering only the four kernels in \Cref{lemma: APS approximation of characteristic kernels}, we have
\begin{align*}
\delta&=\frac{(U+\delta_0)^{d-1} d}{\lambda_1\cdots\lambda_d}\delta_{\max}\\
&\leq d(U+1/2)^{d-1}N^{2d/(4s+d)}
\left(C'N^{-(4s+2d)/(4s+d)}\right)\\
&=C'd(U+1/2)^{d-1}N^{-4s/(4s+d)}\\
&\leq C'd(3/2)^{d-1}N^{-4s/(4s+d)}.
\end{align*}
Thus, since $d$ and $C'$ are fixed, the preceding condition $\delta\leq CN^{-4s/(4s+d)}$ holds with $C=C'd(3/2)^{d-1}$, which is independent of $N$. We display the number of real piecewise separable kernels in the approximation for each kernel in \Cref{theorem: L2 optimality of approximated MMD test} as follows:
\begin{enumerate}
    \item For Laplace kernel $k_i$, $R_i=1$ is sufficient.
    \item For Mat\'ern kernel $k_i$ with half-integer $\nu=p+1/2$ for some $p\in\mathbb Z_{\geq 0}$, $R_i=p+1$ is sufficient.
    \item For Gaussian kernel $k_i$, since $\delta_i<1/2$, it is sufficient to take
    \begin{align*}
    R_i=\left\lceil C_G\log\frac1{\delta_i}\right\rceil=\left\lceil C_G\left(\frac{4s+2d}{4s+d}\log N+\log\frac1{C'}\right)\right\rceil,
    \end{align*}
    where $C_G>0$ is a fixed constant corresponding to $\delta_0=1/2$.

    \item For inverse multiquadric kernel $k_i$, it is sufficient to take
    \begin{align*}
    R_i=\left\lceil C_{\mathrm{IMQ},\gamma}\log^3\frac1{\delta_i}\right\rceil=\left\lceil C_{\mathrm{IMQ},\gamma}\left(\frac{4s+2d}{4s+d}\log N+\log\frac1{C'}\right)^3\right\rceil,
    \end{align*}
    where $C_{\mathrm{IMQ},\gamma}>0$ depends only on $\gamma$, with $\delta_0=1/2$ fixed.
\end{enumerate}

Therefore, if the kernel $k_\lambda$ is a product of $l_k$, $g_k$, $m_k$, and $h_k$ Laplace, Gaussian, Mat\'ern with half-integer smoothness, and inverse multiquadric kernels, respectively, then the total number of real orthantwise separable kernels in the approximation satisfies
\begin{equation}\begin{aligned}
R=\prod_{i=1}^dR_i
&=(p+1)^{m_k}\left\lceil C_G\left(\frac{4s+2d}{4s+d}\log N+\log\frac1{C'}\right)\right\rceil^{g_k}\\
&\quad\times\left\lceil C_{\mathrm{IMQ},\gamma}\left(\frac{4s+2d}{4s+d}\log N+\log\frac1{C'}\right)^3\right\rceil^{h_k}\\
&\leq C(p,\gamma,s,d,C')(p+1)^{m_k}\log^{3h_k+g_k}N,
\end{aligned}\end{equation}
where $C(p,\gamma,s,d,C')>0$ is independent of $N$. This completes the proof.

\subsection{Proof of \Cref{lemma: minimax L2 two sample testing in high dimension}}\label{proof: minimax L2 two sample testing in high dimension}

\subsubsection{Lower bound analysis}

We follow the same construction as in the proof of \Cref{appendix: A framework for minimax lower bound analysis}, and we refer to \citet{schrab2023mmdaggregated,li2024optimality,albert2022adaptive} for the choice of $p_0^{(n)}$ and $\{\psi_{n,k}\}_{k\in \mathcal K_n}$. Instead of mere $[0,1]^d$-supported densities, we consider the following baseline density $p_0^{(n)}$:
\begin{align*}
p_0^{(n)}(x) := \prod_{i=1}^d h\mathbf 1_{[0,1/h]}(x_i),\quad x=(x_1,\dots, x_d) \in \R^d,
\end{align*}
where $h\in(0,\infty)$. Consider a baseline bump function $\psi_0:\R \to \R$ defined as
\begin{align*}
\psi_0(u) := \exp\bigg(-\frac{1}{1-(4u-1)^2}\bigg)\mathbf 1_{(0,1/2)}(u)-\exp\bigg(-\frac{1}{1-(4u-3)^2}\bigg)\mathbf 1_{(1/2,1)}(u),\quad u \in \R.
\end{align*}
We define $d$-dimensional bump functions $\psi_n:\R^d \to \R$ as
\begin{align*}
\psi_n(x) := \prod_{i=1}^d \psi_0(x_i),\quad x=(x_1,\dots, x_d) \in \R^d,
\end{align*}
and its localized version $\psi_{n,k}:\R^d \to \R$ as
\begin{align*}
\psi_{n,k}(x) := \psi_n(hb_nx-k),\quad k\in \mathcal K_n. 
\end{align*}

Intuitively, we consider $p_0^{(n)}(x)$ as a uniform density supported on $[0,1/h]^d$, and $\psi_{n,k}(x)$ as a localized bump function supported on the hypercube $\prod_{i=1}^d [k_i/(hb_n), (k_i+1)/(hb_n)]$ for each $k=(k_1,\dots, k_d)\in \mathcal K_n$. For notational purpose, we write $h_n=h b_n$. 

\paragraph{Risk control via TV distance}
We first consider \Cref{equation: chi-squared bound final condition}:
\begin{align*}
    b_n^d n^2 \omega_n^4 \max_{k\in \mathcal K_n} v^2_{n,k} &\leq c(\alpha,\beta,\eta).
\end{align*}
Note that for each $k\in \mathcal K_n$, we have
\begin{align*}
v_{n,k} &= \int_{\mathbb R^d} \frac{\psi_{n,k}(x)^2}{p_0^{(n)}(x)} dx\\
&= h^{-d}\int_{\mathbb R^d} \psi_{n,k}(x)^2 dx\\
&= h^{-d}\int_{\mathbb R}\cdots\int_{\mathbb R} \bigg(\prod^{d}_{i=1}\big\{\psi_0\big(h_nx_i-k_i\big)\big\}^2\bigg) dx_1\cdots dx_d\\
&=h^{-d}\bigg[\int_{\mathbb R}|\psi_0(t)|^2h_n^{-1}dt\bigg]^d, \quad (\text{by taking}~~ t=h_nx_i-k_i)\\
&= h^{-d}h_n^{-d} \|\psi_0\|^{2d}_2.
\end{align*}
Therefore, the above condition is satisfied if we have
$$
b_n^{d} h^{-2d}n^2 \omega_n^4 h_n^{-2d}   \|\psi_0\|^{4d}_2 \leq c(\alpha,\beta,\eta),
$$
which is equivalent to
\begin{align}\label{equation: risk control condition for Sobolev ball}
    b_n^{-d}h^{-4d}n^2\omega_n^4   \|\psi_0\|^{4d}_2 \leq c(\alpha,\beta,\eta).
\end{align}

\paragraph{Validity of the perturbation densities}
Next, we check the validity of the perturbation densities $q_{a_n}^{(n)}$ defined as
$$q_{a_n}^{(n)}(x) = p_0^{(n)}(x) + \omega_n \sum_{k\in \mathcal K_n} a_{n,k} \psi_{n,k}(x),$$
i.e., we check whether $q_{a_n}^{(n)}$ are non-negative and their sup norms are bounded by $M_d=M^d$. We refer to \citet[Appendix C.19]{albert2022adaptive}.
Note that 
\begin{align*}
\bigg|\sum_{k\in \mathcal K_n}a_{n,k}\psi_{n,k}(x)\bigg|&=\Bigg|\sum_{k\in \mathcal K_n}a_{n,k}\prod^{d}_{i=1}\big\{\psi_0\big(h_nx_i-k_i\big)\big\}\Bigg|\\
&\leq \big(\sup_x |\psi_0(x)|\big)^d\\
&= e^{-d}. 
\end{align*}
Therefore, for $x\in[0,1/h]^d$, 
\begin{align*}
q_{a_n}^{(n)}(x) &\geq h^d-\bigg|\omega_n \sum_{k\in \mathcal K_n} a_{n,k} \psi_{n,k}(x)\bigg|\\
&\geq h^d - \omega_n e^{-d},\\
\end{align*}
and hence,
$$
q_{a_n}^{(n)}(x) \geq 0
$$
if we have
\begin{align*}
\omega_n \leq h^d e^d.
\end{align*}

On the other hand, for $x\in[0,1/h]^d$, we have
\begin{align*}
q_{a_n}^{(n)}(x) &\leq h^d + \bigg|\omega_n \sum_{k\in \mathcal K_n} a_{n,k} \psi_{n,k}(x)\bigg|\\
&\leq h^d + \omega_n e^{-d},
\end{align*}
and hence,
$$\|q_{a_n}^{(n)}\|_{\infty} \leq M_d $$
if we have
\begin{align*}
\omega_n \leq e^d (M_d - h^d).
\end{align*}
Combining the above two conditions, it suffices to have
\begin{align}\label{equation: validity condition for Sobolev ball}
\omega_n \leq e^d \min\{h^d, M_d - h^d\}.
\end{align}

\paragraph{Inclusion in the Sobolev ball}
Finally, we check whether $p_0^{(n)}-q_{a_n}^{(n)}$ are included in the Sobolev ball $\mathcal{S}^s_d(\mathcal R_d)$. We follow the analysis in \citet[Appendix C.20]{albert2022adaptive}. 
Note that the Fourier transform of $q_{a_n}^{(n)}-p_0^{(n)}$ is given by
\begin{align*}
    \widehat q_{a_n}^{(n)}(\xi) - \widehat p_0^{(n)}(\xi) = \omega_n \sum_{k\in \mathcal K_n} a_{n,k} \widehat \psi_{n,k}(\xi),
\end{align*}
which implies that
\begin{align*}
    \Big|\widehat q_{a_n}^{(n)}(\xi) - \widehat p_0^{(n)}(\xi)\Big|^2&= \omega_n^2 \bigg|\sum_{k\in \mathcal K_n} a_{n,k} \widehat \psi_{n,k}(\xi)\bigg|^2\\
    &= \omega_n^2  \sum_{k\in \mathcal K_n} a_{n,k}^2 |\widehat \psi_{n,k}(\xi)|^2 + \omega_n^2  \sum_{k\neq k'}a_{n,k}a_{n,k'} \widehat \psi_{n,k}(\xi) \overline{\widehat \psi_{n,k'}(\xi)}\\
    &= \omega_n^2  \sum_{k\in \mathcal K_n} |\widehat \psi_{n,k}(\xi)|^2 + \omega_n^2  \sum_{k\neq k'}a_{n,k}a_{n,k'} \widehat \psi_{n,k}(\xi) \overline{\widehat \psi_{n,k'}(\xi)}\\
    &=: D(\xi) + C(\xi),
\end{align*}
where $D(\xi)$ is the sum of the diagonal terms, and $C(\xi)$ is the sum of the cross terms. Now, observe that the Sobolev norm of $p_0^{(n)}-q_{a_n}^{(n)}$ can be computed as
\begin{align*}
\int_{\mathbb R^d} \|\xi\|^{2s} |\widehat q_{a_n}^{(n)}(\xi) - \widehat p_0^{(n)}(\xi)|^2 d\xi &= \int_{\mathbb R^d} \|\xi\|^{2s} D(\xi) d\xi + \int_{\mathbb R^d} \|\xi\|^{2s} C(\xi) d\xi.
\end{align*}
 Since 
\begin{align*}
    \widehat \psi_{n,k}(\xi)&= \int_{\mathbb R^d} \psi_{n,k}(x) e^{-i\xi^Tx} dx\\
&= \int_{\mathbb R^d} \prod_{i=1}^d \psi_0(h_nx_i-k_i) e^{-i\xi^Tx} dx\\
&= \prod_{i=1}^d \int_{\mathbb R} \psi_0(h_nx_i-k_i) e^{-i\xi_ix_i} dx_i\\
&= \prod_{i=1}^d \int_{\mathbb R} \psi_0(t) e^{-i\xi_i(t+k_i)/h_n} h_n^{-1} dt\\
&= h_n^{-d} \prod_{i=1}^d \exp({-i\xi_ik_i/h_n}) \widehat \psi_0(\xi_i/h_n),
\end{align*}
the diagonal part can be computed as
\begin{align*}
D(\xi) &= \omega_n^2 \sum_{k\in \mathcal K_n} |\widehat \psi_{n,k}(\xi)|^2\\
&= \omega_n^2  \sum_{k\in \mathcal K_n} h_n^{-2d} \prod_{i=1}^d |\widehat \psi_0(\xi_i/h_n)|^2\\
&= \omega_n^2 b_n^{d} h_n^{-2d}  \prod_{i=1}^d |\widehat \psi_0(\xi_i/h_n)|^2
\end{align*}
provided that $|\exp({-i\xi_ik_i/h_n})|=1$ for each $i\in \{1,\dots, d\}$ and $k\in \mathcal K_n$. Then,
\begin{equation}\label{equation: diagonal term analysis}
    \begin{aligned}
    &\quad\int_{\mathbb R^d} \|\xi\|^{2s} D(\xi) d\xi\\ &= \omega_n^2 b_n^{d} h_n^{-2d} \int_{\mathbb R^d} \|\xi\|^{2s} \prod_{i=1}^d |\widehat \psi_0(\xi_i/h_n)|^2 d\xi\\
&\leq d^{s-1}\omega_n^2 b_n^{d} h_n^{-2d} \int_{\mathbb R^d} \bigg(\sum_{i=1}^d |\xi_i|^{2s}\bigg) \prod_{i=1}^d |\widehat \psi_0(\xi_i/h_n)|^2 d\xi\quad (\because \|x\|^{2s} \leq d^{s-1} \sum_{i=1}^d |x_i|^{2s} \text{~~for~~} s\geq 1)\\
&=d^s\omega_n^2b_n^dh_n^{-2d}\left(\int_{\mathbb R}|u|^{2s}|\widehat\psi_0(u/h_n)|^2\,du\right)\left(\int_{\mathbb R}|\widehat\psi_0(u/h_n)|^2\,du\right)^{d-1}\\
&= d^{s}\omega_n^2 b_n^{d} h_n^{-2d}\cdot h_n^{2s} \cdot h_n^{d} \int_{\mathbb R} |t|^{2s} |\widehat \psi_0(t)|^2 dt \bigg(\int_{\mathbb R}|\widehat \psi_0(t)|^2 dt\bigg)^{d-1}\quad (\text{by taking}~~ u=h_nt)\\
&\leq C_s d^{s}\omega_n^2 b_n^{d} h_n^{2s-d} (2\pi)^{d-1}\bigg(\int_{\mathbb R} |\psi_0(t)|^2 dt\bigg)^{d-1},\quad (\text{by Plancherel's theorem}),\\
&= c(s) d^{s}\omega_n^2 b_n^{d} h_n^{2s-d} (2\pi)^{d} \|\psi_0\|^{2d}_2,
    \end{aligned}
\end{equation}
where $C_s>0$ is a constant satisfying $\int_{\mathbb R} |t|^{2s} |\widehat \psi_0(t)|^2 dt \leq C_s$.
Now we analyze the quantity in the Sobolev norm associated with cross term $C(\xi)$. Observe
\begin{align*}
    \int_{\mathbb R^d} \|\xi\|^{2s} C(\xi) d\xi &= \omega_n^2 \sum_{k\neq k'}a_{n,k}a_{n,k'} \int_{\mathbb R^d} \|\xi\|^{2s} \widehat \psi_{n,k}(\xi) \overline{\widehat \psi_{n,k'}(\xi)} d\xi.
\end{align*}

In the following cross-term analysis, probabilities and expectations are taken over the sign vector $a_n\sim\nu_n$, whose coordinates are independent Rademacher random variables. We provide a high probability upper bound for $\int_{\mathbb R^d} \|\xi\|^{2s} C(\xi) d\xi$. Write 
\begin{align*}
    \int_{\mathbb R^d} \|\xi\|^{2s} C(\xi) d\xi &= \omega_n^2 \sum_{k\neq k'}a_{n,k}a_{n,k'} \int_{\mathbb R^d} \|\xi\|^{2s} \underbrace{\widehat \psi_{n,k}(\xi) \overline{\widehat \psi_{n,k'}(\xi)}}_{=: \Psi_{n,k,k'}(\xi)} d\xi\\
    &=: \omega_n^2 \sum_{k\prec k'}a_{n,k}a_{n,k'} \int_{\mathbb R^d} \|\xi\|^{2s} \big(\Psi_{n,k,k'}(\xi)+\overline{\Psi_{n,k,k'}(\xi)}\big) d\xi\quad(\because \Psi_{n,k,k'}(\xi) = \overline{\Psi_{n,k',k}(\xi)}),
\end{align*}
where $k\prec k'$ implies that $k$ is lexicographically smaller than $k'$. Let
$$
Z_{n,k,k'} := a_{n,k}a_{n,k'} \int_{\mathbb R^d} \|\xi\|^{2s} \big(\Psi_{n,k,k'}(\xi)+\overline{\Psi_{n,k,k'}(\xi)}\big) d\xi,
$$
and note that $\{Z_{n,k,k'}\}_{k\prec k'}$ are not mutually independent, thus we write the cross term as a quadratic form in independent Rademacher
variables and apply the Hanson--Wright inequality \citep{rudelson2013hanson}. Let
\begin{align*}
B_{n,k,k'}:=\int_{\mathbb R^d}\|\xi\|^{2s}\left(\Psi_{n,k,k'}(\xi)+\overline{\Psi_{n,k,k'}(\xi)}\right)d\xi .
\end{align*}
Define a symmetric matrix $M_n$ by
\begin{align*}
(M_n)_{k,k'}=
\begin{cases}
B_{n,k,k'}/2, & k\prec k',\\
B_{n,k',k}/2, & k'\prec k,\\
0, & k=k'.
\end{cases}
\end{align*}
Then
\begin{align*}
\sum_{k\prec k'}a_{n,k}a_{n,k'}B_{n,k,k'}=a_n^\top M_n a_n
\end{align*}
and $\mathbb E[a_n^\top M_n a_n]=0$. Hence, by the Hanson--Wright
inequality \citep{rudelson2013hanson}, there exist universal constants $c>0$ such that, for all
$x>0$,
\begin{align*}
\mathbb P\left(\left|\sum_{k\prec k'}a_{n,k}a_{n,k'}B_{n,k,k'}\right|\ge x\right)\le2\exp\left[-c\min\left(\frac{x^2}{\|M_n\|_F^2},\frac{x}{\|M_n\|_{\mathrm{op}}}\right)\right].
\end{align*}
Let \(m_n:=|\mathcal K_n|=b_n^d\). Suppose that there exists $U(h_n,d,s)$ an upper bound satisfying $\big|Z_{n,k,k'}\big| \leq U(h_n,d,s)$ for each $k\prec k'.$ Since \(|a_{n,k}a_{n,k'}|=1\), the bound
\(|Z_{n,k,k'}|\le U(h_n,d,s)\) is equivalent to
\(|B_{n,k,k'}|\le U(h_n,d,s)\). Hence,
\begin{align*}
\|M_n\|_F^2
&=\sum_{k,k'\in\mathcal K_n}(M_n)_{k,k'}^2 \\
&=\frac12\sum_{k\prec k'} B_{n,k,k'}^2 \\
&\le \frac12 {m_n\choose 2} U(h_n,d,s)^2 \\
&\le \frac14 b_n^{2d} U(h_n,d,s)^2,
\end{align*}
and therefore
\begin{align*}
\|M_n\|_{\mathrm{op}}
\le \|M_n\|_F
\le \frac12 b_n^d U(h_n,d,s).
\end{align*}
Consequently, after changing the universal constant \(c>0\) if necessary,
\begin{align*}
\mathbb P\left(\left|\sum_{k\prec k'}a_{n,k}a_{n,k'}B_{n,k,k'}\right|\ge x\right)
\le
2\exp\left[
-c\min\left(
\frac{x^2}{b_n^{2d}U(h_n,d,s)^2},
\frac{x}{b_n^dU(h_n,d,s)}
\right)
\right].
\end{align*}
Equivalently, for \(L_\eta:=\log(2/\eta)\), there exists a universal constant
\(C>0\) such that
\begin{align*}
\left|\sum_{k\prec k'}a_{n,k}a_{n,k'}B_{n,k,k'}\right|
\le
C b_n^d U(h_n,d,s)\left(\sqrt{L_\eta}+L_\eta\right)
\end{align*}
with probability at least \(1-\eta\).
Therefore, with probability at least \(1-\eta\), we have
\begin{align*}
    \int_{\mathbb R^d} \|\xi\|^{2s} C(\xi) d\xi
    &\leq \omega_n^2 
    \bigg|\sum_{k\prec k'} Z_{n,k,k'}\bigg|\\
    &\leq C\omega_n^2 b_n^{d} U(h_n,d,s)
    \left(\sqrt{\log\frac{2}{\eta}}+\log\frac{2}{\eta}\right).
\end{align*}

Now, we analyze the upper bound for $U(h_n,d,s)$. First, observe
\begin{align*}
\Psi_{n,k,k'}(\xi) &= \widehat \psi_{n,k}(\xi) \overline{\widehat \psi_{n,k'}(\xi)}\\
&= h_n^{-2d} \prod_{i=1}^d \exp({-i\xi_ik_i/h_n}) \widehat \psi_0(\xi_i/h_n) \prod_{i=1}^d \exp({i\xi_ik'_i/h_n}) \overline{\widehat \psi_0(\xi_i/h_n)}\\
&= h_n^{-2d} \prod_{i=1}^d \exp({-i\xi_i(k_i-k'_i)/h_n}) |\widehat \psi_0(\xi_i/h_n)|^2,
\end{align*}
which yields that
\begin{align*}
|\Psi_{n,k,k'}(\xi)|= h_n^{-2d} \prod_{i=1}^d |\widehat \psi_0(\xi_i/h_n)|^2.
\end{align*}
Therefore,
\begin{align*}
\big|Z_{n,k,k'}\big| &\leq \int_{\mathbb R^d} \|\xi\|^{2s} \big(\big|\Psi_{n,k,k'}(\xi)\big|+\big|\overline{\Psi_{n,k,k'}(\xi)}\big|\big) d\xi \\
&= 2\int_{\mathbb R^d} \|\xi\|^{2s} \big|\Psi_{n,k,k'}(\xi)\big| d\xi\\
&= 2 h_n^{-2d} \int_{\mathbb R^d} \|\xi\|^{2s} \prod_{i=1}^d |\widehat \psi_0(\xi_i/h_n)|^2 d\xi.
\end{align*}
Following the same analysis as in \Cref{equation: diagonal term analysis}, we have
$$
\int_{\mathbb R^d} \|\xi\|^{2s} \prod_{i=1}^d |\widehat \psi_0(\xi_i/h_n)|^2 d\xi \leq c(s) d^{s} h_n^{2s+d} (2\pi)^{d} \|\psi_0\|^{2d}_2,
$$
which implies that
\begin{align*}
\big|Z_{n,k,k'}\big| &\leq 2 c(s) d^{s} h_n^{2s-d} (2\pi)^{d} \|\psi_0\|^{2d}_2\\
&=: U(h_n,d,s).
\end{align*}
Summarizing the above analysis, we have that with probability at least $1-\eta$,
\begin{align*}
    \int_{\mathbb R^d} \|\xi\|^{2s} C(\xi) d\xi \leq  c(s) d^{s} \omega_n^2 b_n^d h_n^{2s-d}(2\pi)^{d}\|\psi_0\|^{2d}_2 \left(\sqrt{\log\frac{2}{\eta}}+\log\frac{2}{\eta}\right).
\end{align*}

Combining the above analysis of the diagonal term and the cross term, we have
\begin{align*}
&\quad\int_{\mathbb R^d} \|\xi\|^{2s} |\widehat q_{a_n}^{(n)}(\xi) - \widehat p_0^{(n)}(\xi)|^2 d\xi\\ &= \int_{\mathbb R^d} \|\xi\|^{2s} D(\xi) d\xi + \int_{\mathbb R^d} \|\xi\|^{2s} C(\xi) d\xi\\
&\leq c(s) d^{s}\omega_n^2 b_n^{d} h_n^{2s-d} (2\pi)^{d} \|\psi_0\|^{2d}_2+  c(s) d^{s} \omega_n^2 b_n^d h_n^{2s-d}(2\pi)^{d}\|\psi_0\|^{2d}_2 \left(\sqrt{\log\frac{2}{\eta}}+\log\frac{2}{\eta}\right)\\
&= c(s,\eta) d^{s} \omega_n^2 b_n^d h_n^{2s-d}(2\pi)^{d}\|\psi_0\|^{2d}_2,
\end{align*}
with probability at least $1-\eta$, where $c(s,\eta)>0$ is a constant depending on $s$ and $\eta$.

Therefore, a sufficient condition for $q_{a_n}^{(n)}-p_0^{(n)}\in\mathcal{S}^s_d(\mathcal R_d)$ with probability at least $1-\eta$ is
\begin{equation}\label{equation: inclusion condition for Sobolev ball}
\begin{aligned}
&\quad& c(s,\eta)d^{s} \omega_n^2 b_n^d h_n^{2s-d}(2\pi)^{d}\|\psi_0\|^{2d}_2 &\leq (2\pi)^d \mathcal R_d^2\\
&\Leftrightarrow& c(s,\eta)d^{s} \omega_n^2 b_n^d h_n^{2s-d}\|\psi_0\|^{2d}_2 &\leq \mathcal R_d^2.\\
&\Leftrightarrow& c(s,\eta)d^{s} \omega_n^2 b_n^{2s} h^{2s-d}\|\psi_0\|^{2d}_2 &\leq \mathcal R_d^2.
\end{aligned}
\end{equation}

\paragraph{$L_2$-separation}
Note that the $L_2$-distance between $p_0^{(n)}$ and $q_{a_n}^{(n)}$ can be computed as
\begin{align*}
\|p_0^{(n)} - q_{a_n}^{(n)}\|^2_2 &= \bigg\|\omega_n \sum_{k\in \mathcal K_n} a_{n,k} \psi_{n,k}(x)\bigg\|^2_2\\
&= \omega_n^2 \bigg\|\sum_{k\in \mathcal K_n} a_{n,k} \psi_{n,k}(x)\bigg\|^2_2\\
&= \omega_n^2 \sum_{k\in \mathcal K_n} \|\psi_{n,k}(x)\|^2_2\\
&= \omega_n^2 b_n^d \int \big|\psi_n(h_nx)\big|^2 dx\\
&= \omega_n^2 b_n^d h_n^{-d} \int |\psi_n(t)|^2 dt \quad(t:=h_nx \in \mathbb R^d)\\
&= \omega_n^2 h^{-d} \|\psi_n\|^2_2,
\end{align*}
where the second equality follows from the disjoint support of $\psi_{n,k}$ for different $k\in \mathcal K_n$. Thus,
\begin{align}\label{equation: L2 distance}
\|p_0^{(n)} - q_{a_n}^{(n)}\|_2 = \omega_n h^{-d/2} \|\psi_0\|^d_2.
\end{align}

\paragraph{Resulting lower bound}
Now, we recall \Cref{equation: risk control condition for Sobolev ball}, \Cref{equation: validity condition for Sobolev ball} and \Cref{equation: inclusion condition for Sobolev ball}, and summarize the result with $M_d=M^d$:
\begin{alignat*}{3}
    \text{(Risk control)}&\quad & b_n^{-d}h^{-4d}n^2\omega_n^4   \|\psi_0\|^{4d}_2 &\leq c(\alpha,\beta,\eta),\\
    \text{(Validity)}&\quad &\omega_n &\leq e^d \min\{h^d, M^d - h^d\},\\
    \text{(Inclusion in Sobolev ball)}&\quad &c(s,\eta)d^{s} \omega_n^2 b_n^{2s} h^{2s-d}\|\psi_0\|^{2d}_2 &\leq \mathcal R_d^{2},\\
    L_2\text{-separation}&\quad &\|p_0^{(n)} - q_{a_n}^{(n)}\|_2 &= \omega_n h^{-d/2} \|\psi_0\|^d_2.
\end{alignat*}

We optimize the choice of $\omega_n, b_n$ and $h$ to maximize the resulting lower bound on the separation, i.e., the slowest possible decaying rate of $\|p_0^{(n)} - q_{a_n}^{(n)}\|_2$ that satisfies the above three conditions. \begin{align*}
\|\psi_0\|_2^2
&=\frac12\int_{-1}^1\exp\bigg(-\frac{2}{1-x^2}\bigg)\,dx\\
&\geq\frac12\int_{|x|\leq1/2}\exp\bigg(-\frac{2}{1-x^2}\bigg)\,dx.
\end{align*}
For $|x|\leq1/2$, we have $1-x^2\geq3/4$, and hence
\begin{align*}
\frac{2}{1-x^2}\leq\frac83.
\end{align*}
Therefore,
\begin{align*}
\exp\bigg(-\frac{2}{1-x^2}\bigg)\geq e^{-8/3}.
\end{align*}
Thus,
\begin{align*}
\|\psi_0\|_2^2
&\geq\frac12\int_{|x|\leq1/2}e^{-8/3}\,dx\\
&=\frac12e^{-8/3}.
\end{align*}
Consequently,
\begin{align*}
\|\psi_0\|_2^2\geq\frac12e^{-8/3},
\qquad
\|\psi_0\|_2\geq\frac{1}{\sqrt2}e^{-4/3}.
\end{align*}
which implies that $e\|\psi_0\|_2\geq 2^{-1/2}e^{-1/3}\approx 0.5066..$ holds. Let us denote $a=e\|\psi_0\|_2$, and $\epsilon=\|p_0^{(n)} - q_{a_n}^{(n)}\|_2=\omega_n h^{-d/2} \|\psi_0\|^d_2$. Then, the above conditions can be rewritten as
\begin{alignat*}{3}
    \text{(Risk control)}&\quad & b_n^{-d}n^2\epsilon^4 h^{-2d}   &\leq c(\alpha,\beta,\eta),\\
    \text{(Validity)}&\quad &\epsilon &\leq a^dh^{-d/2}\min\{h^d, M^d - h^d\},\\
    \text{(Inclusion in Sobolev ball)}&\quad &c(s,\eta)d^{s} \epsilon^2 b_n^{2s} h^{2s} &\leq \mathcal R_d^{2}.
\end{alignat*}
Choose $h=M2^{-1/d}$, then, the above conditions can be rewritten as
\begin{alignat*}{3}
    \text{(Risk control)}&\quad &   \epsilon &\leq c'(\alpha,\beta,\eta) b_n^{d/4}n^{-1/2} M^{d/2},\\
    \text{(Validity)}&\quad &\epsilon &\leq c a^d M^{d/2},\\
    \text{(Inclusion in Sobolev ball)}&\quad & \epsilon   &\leq c'(s,\eta, M)d^{-s/2}b_n^{-s}M^{-s}2^{s/d}\mathcal R_d.
\end{alignat*}
And therefore, this guarantees the minimax separation rate is lower bounded by
\begin{align*}
    {\epsilon_n^{(n)}}^*(\beta,\mathcal C^{(n)}_1) \geq \sup_{b_n\in \mathbb Z_{\geq 1}} \bigg\{c'(\alpha,\beta,\eta) b_n^{d/4}n^{-1/2} M^{d/2}\wedge c a^d M^{d/2}\wedge c'(s,\eta, M)d^{-s/2}b_n^{-s}M^{-s}2^{s/d}\mathcal R_d\bigg\}.
\end{align*}
We first balance the first and third terms over positive real values, and denote the resulting value by $b_\star$:
\begin{align*}
    b_\star^{d/4}n^{-1/2} M^{d/2} = c(\alpha,\beta,\eta,s,M) d^{-s/2}b_\star^{-s}M^{-s}2^{s/d}\mathcal R_d,
\end{align*} which yields
\begin{align*}
    b_\star &= c(\alpha,\beta,\eta,s,M)^{\frac{4}{4s+d}} n^{\frac{2}{4s+d}}d^{-\frac{2s}{4s+d}} M^{-\frac{4s+2d}{4s+d}}2^{\frac{4s}{d(4s+d)}}  \mathcal R_d^{\frac{4}{4s+d}},\\
    b_\star^{d/4} &= c(\alpha,\beta,\eta,s,M)^{\frac{d}{4s+d}} n^{\frac{d}{2(4s+d)}}d^{-\frac{ds}{2(4s+d)}} M^{-\frac{d(2s+d)}{2(4s+d)}}2^{\frac{ s}{(4s+d)}}  \mathcal R_d^{\frac{d}{4s+d}}
\end{align*}
Suppose first that $b_\star\geq1$ and take $b_n=\lceil b_\star\rceil$. Then $b_\star\leq b_n\leq2b_\star$. The risk-control bound increases with $b_n$, whereas the Sobolev bound decreases by at most a factor $2^{-s}$. Thus this integer choice preserves the balanced separation up to a factor $2^{-s}$. Consequently, the preceding construction gives
\begin{align*}
    {\epsilon_n^{(n)}}^*(\beta,\mathcal C^{(n)}_1) \geq 2^{-s}c'(\alpha,\beta,\eta) c(\alpha,\beta,\eta,s,M)^{\frac{d}{4s+d}} n^{-\frac{2s}{4s+d}}d^{-\frac{ds}{2(4s+d)}} M^{\frac{sd}{4s+d}}2^{\frac{ s}{4s+d}} \mathcal R_d^{\frac{d}{4s+d}} \wedge c a^d M^{d/2},
\end{align*}
and since $c(\alpha,\beta,\eta,s,M)^{\frac{d}{4s+d}}\geq \min\{1, c(\alpha,\beta,\eta,s,M)\}$, and $2^{\frac{ s}{4s+d}}\geq 1$, the above lower bound can be simplified as
\begin{align*}
    {\epsilon_n^{(n)}}^*(\beta,\mathcal C^{(n)}_1) \geq c''(\alpha,\beta,\eta,s,M) n^{-\frac{2s}{4s+d}}d^{-\frac{ds}{2(4s+d)}} M^{\frac{sd}{4s+d}}\mathcal R_d^{\frac{d}{4s+d}} \wedge c a^d M^{d/2},
\end{align*}
Since $M>4$ and $a=e\|\psi_0\|_2\geq 0.5$, we have $a^d M^{d/2} \geq 1$. Therefore, we have
\begin{align*}
    {\epsilon_n^{(n)}}^*(\beta,\mathcal C^{(n)}_1) \geq c''(\alpha,\beta,\eta,s,M) n^{-\frac{2s}{4s+d}} d^{-\frac{ds}{2(4s+d)}}M^{\frac{sd}{4s+d}}\mathcal R_d^{\frac{d}{4s+d}}\wedge c,
\end{align*}
Note that $\mathcal R_d=\mathcal Rd^{s/2}$, and the resulting lower bound can be rewritten as
\begin{align*}
    {\epsilon_n^{(n)}}^*(\beta,\mathcal C^{(n)}_1) \geq c''(\alpha,\beta,\eta,s,M) n^{-\frac{2s}{4s+d}} M^{\frac{sd}{4s+d}}\mathcal R^{\frac{d}{4s+d}}\wedge c,
\end{align*}
and $n$ can be replaced by $N$ since the sample size is balanced.

If $b_\star<1$, take $b_n=1$. Since the risk-control bound is increasing and the Sobolev bound is decreasing in $b_n$, the risk-control bound at $b_n=1$ is larger than the Sobolev bound. Recalling $\mathcal R_d=\mathcal R d^{s/2}$ and $a^dM^{d/2}\geq1$, the construction therefore gives
\begin{align*}
{\epsilon_n^{(n)}}^*(\beta,\mathcal C_1^{(n)})\geq c'(s,\eta,M)M^{-s}2^{s/d}\mathcal R\wedge\frac1{\sqrt2}.
\end{align*}
Writing $r_{n,d}:=(M^s\mathcal R)^{d/(4s+d)}n^{-2s/(4s+d)}$, we have $r_{n,d}\leq M^s\mathcal R$ because $M>4$, $\mathcal R>1$, and $n\geq1$. Hence
\begin{align*}
{\epsilon_n^{(n)}}^*(\beta,\mathcal C_1^{(n)})\geq c'(s,\eta,M)M^{-2s}r_{n,d}\wedge\frac1{\sqrt2}.
\end{align*}
After decreasing the rate constant if necessary, this proves the same lower bound in both cases.

\subsubsection{Upper bound analysis}
In this section, we refer to the analysis in \citet{schrab2023mmdaggregated} and unpack the dependency of $d$ in the resulting upper bound. Note that $n\leq m\leq Cn$ for some constant $C\geq 1$ is assumed in their analysis. Write $\psi=p-q$, $T_\lambda:=\widehat{\MMD}^2(\mathbf X,\mathbf Y;k_\lambda)$, and $\varphi_\lambda(u):=\prod_{i=1}^d\lambda_i^{-1}K_i(u_i/\lambda_i)$. For the normalized Gaussian and Laplace kernels, $\int\varphi_\lambda=1$. Dependence on the fixed sample-size balance constant is suppressed throughout. We start from \citet[Pages 66 and 67]{schrab2023mmdaggregated}, where they state that a sufficient condition for the MMD test to have type II error at most $\beta$:
\begin{align*}
    \mathbb P\bigg(\|\psi\|^2_2 \geq\|\psi -\psi\ast \varphi_\lambda\|^2_2 - \|\psi\ast\varphi_\lambda\|_2^2 + 2\sqrt{\frac 2\beta \mathrm{var}\Big(\widehat\MMD^2(\mathbf X,\mathbf Y;k_\lambda)\Big)} + 2q_{1-\alpha,B}(k_\lambda)\bigg) \geq 1-\frac \beta2,
\end{align*}
and the quantile $q_{1-\alpha,B}(k_\lambda)$ has a high probability upper bound as
\begin{align*}
\mathbb P\bigg(q_{1-\alpha,B}(k_\lambda)\leq C_{\mathrm q}(\alpha,\beta)\frac{\sqrt{M_d \kappa_2}}{N\sqrt{\lambda_1\cdots\lambda_d}}\bigg) \geq 1-\frac \beta2,
\end{align*}
where $C_{\mathrm q}(\alpha,\beta)$ is a constant independent of $N$ and $d$.
Therefore, it suffices to have
\begin{align*}
\|\psi\|_2^2&\geq\|\psi-\psi\ast\varphi_\lambda\|_2^2-\|\psi\ast\varphi_\lambda\|_2^2+2\sqrt{\frac2\beta\operatorname{Var}(T_\lambda)}+2C_{\mathrm q}(\alpha,\beta)\frac{\sqrt{M_d\kappa_2}}{N\sqrt{\lambda_1\cdots\lambda_d}}.
\end{align*}
From \citet[Proposition~3]{schrab2023mmdaggregated}, we have
\begin{equation}\begin{aligned}
\operatorname{Var}(T_\lambda)&\leq C_1(M_d,d)\left(\frac{\|\psi\ast\varphi_\lambda\|_2^2}{N}+\frac1{N^2\lambda_1\cdots\lambda_d}\right),\\
C_1(M_d,d)&:=\max\{2c_0^\dagger M_d,16c_0^\dagger M_d\kappa_2\},
\end{aligned}\end{equation}
where $c_0^\dagger>0$ depends only on the sample-size balance constant. As verified below, $\kappa_2\leq1$ for both the normalized Gaussian and Laplace product kernels, and hence $C_1(M_d,d)\leq16c_0^\dagger M_d$. From \citet[Page 67]{schrab2023mmdaggregated} we have a variance upper bound as
\begin{align*}
2\sqrt{\frac2\beta\operatorname{Var}(T_\lambda)}&\leq\|\psi\ast\varphi_\lambda\|_2^2+\frac{2C_1(M_d,d)}{\beta N}+\frac{2\sqrt{2C_1(M_d,d)}}{\sqrt\beta N\sqrt{\lambda_1\cdots\lambda_d}}.
\end{align*}
Therefore, for a constant $C(\alpha,\beta)>0$ independent of $N$ and $d$, the preceding power condition is implied by
\begin{align*}
\|\psi\|_2^2-\|\psi-\psi\ast\varphi_\lambda\|_2^2\geq C(\alpha,\beta)\bigg(\frac{M_d}{N}+\frac{M_d^{1/2}}{N\sqrt{\lambda_1\cdots\lambda_d}}\bigg).
\end{align*}

Now take the common bandwidth $\lambda_1=\cdots=\lambda_d=\lambda_0$. We refine the Fourier-domain decomposition in \citet[Appendix~E.6]{schrab2023mmdaggregated}. For $t>0$, define $g(\xi):=1-\prod_{i=1}^d\Khat_i(\xi_i)$ and $S(t):=\sup_{\|\xi\|_2\leq t}|g(\xi)|$. For the two kernels considered below, $0\leq g\leq1$ and $S(t)<1$. Since $\widehat\varphi_\lambda(\xi)=1-g(\lambda_0\xi)$, Plancherel's identity yields
\begin{equation*}\begin{aligned}
\|\psi-\psi\ast\varphi_\lambda\|_2^2&=\frac1{(2\pi)^d}\int_{\mathbb R^d}g(\lambda_0\xi)^2|\widehat\psi(\xi)|^2\,d\xi\\
&\leq\frac{S(t)^2}{(2\pi)^d}\int_{\|\xi\|_2\leq t/\lambda_0}|\widehat\psi(\xi)|^2\,d\xi+\frac1{(2\pi)^d}\int_{\|\xi\|_2>t/\lambda_0}|\widehat\psi(\xi)|^2\,d\xi\\
&=\frac{S(t)^2}{(2\pi)^d}\int_{\mathbb R^d}|\widehat\psi(\xi)|^2\,d\xi+\frac{1-S(t)^2}{(2\pi)^d}\int_{\|\xi\|_2>t/\lambda_0}|\widehat\psi(\xi)|^2\,d\xi\\
&=S(t)^2\|\psi\|_2^2+\frac{1-S(t)^2}{(2\pi)^d}\int_{\|\xi\|_2>t/\lambda_0}|\widehat\psi(\xi)|^2\,d\xi\\
&\leq S(t)^2\|\psi\|_2^2+(1-S(t)^2)\mathcal R_d^2(\lambda_0/t)^{2s}.
\end{aligned}
\end{equation*}
Here the frequency cutoff is $t/\lambda_0$ because $S(t)$ bounds $g(\lambda_0\xi)$ when $\|\lambda_0\xi\|_2\leq t$. In the last step we use $\|\xi\|_2>t/\lambda_0$ and $\psi\in\mathcal S_d^s(\mathcal R_d)$, which implies the inequality
\begin{align*}
\frac1{(2\pi)^d}\int_{\|\xi\|_2>t/\lambda_0}|\widehat\psi(\xi)|^2\,d\xi
&\leq\bigg(\frac{\lambda_0}{t}\bigg)^{2s}\frac1{(2\pi)^d}\int_{\|\xi\|_2>t/\lambda_0}\|\xi\|_2^{2s}|\widehat\psi(\xi)|^2\,d\xi\\
&\leq\bigg(\frac{\lambda_0}{t}\bigg)^{2s}\frac1{(2\pi)^d}\int_{\mathbb R^d}\|\xi\|_2^{2s}|\widehat\psi(\xi)|^2\,d\xi\\
&\leq\bigg(\frac{\lambda_0}{t}\bigg)^{2s}\mathcal R_d^2.
\end{align*}
Consequently, it suffices to have
\begin{align*}
\|\psi\|_2^2\geq\mathcal R_d^2\bigg(\frac{\lambda_0}{t}\bigg)^{2s}+\frac{C(\alpha,\beta)}{1-S(t)^2}\bigg(\frac{M_d}{N}+\frac{M_d^{1/2}}{N\lambda_0^{d/2}}\bigg).
\end{align*}

\paragraph{Gaussian Kernel}
For the normalized Gaussian kernel $K_i(u)=e^{-u^2}/\sqrt\pi$, we have
\begin{equation}\begin{aligned}
\Khat_i(\xi_i)&=e^{-\xi_i^2/4},\qquad \kappa_2=(2\pi)^{-d/2},\\
S(t)&=1-e^{-t^2/4},\qquad \frac1{1-S(t)^2}=\frac{e^{t^2/4}}{2-e^{-t^2/4}}\leq e^{t^2/4}.
\end{aligned}\end{equation}
In particular, taking $t=\sqrt d$ gives $(1-S(t)^2)^{-1}\leq e^{d/4}\leq2^d$.

\paragraph{Laplace Kernel}
For the normalized Laplace kernel $K_i(u)=e^{-|u|}/2$, we have $\Khat_i(\xi_i)=(1+\xi_i^2)^{-1}$ and $\kappa_2=4^{-d}$. Since $\sum_{i=1}^d\xi_i^2\leq t^2$ implies $\prod_{i=1}^d(1+\xi_i^2)\leq(1+t^2/d)^d$ by Jensen's inequality, we obtain
\begin{equation}\begin{aligned}
S(t)&=1-\bigg(1+\frac{t^2}d\bigg)^{-d},\\
\frac1{1-S(t)^2}&=\frac{\bigg(1+\frac{t^2}d\bigg)^d}{2-\bigg(1+\frac{t^2}d\bigg)^{-d}}\leq\bigg(1+\frac{t^2}d\bigg)^d.
\end{aligned}\end{equation}
Thus, taking $t=\sqrt d$ again gives $(1-S(t)^2)^{-1}\leq2^d$.

\paragraph{Conclusion for both kernels}
Taking $t=\sqrt d$ and recalling $\mathcal R_d=\mathcal R d^{s/2}$, the preceding sufficient condition implies the uniform bound
\begin{align*}
\rho_n(\Delta^{B,\lambda}_{\alpha};\beta,\mathcal C^{(n)}_1)^2\leq C(\alpha,\beta)\bigg(\mathcal R^2\lambda_0^{2s}+\frac{2^dM_d}{N}+\frac{2^dM_d^{1/2}}{N\lambda_0^{d/2}}\bigg).
\end{align*}
Choose
\begin{align*}
\lambda_0^\star=4\bigg(\frac{M_d^{1/2}}{\mathcal R^2N}\bigg)^{2/(4s+d)},\qquad r_{N,d}:=(M^s\mathcal R)^{d/(4s+d)}N^{-2s/(4s+d)}.
\end{align*}
The factor $4$ compensates for $2^d$ in the last stochastic term. Indeed, direct substitution gives
\begin{equation}\begin{aligned}
\mathcal R^2(\lambda_0^\star)^{2s}&=4^{2s}r_{N,d}^2,\qquad \frac{2^dM_d^{1/2}}{N(\lambda_0^\star)^{d/2}}=r_{N,d}^2,\\
\frac{2^dM_d}{N}&=r_{N,d}^2(M\lambda_0^\star)^{d/2}.
\end{aligned}\end{equation}
If $M\lambda_0^\star\leq1$, it follows that
\begin{align*}
\rho_n(\Delta^{B,\lambda^*}_{\alpha};\beta,\mathcal C^{(n)}_1)\leq C(\alpha,\beta,s)r_{N,d}.
\end{align*}
It remains to consider $M\lambda_0^\star>1$. Since $\|\psi\|_1\leq\|p\|_1+\|q\|_1\leq2$, we have $|\widehat\psi(\xi)|\leq2$. Let $D_d:=\{\xi:\|\xi\|_2\leq\sqrt d\}$. Note that
\begin{equation}\begin{aligned}
\|\psi\|_2^2&=\frac1{(2\pi)^d}\int_{D_d}|\widehat\psi(\xi)|^2\,d\xi+\frac1{(2\pi)^d}\int_{D_d^c}|\widehat\psi(\xi)|^2\,d\xi\\
&\leq\frac1{(2\pi)^d}\int_{D_d}4\,d\xi+\frac1{(2\pi)^d}\int_{D_d^c}\frac{\|\xi\|_2^{2s}}{d^s}|\widehat\psi(\xi)|^2\,d\xi\\
&\leq\frac{4\mathrm{Vol}(D_d)}{(2\pi)^d}+\frac1{(2\pi)^dd^s}\int_{\mathbb R^d}\|\xi\|_2^{2s}|\widehat\psi(\xi)|^2\,d\xi\\
&\stackrel{(\dagger)}\leq4\bigg(\frac e{2\pi}\bigg)^{d/2}+\mathcal R^2\\
&\leq5\mathcal R^2,
\end{aligned}\end{equation}
where the step $(\dagger)$ uses
$$
\mathrm{Vol}(D_d)\leq e^{d/2}\int_{\mathbb R^d}e^{-\|\xi\|_2^2/2}\,d\xi=(2\pi e)^{d/2},
$$ 
and the Sobolev constraint. Thus the admissible $L_2$ separation is at most $\sqrt5\,\mathcal R$. Moreover, $M\lambda_0^\star>1$ and $r_{N,d}=\mathcal R(\lambda_0^\star/4)^s$ imply $r_{N,d}>\mathcal R(4M)^{-s}$. Hence
\begin{align*}
\rho_n(\Delta^{B,\lambda^*}_{\alpha};\beta,\mathcal C^{(n)}_1)\leq\sqrt5\,\mathcal R\leq\sqrt5(4M)^sr_{N,d}.
\end{align*}
Combining the two cases, for both the product Gaussian and product Laplace kernels, we obtain
\begin{align*}
\rho_n(\Delta^{B,\lambda^*}_{\alpha};\beta,\mathcal C^{(n)}_1)\leq C(\alpha,\beta,s,M)(M^s\mathcal R)^{d/(4s+d)}N^{-2s/(4s+d)},
\end{align*}
where the constant is independent of $N,d,\mathcal R$, and $\lambda_i^*=\lambda_0^\star=4(M^{d/2}\mathcal R^{-2}N^{-1})^{2/(4s+d)}$ for every $i\in[d]$.

\section{Extensions on \Cref{theorem: L2 optimality of approximated MMD test}}\label{appendix: extensions on theorem 2}
\subsection{Discussion on adaptive method for unknown Sobolev smoothness $s$}\label{discussion: adaptive method}
Since \Cref{theorem: L2 optimality of approximated MMD test} requires knowledge of the Sobolev smoothness $s$ to select the appropriate bandwidth, it is natural to ask how to choose the bandwidth when $s$ is unknown. In this section, we discuss a possible extension of our framework to adaptive testing that retains subquadratic computational complexity and achieves minimax optimality up to an iterated logarithmic factor. 

Although establishing a rigorous adaptive guarantee would require additional analysis, our framework naturally accommodates existing aggregation-based approaches. In particular, \citet[Sections~3.5--3.6 and Corollary~10]{schrab2023mmdaggregated} propose an aggregated MMD test over a collection of bandwidths chosen independently of $s$, achieving the minimax separation rate over Sobolev balls up to an iterated logarithmic factor. Their theoretical construction uses $O(\log N)$ bandwidths. Applying our Fenwick-tree algorithm separately to each bandwidth introduces only a multiplicative polylogarithmic computational overhead, thereby preserving subquadratic computational complexity.

Moreover, \Cref{theorem: L2 optimality of approximated MMD test} requires the kernel approximation error to satisfy
$\delta\lesssim N^{-4s/(4s+d)}$.
To avoid dependence on the unknown $s$, one may instead impose the more conservative condition $\delta\lesssim N^{-1}$ uniformly over the candidate bandwidths. For the theoretical bandwidth grid considered above, this can still be achieved with a polylogarithmic number of separable terms per kernel. Consequently, $R_{\mathrm{tot}}$ remains polylogarithmic in $N$ for fixed $d$, and the aggregated procedure retains subquadratic runtime. 

For general AOS kernels, extending their adaptive guarantee to our approximation method requires incorporating the additional kernel approximation error into their analysis, and thus does not follow immediately from existing results. Nevertheless, products of Laplace and half-integer Mat\'ern kernels admit exact finite sums of orthantwise separable terms, so our algorithm computes their MMD statistics without approximation error. Consequently, combining our algorithm with the aggregation procedure of \citet{schrab2023mmdaggregated} yields a subquadratic-time adaptive MMD test that achieves the minimax $L_2$ separation rate up to an iterated logarithmic factor, under the conditions of their adaptive guarantee.
 Establishing the corresponding adaptive power guarantee for the approximated aggregated test with general AOS kernels is left for future work.

\subsection{MMD Optimality}\label{proof: MMD optimality of approximated MMD test}
Another common framework \citep{domingo2023compress,kim2024differentially} for kernel two-sample testing is to use the $\MMD$ itself as the distance between two distributions, i.e., $d(P,Q) = \MMD(P,Q;k)$, where $k$ is a characteristic kernel. As shown in \citep{kim2024differentially}, the minimax separation rate is $\epsilon_n^* \asymp n^{-1/2}$. We show that the approximated MMD test with the product of kernels in \Cref{lemma: APS approximation of characteristic kernels} again achieves the minimax separation rate $\epsilon_n^*$ up to a constant factor, within near-linear time complexity. 

\begin{corollary}\label{theorem: MMD optimality of approximated MMD test}
Consider the two-sample testing problem defined in \Cref{equation: two sample testing problem} with $\mathcal C_1=\mathcal P(\mathbb R^d)$. Assume that $\alpha\in(0,1/2)$ and $\beta\in(0,1-\alpha)$, and $B\geq 3\alpha^{-2}(\log(8/\beta)+\alpha(1-\alpha))$. Consider the product kernel $k_\lambda$ defined in \Cref{theorem: AOS approximation on product of characteristic kernels} with each $k_i$ being Laplace, Gaussian, Mat\'ern with half-integer $\nu=p+1/2$ where $p\in\mathbb Z_{\geq 0}$, or inverse multiquadric kernel with $\gamma>1/2$ in \Cref{lemma: APS approximation of characteristic kernels}. For any fixed $\lambda \in (0,\infty)^d$, there exists a $\tilde k_{\lambda}$ which is an $(R,\delta)$-AOS approximation of $k_{\lambda}$ with
$$
R\leq C_R(p+1)^{m_k} \log^{3h_k+g_k}N,\quad \delta\leq C N^{-1},
$$
where $C_R=C_R(p,\gamma,d)>0$ and $C>0$ are constants independent of $N$, and $l_k$, $m_k$, $g_k$, $h_k$ denote the number of Laplace, Mat\'ern with half-integer $\nu=p+1/2$ where $p\in\mathbb Z_{\geq 0}$, Gaussian, and inverse multiquadric kernels producted in the kernel $k_\lambda$, respectively. The corresponding approximated test $\tilde \Delta^{B,\lambda}_{\alpha}$ with such $\tilde k_{\lambda}$ is minimax rate optimal, i.e.,
\begin{align*}
\rho_n(\tilde \Delta^{B,\lambda}_{\alpha};\beta,\mathcal C_1)\leq C_{\mathrm{opt}}(\alpha,\beta,k_\lambda)\epsilon_n^*(\beta,\mathcal C_1),
\end{align*}
where $C_{\mathrm{opt}}(\alpha,\beta,k_\lambda)>0$ may depend on the fixed kernel and bandwidth but is independent of $N$.
\end{corollary}

\paragraph{Proof.} Given fixed $k_1, \ldots, k_d$ and bandwidth $\lambda_1, \ldots, \lambda_d>0$, let us denote 
\begin{align*}
K:=\sup_{x,y\in\mathbb R^d}|k_\lambda(x,y)|=\frac{\prod_{i=1}^d U_i}{\lambda_1\cdots\lambda_d},\qquad U_i:=\sup_{u,v\in\mathbb R}|k_i(u,v)|.
\end{align*}
We first point out that unlike $L_2$-separation, the kernel and bandwidth should be fixed for the MMD separation, otherwise the metric induced by the kernel will also change. Hence, we treat $K$ as a fixed constant. Dependence on the fixed sample-size balance constant is suppressed throughout.
We start from \Cref{equation: sufficient condition for power guarantee}:
\begin{align*}
\mathbb P_{X,Y,\pi}\bigg(\MMD^2(P,Q;k_\lambda) \geq \sqrt{\frac{2}{\beta}\mathrm{Var}_{X,Y}(T_k)}+q_{1-\alpha,B}(k)+8\delta\bigg)\geq 1-\frac{\beta}{2},
\end{align*}
is sufficient to control the type II error by $\beta$. By \citet[Proposition 4]{schrab2023mmdaggregated}, the quantile $q_{1-\alpha,B}(k)$ has a high-probability upper bound:
\begin{align*}
\mathbb P_{X,Y,\pi}\big(q_{1-\alpha,B}(k) \leq q_{1-\alpha/2,\infty}(k)\big) \geq 1-\frac{\beta}{2},
\end{align*}
if $B\geq \frac{3}{\alpha^2}\big(\log\big(\frac{4}{\beta}\big)+\alpha(1-\alpha)\big)$, where $q_{1-\alpha/2,\infty}(k)$ is the $1-\alpha/2$ quantile of the empirical distribution of $T_k$ considering all possible permutations, i.e.,
\begin{align*}
q_{1-\alpha/2,\infty}(k) = \inf\bigg\{t\in\mathbb R: \frac{1}{N!}\sum_{\pi}\mathbf 1 \big(T_k(\mathbf Z_\pi) \leq t\big) \geq 1-\alpha/2\bigg\}.
\end{align*}
Therefore, it suffices to establish the following inequality for every realization of the pooled sample:
\begin{align}\label{equation: sufficient condition for power guarantee c}
\MMD^2(P,Q;k_\lambda) \geq \sqrt{\frac{2}{\beta}\mathrm{Var}_{X,Y}(T_k)}+q_{1-\alpha/2,\infty}(k)+8\delta.
\end{align}
Now, by following a similar argument in \citet[Page 36]{choi2024computational} or \citet[Appendix C]{kim2022minimax} , we obtain the upper bound for the quantile $q_{1-\alpha/2,\infty}(k)$:
\begin{align*}
q_{1-\alpha/2,\infty}(k) \leq C(\alpha)KN^{-1},
\end{align*}
where $C(\alpha)>0$ is a constant depending only on $\alpha$. Also, from \citet[Equation 55]{choi2024computational}, we have the variance bound
\begin{align*}
\sqrt{\frac{2}{\beta}\mathrm{Var}_{X,Y}(T_k)} \leq C(\beta)\Big(\sqrt K N^{-1/2}\MMD(P,Q;k_\lambda)+KN^{-1}\Big),
\end{align*}
where $C(\beta)>0$ is a constant depending only on $\beta$.
Summarizing the above bounds, if we have
\begin{align*}
\MMD^2(P,Q;k_\lambda) &\geq 3(C(\alpha)+C(\beta))KN^{-1},\\
\MMD^2(P,Q;k_\lambda) &\geq 3C(\beta)\sqrt K N^{-1/2}\MMD(P,Q;k_\lambda),\\
\MMD^2(P,Q;k_\lambda) &\geq 24\delta,
\end{align*}
simultaneously, then \Cref{equation: sufficient condition for power guarantee c} holds, by the fact that $3a,3b,3c\leq d$ implies $a+b+c\leq d$. Note that the first two inequalities are satisfied by
\begin{align*}
\MMD(P,Q;k_\lambda) \geq C(\alpha,\beta)\sqrt K N^{-1/2},
\end{align*}
for some constant $C(\alpha,\beta)>0$ depending only on $\alpha$ and $\beta$.  Now suppose that $\delta \leq C_\delta N^{-1}$ for some constant $C_\delta>0$. Then, the third inequality is implied by
\begin{align*}
\MMD(P,Q;k_\lambda) \geq \sqrt{24C_\delta} N^{-1/2},
\end{align*}
which implies that the uniform separation rate of the approximated MMD test is 
\begin{align*}
\rho_n(\tilde \Delta_{\alpha}^{B,\lambda}; \beta, \mathcal C_1) \leq C(\alpha,\beta,K,C_\delta) N^{-1/2},
\end{align*}
where we take $C(\alpha,\beta,K,C_\delta) = \max\{C(\alpha,\beta)\sqrt K, \sqrt{24C_\delta}\}$.

Therefore, if there exists some constant $C>0$, independent of $N$, such that
\begin{align*}
\delta\leq CN^{-1},
\end{align*}
then the approximated MMD test is minimax rate optimal in terms of the MMD separation rate.

Now, note that if each $k_i$ admits an $(R_i,\delta_i)$-APS approximation with $\delta_i\leq\delta_0$, then by \Cref{theorem: AOS approximation on product of characteristic kernels}, the product kernel $k_\lambda$ admits an $(R,\delta)$-AOS approximation with
\begin{align*}
R=\prod_{i=1}^dR_i,\qquad \delta=\frac{d(U+\delta_0)^{d-1}}{\lambda_1\cdots\lambda_d}\delta_{\max},
\end{align*}
where $\delta_{\max}:=\max_{i=1,\dots,d}\delta_i$ and $U:=\max_{i=1,\dots,d}U_i$. With any fixed constant $C'\in(0,1]$ independent of $N$ and $d$, choose $\delta_i=C'N^{-1}$ for every $i\in[d]$. Let $\delta_0=1/2$, and observe that $\delta_i=C'/N\leq1/4<\delta_0$, since $N=n+m\geq4$. Since $U\leq1$ for the four kernels in \Cref{lemma: APS approximation of characteristic kernels}, we have
\begin{equation}\begin{aligned}
\delta&=\frac{d(U+1/2)^{d-1}}{\lambda_1\cdots\lambda_d}\delta_{\max}\\
&=\frac{C'd(U+1/2)^{d-1}}{\lambda_1\cdots\lambda_d}N^{-1}\\
&\leq\frac{C'd(3/2)^{d-1}}{\lambda_1\cdots\lambda_d}N^{-1}.
\end{aligned}\end{equation}
Thus, the preceding condition $\delta\leq CN^{-1}$ holds with $C=C'd(3/2)^{d-1}/(\lambda_1\cdots\lambda_d)$, which is independent of $N$ because $d$, $\lambda$, and $C'$ are fixed.

Since $\log(1/\delta_i)=\log N+\log(1/C')$, the coordinatewise approximation bounds in the proof of \Cref{theorem: L2 optimality of approximated MMD test} allow us to choose the number of real orthantwise separable kernels in approximating $k_\lambda$ as
\begin{equation}\begin{aligned}
R=\prod_{i=1}^dR_i
&=(p+1)^{m_k}\left\lceil C_G\left(\log N+\log\frac1{C'}\right)\right\rceil^{g_k}\\
&\quad\times\left\lceil C_{\mathrm{IMQ},\gamma}\left(\log N+\log\frac1{C'}\right)^3\right\rceil^{h_k}\\
&\leq C(p,\gamma,d,C')(p+1)^{m_k}\log^{3h_k+g_k}N,
\end{aligned}\end{equation}
where $C_G>0$ and $C_{\mathrm{IMQ},\gamma}>0$ are the coordinatewise approximation constants with $\delta_0=1/2$, and $C(p,\gamma,d,C')>0$ is independent of $N$. This completes the proof.

\section{Time and memory savings in the Fenwick tree algorithm}
\label{sec:app:fenwick}
\subsection{Fast algorithm with Fenwick structure}
We take the one-dimensional case as a pedagogical example to illustrate the main idea of the algorithm. Suppose that we are computing the lower triangular sum $\sum_{j<i} k(z_i,z_j)$, where a kernel $k$ is PS. First, as a preprocessing step, we identify the order of the data points $z_1, z_2, \ldots, z_N$ within $O(N\log N)$ time, and denote the rank of $z_i$ as $r_i$. Throughout this appendix, ranks are obtained by sorting the distinct coordinate values, with equal values assigned the same rank. Specifically, for $\mathcal V_\ell:=\{z_{1,\ell},\ldots,z_{N,\ell}\}$, define $r_{i,\ell}:=1+\#\{c\in\mathcal V_\ell:c<z_{i,\ell}\}$. Thus coordinate comparisons are preserved, including ties. At $i$-th step, we split the row sum into two parts: 
\begin{align*}
C_i = \sum_{j<i} k(z_i,z_j) = f_{-}(z_i)\sum_{j<i} \mathbf 1\{z_j\leq z_i\} g_{-}(z_j) + f_{+}(z_i)\sum_{j<i} \mathbf 1\{z_j> z_i\} g_{+}(z_j).
\end{align*}
Assume that there exists a data structure \texttt{T=(T[1],\dots,T[N])} which has two $O(\log N)$ time operations: (i) \texttt{T.update}$(a, v)$ which increments the $a$-th element of $\texttt{T}$ by $v$, i.e., $\texttt{T[a]}\gets \texttt{T[a]}+v$; (ii) \texttt{T.query}$(a)$ which returns the $a$-th prefix sum $\sum_{k=1}^a \texttt{T[k]}$. Now, we define two data structures $\texttt{T}_{-}$ and $\texttt{T}_{+}$ to store the prefix sums of $g_{-}(z_j)$ and $g_{+}(z_j)$, respectively. Initially, we set $\texttt{T}_{-} = \texttt{T}_{+} = \texttt{(0,\dots,0)}$. At $i$-th step, we first run queries and get the outputs $G_{i,-}=\texttt{T}_-\texttt{.query}(r_i)$, $G_{i,+}=\texttt{T}_+\texttt{.query}(r_i)$, and $G_{N,+}=\texttt{T}_+\texttt{.query}(N)$. Then compute $C_i = f_{-}(z_i) G_{i,-} + f_{+}(z_i) (G_{N,+} - G_{i,+})$. Note that $G_{N,+} - G_{i,+}$ gives suffix sum $\sum_{k=r_i+1}^N \texttt{T}_+\texttt{[k]}$. Finally, we update the data structures by $\texttt{T}_-\texttt{.update}(r_i, g_{-}(z_i))$ and $\texttt{T}_+\texttt{.update}(r_i, g_{+}(z_i))$. Correctness of the algorithm follows by verifying that $G_{i,-} := \sum_{k=1}^{r_i} \texttt{T}_-\texttt{[k]}$ and  $\sum_{j<i} \mathbf 1\{z_j\leq z_i\} g_{-}(z_j)$ are the same, after $i-1$ updates.
After the first $i-1$ updates, the logical array satisfies $\texttt{T}_-[a]=\sum_{j<i:\,r_j=a}g_-(z_j)$. Therefore, $\texttt{T}_-.\texttt{query}(r_i)=\sum_{a=1}^{r_i}\sum_{j<i:\,r_j=a}g_-(z_j)=\sum_{j<i}\mathbf1\{z_j\leq z_i\}g_-(z_j).$
The analogous identity for $\texttt{T}_+$ gives the required suffix sum, proving that $C_i$ is computed correctly.

A generalization of the above algorithm is straightforward for the multi-dimensional case. Suppose that there exists a multidimensional array structure $\texttt T=(\texttt{T[k]})_{k\in \{1,\dots, N\}^d}$ which can be updated and queried as follows: for $a=(a_1,\dots,a_d)$, we define query for $a$-th box prefix sum as $\texttt{T}.\texttt{query}(a):=\sum_{k_1=1}^{a_1}\cdots\sum_{k_d=1}^{a_d}\texttt{T}[k_1,\dots,k_d]$, and the update operation is defined as $\texttt{T}.\texttt{update}(a, v)$ which updates the $a$-th element of \texttt{T} as $\texttt{T[a]}+v$. Note that at step $i$, the algorithm satisfies $\texttt{T}.\texttt{query}(r_i)=\sum_{j<i} \mathbf 1\{r_{j,1}\leq r_{i,1},\dots, r_{j,d}\leq r_{i,d}\} g(z_j)$, where $r_{i,k}$, $r_{j,k}$ are the coordinate-wise rank of $z_{i}$, $z_{j}$ in the $k$-th dimension, respectively.
Now, consider a lower kernel triangular sum $K_{ZZ} = \sum_{1\leq j< i\leq N} k(z_i,z_j)$ where $k$ is OS.
For each of the $2^d=|\{s:s\in\{+,-\}^d\}|$ orthants, we define $\texttt{T}_s$ to store the $d$-dimensional box prefix sums of $g_s(z_j)$. Then at $i$-th step, we run queries on all $\texttt{T}_s$ to get the prefix sums, and compute
\begin{align*}
C_i=\sum_{s\in \{+,-\}^d} f_{s}(z_i) \sum_{j<i} \mathbf 1\{z_j \in Q_s(z_i)\} g_s(z_j),
\end{align*}
by inclusion-exclusion with box prefix sums, and update $\texttt{T}_s$. 
\subsection{Algorithm pseudocode and Fenwick structure}
We provide a naive implementation of kernel lower triangular sum, given the proper structure supporting query and update operations.
\begin{algorithm}[H]
\caption{\label{alg:fast-kernel-sum}$\operatorname{FastKernelSum}(\mathbf z_N,\mathbf r_N,k)$;~ $\odot$ denotes element-wise product}
\label{alg:fast_kernel_ie_short}
\begin{algorithmic}[1]
\Require Samples $\mathbf z_N=(z_1,\dots,z_N)$, coordinate-wise ranks $\mathbf r_N=(r_1,\dots,r_N)$, OS kernel $k$
\Ensure $K=\sum_{1\le j<i\le N} k(z_i,z_j)$

\State $K\gets 0$
\For{$s\in\{+,-\}^d$}
    \State Initialize a $d$-dimensional array $\texttt{T}_s$ with all entries zero
    \State Let $\mathbf 1_s^+=(\mathbf 1\{s_1=+\},\dots,\mathbf 1\{s_d=+\})$ and $\mathbf 1_s^-=\mathbf 1-\mathbf 1_s^+$
\EndFor

\For{$i=1,\dots,N$}
    \State $C_i\gets 0$
    \For{$s\in\{+,-\}^d$}
        \State $a_i^{(s)}\gets \mathbf 1_s^+\odot(r_i+\mathbf 1)+\mathbf 1_s^-,
        \qquad
        b_i^{(s)}\gets \mathbf 1_s^-\odot r_i+\mathbf 1_s^+\odot N\mathbf 1$
        \State
        $
        G_{i,s}\gets
        \sum_{\epsilon\in\{0,1\}^d}
        (-1)^{|\epsilon|}
        \texttt{T}_s.\texttt{query}\!\left(
        \epsilon\odot(a_i^{(s)}-\mathbf 1)
        +(1-\epsilon)\odot b_i^{(s)}
        \right)
        $
        \State $C_i\gets C_i+f_s(z_i)G_{i,s}$
    \EndFor
    \State $K\gets K+C_i$
    \For{$s\in\{+,-\}^d$}
        \State $\texttt{T}_s.\texttt{update}(r_i,g_s(z_i))$
    \EndFor
\EndFor

\State \Return $K$
\end{algorithmic}
\end{algorithm}

\paragraph{Fenwick structure.}
One of the data structures that satisfies the above requirements is the Fenwick structure \citep{fenwick1994new}, which supports update and query operations in $O(\log N)$ time for both update and query operations when $d=1$. At the heart of the Fenwick structure is to store the data as a proper partition of the prefix sums. Instead of storing the original data $\texttt{T[1]},\dots, \texttt{T[N]}$, the Fenwick structure stores the data as partial sums $\texttt{p} = (\texttt{p[1]},\dots, \texttt{p[N]})$ where $\texttt{p[i]} = \sum_{k=i-2^r+1}^i \texttt{T[k]}$ where $r$ is the largest integer such that $2^r$ divides $i$. This enables faster prefix sum, for example, $\sum^{7}_{k=1} \texttt{T[k]}$ can be computed by $\texttt{p[4]} + \texttt{p[6]} + \texttt{p[7]}$, where $\texttt{p[4]}=\sum_{k=1}^4 \texttt{T[k]}$, $\texttt{p[6]} = \sum_{k=5}^6 \texttt{T[k]}$ and $\texttt{p[7]} = \texttt{T[7]}$. The update operation can be done by updating the corresponding partial sums, for example, if we update $\texttt{T[3]}$ by $v$, we need to update all partial sums that include $\texttt{T[3]}$, which are $\texttt{p[3]}, \texttt{p[4]}, \texttt{p[8]},\dots$. A similar idea can be applied to the multi-dimensional case with time complexity $O(\log^d N)$ for both update and query operations as well \citep{mishra2013new,wang2021near}, where the data is now stored as box shape partial sums. To be more specific, the $d$-dimensional Fenwick structure stores partial sums $\texttt{p}[\mathbf{a}]$ corresponding to axis-aligned boxes that are Cartesian products of 1D Fenwick structures:
\begin{align*}
\texttt{p}[a_1,\dots,a_d]
=
\sum_{k_1 = a_1 - 2^{r_1} + 1}^{a_1}
\cdots
\sum_{k_d = a_d - 2^{r_d} + 1}^{a_d}
\texttt{T}[k_1,\dots,k_d],
\end{align*}
where, for each coordinate $l \in [d]$, $r_l$ is the largest integer such that $2^{r_l}$ divides $a_l$. A tree-based implementation is presented in \Cref{appendix: memory-efficient fenwick tree details}.

\subsection{Improved time complexity}\label{appendix: acceleration in fenwick tree}
A naive implementation of \Cref{alg:fast_kernel_ie_short} has time complexity $O(4^d N\log^d N)$ as follows: we first identify the coordinate-wise rank of each data point in $O(dN\log N)$ time. Then for each $2^d$ orthants, we need at most $2^d$ queries to compute $C_i$ at $i$-th step, and each query has time complexity $O(\log^d N)$. In \Cref{appendix: acceleration in fenwick tree}, we present two techniques to further accelerate the algorithm. First, we claim that for symmetric kernels, the effective size of dimensions becomes $d-1$ by feeding the data in the algorithm by their ranks in the first dimension, which allows us to save one logarithmic exponent. Second, we avoid inclusion-exclusion by considering auxiliary ranks which align with the orthant structure, so that we can compute the box sum by a single query. These two improvements reduce the overall time complexity of the algorithm as $O(2^d N \log^{(d-1)\vee 1} N)$. Also, one may be concerned that the Fenwick structure in \Cref{alg:fast_kernel_ie_short} as multidimensional array requires $O(N^d)$ memory, which is prohibitive for large $N$ and $d$. In fact, the tree-based implementation can be done with $O(2^{d-1}N\log^{(d-2)\vee 0} N)$ memory, based on the observation that most of the entries in the $N^d$-size tensors are zero and we only need to store the non-zero entries. We provide details below. 
\paragraph{Saving one dimension in the Fenwick tree}
In this section, we claim that $2^{d-1}$ number of $(d-1)$-Fenwick trees are enough for algorithm. A key observation is that for symmetric kernels, the kernel lower triangular sum
$$
K_{ZZ}=\sum_{j<i} k(z_i, z_j)
$$
does not change even if we permute the order of the samples. Let $\pi$ be a permutation such that $r_{\pi(1),1} \leq r_{\pi(2),1} \leq \dots \leq r_{\pi(N),1}$. Then, we feed the samples in the order of $z_{\pi(1)}, z_{\pi(2)}, \dots, z_{\pi(N)}$ to the Fenwick tree algorithm, and this does not change the value of $K_{ZZ}$.
Therefore, in this section, we assume that $z_1, z_2, \dots, z_N$ are ordered as $r_{1,1} \leq r_{2,1} \leq \dots \leq r_{N,1}$ without loss of generality.

Second, we note that for any $u<t$, we have $\mathrm{sign}(z_{u,1}-z_{t,1})=-$, which implies that the orthant indicator $\mathbf 1\{z_j \in Q_s(z_i)\}$ is zero for any $s$ with $s_1=+$. Therefore, we only need to consider the orthants with $s_1=-$, which reduces the number of Fenwick trees from $2^d$ to $2^{d-1}$, and also the dimensionality of the Fenwick tree from $d$ to $d-1$. Indeed, define the sign vector as 
$$
(-, s') \in \{+,-\}^d,\quad \text{where } s' \in \{+,-\}^{d-1},
$$
then the row sum becomes
$$
C_i = \sum_{s' \in \{+,-\}^{d-1}} f_{(-,s')}(z_i) \sum_{j<i} \mathbf 1\{\mathrm{sign}(z_{j,l}-z_{i,l})=s'_{l-1},~l=2,\dots,d\} g_{(-,s')}(z_j).
$$
Thus we only need $2^{d-1}$ Fenwick trees over coordinates $2,\ldots,d$. For each $s'$, we query the mixed prefix/suffix region specified in the preceding display and update at $r'=(r_{i,2},\ldots,r_{i,d})$ with weight $g_{(-,s')}(z_i)$. The auxiliary ranks introduced below convert each such region into a single prefix query.

\paragraph{Avoiding inclusion-exclusion principle in computing $C_i$}
Note that some of summands in $C_i$  are not mere prefix sums, but also include suffix sums, which requires an extra $O(2^d)$ time complexity to run inclusion-exclusion principle. For example, consider the orthant $s=(+,+,+)$. We need to compute
\begin{align*}
    f_s(z_i)\sum_{j<i}\mathbf 1\{r_{j,1}>r_{i,1},\ r_{j,2}>r_{i,2},\ r_{j,3}>r_{i,3}\}g_s(z_j).
\end{align*}
Define the prefix sum
\begin{align*}
    F(a_1,a_2,a_3):=\sum_{j<i}\mathbf 1\{r_{j,1}\le a_1,\ r_{j,2}\le a_2,\ r_{j,3}\le a_3\}\, g_s(z_j)
\end{align*}
By the inclusion--exclusion principle, we calculate the suffix sum as
\begin{align*}
    &\sum_{j<i}\mathbf 1\{r_{j,1}>r_{i,1},\ r_{j,2}>r_{i,2},\ r_{j,3}>r_{i,3}\}g_s(z_j) \\=&\ F(N,N,N) - F(r_{i,1},N,N)- F(N,r_{i,2},N)- F(N,N,r_{i,3}) \\&+ F(r_{i,1},r_{i,2},N)+ F(r_{i,1},N,r_{i,3})+ F(N,r_{i,2},r_{i,3}) - F(r_{i,1},r_{i,2},r_{i,3}),
\end{align*}
which takes $2^3$ queries in total.
To avoid such $O(2^d)$ extra time complexity, we introduce an auxiliary rank $\bar r_{j,l}^{(s)}$ and query boundary $b_{i,l}^{(s)}$ which align to each orthant's ordering, so that the suffix sum can be computed by a single query:
\begin{align*}
    \bar r_{j,l}^{(s)}=
    \begin{cases}r_{j,l}, & s_l = -,\\
    N-r_{j,l}+1, & s_l = +,
    \end{cases}
    \quad b_{i,l}^{(s)}=
    \begin{cases}
    r_{i,l}, & s_l = -,\\
    N-r_{i,l}, & s_l = +.
    \end{cases}
\end{align*}
Then, for each $i$-th step, we query as $G_{i,s} = \texttt{T}_s\texttt{.query}(b_{i,1}^{(s)},\dots,b_{i,d}^{(s)})$, calculate $C_i = \sum_{s\in \{+,-\}^d} f_{s}(z_i) G_{i,s}$, and update as $\texttt{T}_s\texttt{.update}(\bar r_{i}^{(s)}, g_s(z_i))$. We note that after $i-1$-updates, $\texttt{T}_s\texttt{.query}(b_{i,1}^{(s)},\dots,b_{i,d}^{(s)})$ gives the correct summation $\sum_{j<i} \mathbf 1\{z_j \in Q_s(z_i)\} g_s(z_j)$ for each $s\in \{+,-\}^d$. In summary, per each $i$-th step and each $s\in \{+,-\}^d$, we preprocess auxiliary ranks and query boundaries within $O(d)$ time and perform a single query in $O(\log^d N)$ time. This yields $O(d+\log^d N)$ time complexity per each $(i,s)$-pair, which is much more efficient than $O(2^d \log^d N)$ time complexity by the inclusion-exclusion principle.

We summarize the above two improvements in Algorithm \ref{alg:fast_kernel_signed_ranks}, which is a more efficient version of Algorithm \ref{alg:fast_kernel_ie_short}.
\begin{algorithm}[H]
\caption{$\operatorname{FastKernelSum}(\mathbf z_N, \mathbf r_N, k, d)$}
\label{alg:fast_kernel_signed_ranks}
\begin{algorithmic}[1]
\Require $\mathbf z_N=(z_1,\dots,z_N)$; axis-wise ranks $\mathbf r_N=(r_1,\dots,r_N)$; symmetric OS kernel $k$; dimension $d$.
\Ensure $K=\sum_{1\le j<i\le N} k(z_i,z_j)$

\State Sort and relabel the samples so that $r_{1,1}\le \cdots \le r_{N,1}$.
\State $K\gets 0$

\If{$d=1$}
    \State $G\gets 0$
    \For{$i=1,\dots,N$}
        \State $K\gets K+f_-(z_i)G$
        \State $G\gets G+g_-(z_i)$
    \EndFor
    \State \Return $K$
\EndIf

\For{$s'\in\{+,-\}^{d-1}$}
    \State $s\gets (-,s')$
    \State Define auxiliary ranks and boundaries, for $i=1,\dots,N$ and $l=2,\dots,d$,
    \[
    \rho_{i,l}^{(s)}
    =
    \begin{cases}
    r_{i,l}, & s_l=-,\\
    N-r_{i,l}+1, & s_l=+,
    \end{cases}
    \qquad
    b_{i,l}^{(s)}
    =
    \begin{cases}
    \rho_{i,l}^{(s)}, & s_l=-,\\
    \rho_{i,l}^{(s)}-1, & s_l=+.
    \end{cases}
    \]
    \State Let $\rho_i^{(s)}=(\rho_{i,2}^{(s)},\dots,\rho_{i,d}^{(s)})$.
    \State Let $b_i^{(s)}=(b_{i,2}^{(s)},\dots,b_{i,d}^{(s)})$.
    \State Initialize a $(d-1)$-dimensional Fenwick array $\texttt{T}$ with all entries zero.

    \For{$i=1,\dots,N$}
        \State $G_{i,s}\gets \texttt{T.query}\big(b_i^{(s)}\big)$
        \State $K\gets K+f_s(z_i)G_{i,s}$
        \State $\texttt{T.update}\big(\rho_i^{(s)},g_s(z_i)\big)$
    \EndFor
\EndFor

\State \Return $K$
\end{algorithmic}
\end{algorithm}

\subsection{Memory-efficient implementation of the multi-dimensional Fenwick tree}
\label{appendix: memory-efficient fenwick tree details}

An efficient way to implement the multi-dimensional Fenwick structure is to use a compressed Fenwick tree, which is designed for the coordinates that are actually updated. In other words, after identifying the coordinates that will be updated, we can build a nested tree structure that is specialized for such fixed rank geometry, preserving the same query and update time complexity but with much less memory usage. To display the structure more clearly, we give $d=3$ case as an example instead of formal $d$-dimensional case. We will discuss the correctness of this compressed Fenwick tree in the end of this section. Also, we provide formal algorithms for building the compressed Fenwick tree, and performing query and update operations in this compressed Fenwick tree in Algorithms \ref{alg: build compressed fenwick tree}, \ref{alg: update compressed fenwick tree}, and \ref{alg: query compressed fenwick tree} respectively.

 Note that by introducing auxiliary ranks as in  \Cref{appendix: acceleration in fenwick tree}, computing $C_i$ boils down to a single prefix sum query, so we restrict our attention to the prefix sum query in this example. First, let us define
$$
    \texttt{lowbit}(t) := 2^{\nu_2(t)},
$$
where $\nu_2(t)$ is the largest integer such that $2^{\nu_2(t)}$ divides $t$. For example, $\texttt{lowbit}(12)=4$ since $12=2^2\cdot 3$ and $\nu_2(12)=2$. Also, define $\texttt{I}(t) := \{t-\texttt{lowbit}(t)+1,\dots,t\}$, which is the Fenwick block of $t$. For example, $\texttt{I}(12)=\{9,10,11,12\}$. We briefly introduce the idea of tree-shape implementation first. For $d$-dimensional prefix sum, a naive Fenwick algorithm saves the data as the summation of datapoints in the box $\texttt{I}(a_1)\times \texttt{I}(a_2)\times \dots \times \texttt{I}(a_d)$, which corresponds to
\begin{align*}
\texttt{p}[a_1,\dots,a_d]
=
\sum_{k_1\in \texttt{I}(a_1)}
\cdots
\sum_{k_d\in \texttt{I}(a_d)}
\texttt{T}[k_1,\dots,k_d],
\end{align*}
for all $a_1,\dots,a_d\in \{1,\dots,N\}$. To calculate the prefix sum at $(b_1,\dots,b_d)$, Fenwick algorithm returns it by finding a proper $A_1,\dots,A_d$ such that 
$$
\sum_{k_1\leq b_1}\cdots\sum_{k_d\leq b_d}\texttt{T}[k_1,\dots,k_d]=\sum_{a_1\in A_1}\cdots\sum_{a_d\in A_d}\texttt{p}[a_1,\dots,a_d].
$$

A memory bottleneck of this approach is the size of the multi-dimensional array $\texttt{T}$, which is $O(N^d)$ in the worst case. In practice, at most $N$ distinct update locations are needed. Thus, a nested structure algorithm takes $(a_1,\dots,a_d)$ and $N$ nonempty coordinates as input and returns the exact sum $\texttt{p}[a_1,\dots,a_d]$ by performing iterative queries across dimensions $1$ through $d$. For example, for each $a_1 \in A_1$, we ask which instances among $N$ nonempty coordinates have their first coordinate in $\texttt{I}(a_1)$. With the answer to this question, calculating $\sum_{k_1\in \texttt{I}(a_1)}
\cdots
\sum_{k_d\in \texttt{I}(a_d)}
\texttt{T}[k_1,\dots,k_d]$ boils down to sum of datapoints satisfying $k_1\in \texttt{I}(a_1)$ in the box $\texttt{I}(a_2)\times \dots \times \texttt{I}(a_d)$, which is $(d-1)$-dimensional problem.  Applying this dimension-query exchange idea recursively is the key idea of the nested structure algorithm, which alleviates the memory dependency on $N^d$.
\paragraph{Building Trees.} Now, we shall think $\texttt{T}$ as a nested tree structure, rather than a multi-dimensional array $\texttt{T}=\{\texttt{T}[k_1,\dots,k_d]\}$.
 Let us write $\texttt{T}$ for a compressed three-dimensional Fenwick tree, which we will explain its construction in detail below. 
Suppose that $\texttt{T.geometry}$ be the set of possible update locations in the compressed tree:
\begin{align*}
    \texttt{T.geometry}
    =
    \{
    (2,8,5),\,
    (4,1,7),\,
    (7,6,2),\,
    (9,3,9),\,
    (12,5,4)
    \},
\end{align*} 
and the values inserted at these locations be $v_1,\ v_2,\ v_3,\ v_4,\ v_5,$ respectively. 
Let us define a function $\texttt{T.coords}$ which returns the compressed coordinate list, which is the sorted list of first coordinates of elements in $\texttt{T.geometry}$:
\begin{align*}
    \texttt{T.coords}=(2,4,7,9,12),
\end{align*}
Note that the local compressed index, or equivalently the relative rank $(RR)$ of the first coordinates among the compressed coordinates is labelled as 
\begin{align*}
    RR(2)=1,\qquad
    RR(4)=2,\qquad
    RR(7)=3,\qquad
    RR(9)=4,\qquad
    RR(12)=5.
\end{align*} 
For a Fenwick node indexed by local compressed index $q$, define its one-dimensional Fenwick block by $\texttt{I}(q) = \{q-\texttt{lowbit}(q)+1,\dots,q\}.$
Each top-level Fenwick node $q$ stores a compressed two-dimensional Fenwick tree over
the remaining coordinates $(y,z)$ of all update locations whose compressed first-coordinate
index lies in $\texttt{I}(q)$. To be more precise,
\begin{align*}
\begin{array}{c|c|c}
q & \texttt{I}(q) & \text{points stored in } \texttt{T.child}[q] \text{ as } (y,z) \\
\hline
1 & \{1\}       & \{(8,5)\} \\
2 & \{1,2\}     & \{(8,5),(1,7)\} \\
3 & \{3\}       & \{(6,2)\} \\
4 & \{1,2,3,4\} & \{(8,5),(1,7),(6,2),(3,9)\} \\
5 & \{5\}       & \{(5,4)\}.
\end{array}
\end{align*} 
For example, $\texttt{T.child}[4]$ stores all update locations whose local compressed index belongs to $\texttt{I}(4)=\{1,2,3,4\}$.
This corresponds to first-coordinate values $2,\ 4,\ 7,\ 9,$ and hence $\texttt{T.child}[4]$ is a compressed two-dimensional Fenwick tree built from
\begin{align*}
     \texttt{T.child}[4]\texttt{.geometry}=\{(8,5),(1,7),(6,2),(3,9)\}.
\end{align*} 

Now consider the internal structure of $\texttt{T.child}[4]$. The sorted unique second-coordinates are
\begin{align*}
    \texttt{T.child}[4]\texttt{.coords}=(1,3,6,8).
\end{align*} 
Thus, inside $\texttt{T.child}[4]$, the local compressed indices are labelled as
\begin{align*}
    RR(1)=1,\qquad
    RR(3)=2,\qquad
    RR(6)=3,\qquad
    RR(8)=4.
\end{align*} 
Each such node stores a one-dimensional compressed Fenwick tree over the remaining
coordinate $z$. Therefore, inside $\texttt{T.child}[4]$, the second-level structure is
\begin{align*}
\begin{array}{c|c|c}
q & \texttt{I}(q) & \text{points stored in } \texttt{T.child}[4]\texttt{.child}[q] \text{ as } (z) \\
\hline
1 & \{1\}       & \{7\} \\
2 & \{1,2\}     & \{7,9\} \\
3 & \{3\}       & \{2\} \\
4 & \{1,2,3,4\} & \{2,5,7,9\}.
\end{array}
\end{align*}
Note that a child of $\texttt{T.child}[4]$ for each $q$ is a one-dimensional compressed Fenwick tree, which is a simple array of values indexed by the compressed $z$-coordinates. For example, inside $\texttt{T.child}[4]\texttt{.child}[2]$, the compressed $z$-coordinates are $\{7,9\}$, and the corresponding compressed indices are $1,2$, which are stored as $\texttt{T.child}[4]\texttt{.child}[2]\texttt{.coords}=(7,9)$. Note that $\texttt{T.child}[4]\texttt{.child}[2]$ is a one-dimensional Fenwick tree of length 2, so it stores the cumulative sums of the values inserted at the corresponding coordinates as one dimensional case. We stop branching when we reach the last dimension, or when a child tree has only one point, in which case we can directly store the value at the corresponding coordinate without building a Fenwick tree. For example, $\texttt{T.child}[4]\texttt{.child}[3]$ stores only the remaining coordinate $2$, so we directly store the value inserted at this point without building a one-dimensional Fenwick tree. We provide a formal algorithm for building the compressed Fenwick tree in Algorithm \ref{alg: build compressed fenwick tree} below.

\paragraph{Update and query.} We now illustrate how the update and query operations work in this compressed Fenwick tree. Consider the update operation at the point $(7,6,2)$ with value $v_3$. For each $x,y$ and $z$ level Fenwick tree, we will update all nodes whose Fenwick blocks contain the local compressed index of the update coordinate. We first define a function $\operatorname{UpdatePath}(m,a)$ recovering which child Fenwick nodes to update for a Fenwick tree of size $m$ when the local compressed index of the update coordinate is $a$, i.e.,
\begin{align*}
    q\in\operatorname{UpdatePath}(m,a)
    \quad\Longleftrightarrow\quad
    a\in \texttt{I}(q).
\end{align*}

\begin{algorithm}[H]
\caption{$\operatorname{UpdatePath}(m,a)$}
\begin{algorithmic}[1]
\Require Local Fenwick size $m$, local compressed index $a\in\{1,\dots,m\}$
\Ensure All Fenwick nodes whose blocks contain $a$

\State $P \gets [\,]$
\State $q \gets a$

\While{$q \leq m$}
    \State append $q$ to $P$
    \State $q \gets q+\operatorname{lowbit}(q)$
\EndWhile

\State \Return $P$
\end{algorithmic}
\end{algorithm}

At the top level, the local compressed index of the first coordinate $7$ is $3$, so the update path is $\operatorname{UpdatePath}(| \texttt{T.geometry}|,3) = [3,4]$. This implies that we update both $\texttt{T.child}[3]$ and $\texttt{T.child}[4]$ at the remaining-coordinate location $(6,2)$.

Updating $\texttt{T.child}[3]$ is straightforward: the only remaining coordinate point is $(6,2)$, so the update is immediately done by adding $v_3$ on the value at the corresponding coordinate. For $\texttt{T.child}[4]$, the local compressed index of $6$ is $3$, so the update path is $\operatorname{UpdatePath}(|\texttt{T.child}[4]\texttt{.geometry}|,3) = [3,4]$. This implies that we update both $\texttt{T.child}[4]\texttt{.child}[3]$ and $\texttt{T.child}[4]\texttt{.child}[4]$ at the remaining-coordinate location $2$. Note that $\texttt{T.child}[4]\texttt{.child}[3]$ stores only one point $(6,2)$, so we directly add $v_3$ at this point without building a one-dimensional Fenwick tree. On the other hand, $\texttt{T.child}[4]\texttt{.child}[4]$ is a one-dimensional Fenwick tree with $z$-coordinates $\{2,5,7,9\}$, so we update this Fenwick tree at the local compressed index of $2$, which is $1$. Since $\operatorname{UpdatePath}(|\texttt{T.child}[4]\texttt{.child}[4]\texttt{.geometry}|,1) = [1,2,4]$, we update the Fenwick tree at indices $1,2,4$ by adding $v_3$ to the existing values at these indices. We provide a formal algorithm for the update operation in Algorithm \ref{alg: update compressed fenwick tree} below.

Now, we illustrate how the query operation works in this compressed Fenwick tree. Consider the query $\texttt{T.query}(12,6,6)$, which asks for the sum of all inserted values at locations satisfying $x\leq 12, y\leq 6, z\leq 6.$ Among the five update locations $\texttt{T.geometry}$, the qualifying points are $(7,6,2)$ and $(12,5,4).$ Therefore the correct answer is $\texttt{T.query}(12,6,6)=v_3+v_5.$ Let us see how the compressed Fenwick tree obtains this value. First, we define a function $\operatorname{QueryPath}(m,a)$ which recovers which child Fenwick nodes to query for a Fenwick tree of size $m$ when the query boundary is $a$, i.e.,
\begin{align*}
    \{1,\dots,a\}
    =
    \bigsqcup_{q\in\operatorname{QueryPath}(m,a)}
    \texttt{I}(q).
\end{align*}

\begin{algorithm}[H]
\caption{$\operatorname{QueryPath}(m,a)$}
\begin{algorithmic}[1]
\Require Local prefix index $a\in\{0,\dots,m\}$; $m \in \mathbb N$
\Ensure Fenwick nodes whose blocks form a disjoint partition of $\{1,\dots,a\}$, or $\emptyset$ if $a=0$.

\State $P \gets [\,]$
\State $q \gets a$

\While{$q>0$}
    \State append $q$ to $P$
    \State $q \gets q-\operatorname{lowbit}(q)$
\EndWhile

\State \Return $P$
\end{algorithmic}
\end{algorithm}

Since $\texttt{T.coords}=(2,4,7,9,12),$ the query boundary $x\leq 12$ corresponds to local compressed index $5$. Since $\operatorname{QueryPath}(5,5)=[5,4]$, the query visits $\texttt{T.child}[5]$ and $\texttt{T.child}[4]$.
The node $\texttt{T.child}[5]$ stores only the remaining coordinate $(5,4)$,
corresponding to the original point $(12,5,4)$. Since $(5,4)\preceq(6,6)$,
this node contributes $v_5$. Next, $\texttt{T.child}[4]$ is queried with boundary
$(y,z)\preceq (6,6)$.
Inside $\texttt{T.child}[4]$, the $y$-coordinate list is $\{1,3,6,8\}.$ Since the query boundary $y\leq 6$ corresponds to local compressed index $3$, and $\operatorname{QueryPath}(4,3)=[3,2]$, the query visits $\texttt{T.child}[4]\texttt{.child}[3]$ and $\texttt{T.child}[4]\texttt{.child}[2]$. 
The $\texttt{T.child}[4]\texttt{.child}[3]$ stores $z$-coordinate set $\{2\}$, which contributes $v_3$ because
$2\le 6$. The node $\texttt{T.child}[4]\texttt{.child}[2]$ stores $z$-coordinate set $\{7,9\}$, which contributes nothing
because both $7$ and $9$ are larger than $6$. This recovers the correct query answer $v_3+v_5$. We provide a formal algorithm for the query operation in Algorithm \ref{alg: query compressed fenwick tree} below.

\paragraph{Time and memory complexity.} Note that the $1$-dimensional Fenwick tree supports both query and update in $O(\log m)$ time, where $m$ is the number of coordinates. For $k$-dimensional nested Fenwick tree we build above, $\operatorname{QueryPath}$ and $\operatorname{UpdatePath}$ output $O(\log m)$ Fenwick nodes at each level, and there are $k$ levels. Since the final level is a one-dimensional Fenwick tree, the query and update time complexity of the $k$-dimensional compressed Fenwick tree is $O(\log^k m)$, from $O(\log^{k-1} m)$ visits to the final level and $O(\log m)$ time complexity at the final level. For memory complexity, A single update location is copied along
$O(\log m)$ Fenwick update-path nodes in each of the first $(k-1)$ coordinates.
Hence it reaches $O(\log^{k-1}m)$ final one-dimensional Fenwick trees. Across
all $m$ possible update locations, the total number of point-copies reaching the
final level is therefore $O(m\log^{k-1}m)$. Since each final one-dimensional
compressed Fenwick tree stores only a linear number of slots in the number of
locations assigned to it, the total memory usage is $O(m\log^{k-1}m)$. 

By applying the dimension-saving trick in Section \ref{appendix: acceleration in fenwick tree}, we save one dimension in the Fenwick tree, which implies that $k=d-1$ in the above analysis. Also, our data size is $N$. Therefore, for each $2^{d-1}$ orthants and corresponding Fenwick tree, the query and update time complexity of our algorithm is $O(\log^{d-1} N)$, and the memory usage is $O(N\log^{d-2} N)$. This yields total time complexity $O(2^{d-1} N\log^{d-1} N)$ when $d\geq 1$ and total memory usage $O(2^{d-1} N\log^{d-2} N)$ for the entire algorithm when $d\ge 2$.
When $d=1$, by sorting within $O(N\log N)$ time, the kernel lower triangular sum becomes
$$
K_{ZZ}=\sum_{i=1}^N\sum_{j<i}k(z_i,z_j)=\sum_{i=1}^N f_-(z_i)\sum_{j<i}g_-(z_j),
$$
which can be computed in $O(N)$ time and $O(N)$ memory by maintaining the running sum $\sum_{j<i}g_-(z_j)$.

In summary, the total time complexity is $O(2^{d-1}N \log^{(d-1)\vee 1} N)$ and the total memory usage is $O(2^{d-1} N\log^{(d-2) \vee 0} N)$.

\begin{algorithm}[H]
\caption{\(\operatorname{BuildTree}(\mathcal P,k)\)}\label{alg: build compressed fenwick tree}
\begin{algorithmic}[1]
\Require Possible update locations \(\mathcal P\subseteq \mathbb R^k\)
\Ensure A compressed \(k\)-dimensional Fenwick tree node \(\texttt{T}\)

\State \(\texttt{T.k}\gets k\)
\State $\texttt{T.geometry}\gets\operatorname{Unique}(\mathcal P)$.

\If{\(|\texttt{T.geometry}|=1\)}
    \State \(\texttt{T.type}\gets \textsc{Singleton}\)
    \State \(\texttt{T.point}\gets\) the unique point in \(\texttt{T.geometry}\)
    \State \(\texttt{T.value}\gets 0\)
    \State \Return \(\texttt{T}\)
\EndIf

\State \(\texttt{T.type}\gets \textsc{Fenwick}\)
\State \(\texttt{T.coords}\gets
\operatorname{SortUnique}\{x_1:(x_1,\dots,x_k)\in\texttt{T.geometry}\}\)
\State \(\texttt{T.m}\gets |\texttt{T.coords}|\)

\If{\(k=1\)}
    \For{\(q=1,\dots,\texttt{T.m}\)}
        \State \(\texttt{T.bit}[q]\gets 0\)
    \EndFor
    \State \Return \(\texttt{T}\)
\EndIf

\For{\(q=1,\dots,\texttt{T.m}\)}
    \State \(\texttt{Bucket}[q]\gets [\,]\)
\EndFor

\For{each \(p=(x_1,\dots,x_k)\in\texttt{T.geometry}\)}
    \State \(a\gets 1+\#\{c\in\texttt{T.coords}:c<x_1\}\)
    \State \(\texttt{tail}\gets (x_2,\dots,x_k)\)

    \For{each \(q\in \operatorname{UpdatePath}(\texttt{T.m},a)\)}
        \State append \(\texttt{tail}\) to \(\texttt{Bucket}[q]\)
    \EndFor
\EndFor

\For{\(q=1,\dots,\texttt{T.m}\)}
    \If{\(\texttt{Bucket}[q]\neq\varnothing\)}
        \State \(\texttt{T.child}[q]\gets
        \operatorname{BuildTree}(\texttt{Bucket}[q],k-1)\)
    \Else
        \State \(\texttt{T.child}[q]\gets\varnothing\)
    \EndIf
\EndFor

\State \Return \(\texttt{T}\)
\end{algorithmic}
\end{algorithm}

\begin{algorithm}[H]
\caption{\(\texttt{T.update}(p,v)\)}\label{alg: update compressed fenwick tree}
\begin{algorithmic}[1]
\Require A compressed Fenwick tree node \(\texttt{T}\), possible update location \(p=(x_1,\dots,x_k)\in\texttt{T.geometry}\), value \(v\)
\Ensure Add \(v\) at location \(p\)

\If{\(\texttt{T.type}=\textsc{Singleton}\)}
    \State assert \(p=\texttt{T.point}\)
    \State \(\texttt{T.value}\gets \texttt{T.value}+v\)
    \State \Return
\EndIf

\State \(a\gets 1+\#\{c\in\texttt{T.coords}:c<x_1\}\)

\If{\(\texttt{T.k}=1\)}
    \For{each \(q\in \operatorname{UpdatePath}(\texttt{T.m},a)\)}
        \State \(\texttt{T.bit}[q]\gets \texttt{T.bit}[q]+v\)
    \EndFor
    \State \Return
\EndIf

\State \(\texttt{tail}\gets (x_2,\dots,x_k)\)

\For{each \(q\in \operatorname{UpdatePath}(\texttt{T.m},a)\)}
    \State assert \(\texttt{T.child}[q]\neq\varnothing\)
    \State \(\texttt{T.child}[q]\texttt{.update}(\texttt{tail},v)\)
\EndFor

\State \Return
\end{algorithmic}
\end{algorithm}

\begin{algorithm}[H]
\caption{\(\texttt{T.query}(b)\)}\label{alg: query compressed fenwick tree}
\begin{algorithmic}[1]
\Require A compressed Fenwick tree node \(\texttt{T}\), boundary \(b=(b_1,\dots,b_k)\)
\Ensure Sum of all values at points \(p\) satisfying \(p\preceq b\)

\If{\(\texttt{T.type}=\textsc{Singleton}\)}
    \If{\(\texttt{T.point}\preceq b\)}
        \State \Return \(\texttt{T.value}\)
    \Else
        \State \Return \(0\)
    \EndIf
\EndIf

\State \(a\gets \#\{c\in\texttt{T.coords}:c\le b_1\}\)
\State \(\texttt{ans}\gets 0\)

\If{\(a=0\)}
    \State \Return \(0\)
\EndIf

\If{\(\texttt{T.k}=1\)}
    \For{each \(q\in \operatorname{QueryPath}(\texttt{T.m},a)\)}
        \State \(\texttt{ans}\gets \texttt{ans}+\texttt{T.bit}[q]\)
    \EndFor
    \State \Return \(\texttt{ans}\)
\EndIf

\State \(\texttt{tailBoundary}\gets (b_2,\dots,b_k)\)

\For{each \(q\in \operatorname{QueryPath}(\texttt{T.m},a)\)}
    \If{\(\texttt{T.child}[q]\neq\varnothing\)}
        \State \(\texttt{ans}\gets
        \texttt{ans}
        +
        \texttt{T.child}[q]\texttt{.query}(\texttt{tailBoundary})\)
    \EndIf
\EndFor

\State \Return \(\texttt{ans}\)
\end{algorithmic}
\end{algorithm}

\paragraph{Correctness.}
We now verify that the compressed tree gives the same answer as a standard dense multi-dimensional Fenwick tree restricted to the possible update locations $\texttt{T.geometry}$.

Let $V(p)$ denote the total value inserted so far at location $p\in\texttt{T.geometry}$. We prove the following invariant by induction on the dimension $k$:
\begin{align*}
    \texttt{T.query}(b)
    =
    \sum_{\substack{p\in\texttt{T.geometry}\\ p\preceq b}}
    V(p).
\end{align*}
For $k=1$, this is exactly the standard one-dimensional Fenwick tree invariant. Each Fenwick entry $q$ stores the partial sum over the block $\texttt{I}(q)$. An update at local index $a$ adds $v$ to precisely those entries $q$ satisfying $a\in\texttt{I}(q)$, namely $q\in\operatorname{UpdatePath}(\texttt{T.m},a)$. A query at local prefix index $a$ sums entries over $q\in\operatorname{QueryPath}(\texttt{T.m},a)$, whose blocks form a disjoint partition of $\{1,\dots,a\}$. Hence the returned value is the desired prefix sum.

Now suppose the invariant holds for dimension $k-1$. Consider a $k$-dimensional compressed tree $\texttt{T}$. By construction, $\texttt{T.child}[q]$ is built from the tails of exactly those update locations whose first-coordinate local rank lies in $\texttt{I}(q)$:
\begin{align*}
    \texttt{T.child}[q]{\texttt{.geometry}}
    =
    \big\{
    \operatorname{tail}(p):
    p=(x_1,\dots,x_k)\in\texttt{T.geometry},
    \ R_{\texttt{T}}(x_1)\in\texttt{I}(q)
    \big\}.
\end{align*}
When $\texttt{T.update}(p,v)$ is called with first-coordinate local rank $a=R_{\texttt{T}}(x_1)$, the algorithm recursively updates exactly those children $q$ for which
\begin{align*}
    q\in\operatorname{UpdatePath}(\texttt{T.m},a),
\end{align*}
or equivalently,
\begin{align*}
    a\in\texttt{I}(q).
\end{align*}
Thus every child tree $\texttt{T.child}[q]$ receives exactly the contributions from the update locations whose first-coordinate ranks belong to its Fenwick block $\texttt{I}(q)$. If several parent locations have the same tail, their weights are aggregated at that child location. Specifically, the total weight at a child location $t$ is
\begin{align*}
V_q(t)=\sum_{\substack{p\in\texttt{T.geometry}\\R_{\texttt{T}}(p_1)\in\texttt{I}(q)\\\operatorname{tail}(p)=t}}V(p).
\end{align*}

Next consider a query boundary $b=(b_1,\dots,b_k)$, and let
\begin{align*}
    a=B_{\texttt{T}}(b_1)
    =
    \#\{c\in\texttt{T.coords}:c\le b_1\}.
\end{align*}
The first-coordinate prefix $\{1,\dots,a\}$ decomposes as the disjoint union
\begin{align*}
    \{1,\dots,a\}
    =
    \bigsqcup_{q\in\operatorname{QueryPath}(\texttt{T.m},a)}
    \texttt{I}(q).
\end{align*}
Therefore,
\begin{align*}
\texttt{T.query}(b)
&=
\sum_{q\in\operatorname{QueryPath}(\texttt{T.m},a)}
\texttt{T.child}[q]\texttt{.query}(b_2,\dots,b_k)\\
&=
\sum_{q\in\operatorname{QueryPath}(\texttt{T.m},a)}
\sum_{\substack{
p\in\texttt{T.geometry}\\
R_{\texttt{T}}(p_1)\in\texttt{I}(q)\\
\operatorname{tail}(p)\preceq (b_2,\dots,b_k)
}}
V(p),
\end{align*}
where the second equality follows from the induction hypothesis applied to each child tree. Since the blocks $\texttt{I}(q)$ in the query path are disjoint and their union is $\{1,\dots,a\}$, the last display equals
\begin{align*}
    \sum_{\substack{
    p\in\texttt{T.geometry}\\
    R_{\texttt{T}}(p_1)\le a\\
    \operatorname{tail}(p)\preceq (b_2,\dots,b_k)
    }}
    V(p).
\end{align*}
Finally, $R_{\texttt{T}}(p_1)\le a$ is equivalent to $p_1\le b_1$ among the compressed coordinates. Hence
\begin{align*}
    \texttt{T.query}(b)
    =
    \sum_{\substack{p\in\texttt{T.geometry}\\p\preceq b}}V(p),
\end{align*}
which proves the invariant for dimension $k$.

\section{More details for dimensionality reduction}
\label{sec:app-dimred}

For random vectors $U$ and $V$ with square-integrable densities
$f_U$ and $f_V$, write
\[
\ell_2(U,V):=\|f_U-f_V\|_{L^2}.
\]

\subsection{Theoretical results}
Suppose \(\vxi\), and \(\vxi'\) have densities $f_{\vxi}$ and $f_{\vxi'}$ respectively. For simplicity we are assuming $f_{\vxi}=f_{\vxi'}$. However, this is not necessary.
Let \(
\|\nabla f_\xi\|_{L^2(A)}
:=
\left(
\int_A \|\nabla f_\xi(z)\|_2^2 \, dz
\right)^{1/2}.
\)

\begin{assumption}\label{ass:general-smooth}
Assume that the density $f_{\vxi}$ of $\vxi$ is supported on a convex set $A\subseteq\R^d$. For each $\vM\in\R^{d\times r}$ with $\vM^\top\vM=I_r$, define $A_{\vM}:=\vM^\top A\subseteq\R^r$. Assume the following:
\begin{enumerate}
    \item There exists a constant $C\geq0$ such that, for all $\vM,\vN\in\R^{d\times r}$ with $\vM^\top\vM=\vN^\top\vN=I_r$,
    \begin{align*}
    \ell_2(\vM^\top\vxi,\vN^\top\vxi)\leq C\|\vM-\vN\|.
    \end{align*}
    \item There exist constants $\ell,L>0$ such that, for every $\vM\in\R^{d\times r}$ with $\vM^\top\vM=I_r$, the restriction of $f_{\vM^\top\vxi}$ to $\operatorname{int}(A_{\vM})$ belongs to $W^{1,2}(\operatorname{int}(A_{\vM}))$ and
    \begin{equation}\begin{aligned}
    \|f_{\vM^\top\vxi}\|_{L^\infty(A_{\vM})}&\leq\ell^r,\\
    \min\left\{\|\nabla f_{\vM^\top\vxi}\|_{L^2(A_{\vM})}^2,\|\nabla f_{\vM^\top\vxi}\|_{L^\infty(A_{\vM})}^2\Vol(A_{\vM})\right\}&\leq L^{2r}.
    \end{aligned}\end{equation}
    Here the gradients are weak derivatives on $\operatorname{int}(A_{\vM})$.
    \item The projected supports have uniformly bounded perimeter:
    \begin{align*}
    P_r:=\sup_{\vM\in\R^{d\times r}:\,\vM^\top\vM=I_r}\Per(A_{\vM})<\infty,
    \end{align*}
    where $\Per(\R^r)=0$.
\end{enumerate}
\end{assumption}

\begin{table}[h]
\centering
\small
\renewcommand{\arraystretch}{1.45}
\begin{tabular}{c|c|c}
\hline
Noise distribution & Density \(f(x)\) & \(\Theta(\|\nabla f\|_{L_p})\) \\
\hline
Gaussian
&
\(\displaystyle
(2\pi\sigma^2)^{-d/2}
e^{-\|x\|_2^2/(2\sigma^2)}
\)
&
\(\displaystyle
\sqrt{1+d/p}\,
(\sqrt{2\pi})^{-d(1-1/p)}
\sigma^{-1-d(1-1/p)}
p^{-\frac{d}{2p}}
\)
\\
\hline
Product Laplace
&
\(\displaystyle
(2b)^{-d}e^{-\|x\|_1/b}
\)
&
\(\displaystyle
\sqrt d\,
2^{-d(1-1/p)}
b^{-1-d(1-1/p)} 
p^{-d/p}
\)
\\
\hline
Uniform on $A$
&
\(\displaystyle
\mathrm{Vol}(A)^{-1}\mathbf 1_A(x)
\)
&
\(\displaystyle
\infty
\)
\\
\hline
\end{tabular}

\caption{\(L_p\) gradient norms for common noise distributions up to constant factors.}
\end{table}

\begin{lemma}\label{lem:generalgradbound}
Suppose the density $f_{\vxi}$ is supported on a convex set $A\subseteq\R^d$ of finite perimeter, with $f_{\vxi}|_{\operatorname{int}(A)}\in W^{1,2}(\operatorname{int}(A))$ and $\|f_{\vxi}\|_{L^\infty(A)}<\infty$. Then, for every $\vh\in\R^d$,
\begin{equation}\begin{aligned}
\int_{\mathbb R^d}(f_{\vxi}(\vz+\vh)-f_{\vxi}(\vz))^2\,d\vz
&\leq\|\vh\|_2^2\min\left\{\|\nabla f_{\vxi}\|_{L^2(A)}^2,\|\nabla f_{\vxi}\|_{L^\infty(A)}^2\Vol(A)\right\}\\
&\quad+2\|f_{\vxi}\|_{L^\infty(A)}^2\Per(A)\|\vh\|_2.
\end{aligned}\end{equation}
Here the gradient is the weak gradient in $\operatorname{int}(A)$, and $\Per(\R^d)=0$.
\end{lemma}

\begin{proof}
For any vector $\vh\in\R^d$, define the good set
\begin{align*}
G_{\vh}:=\{\vz\in A:\vz+\vh\in A\}.
\end{align*}
By convexity and the absolute continuity of Sobolev functions along almost every line parallel to $\vh$, for almost every $\vz\in G_{\vh}$,
\begin{align*}
f_{\vxi}(\vz+\vh)-f_{\vxi}(\vz)=\int_0^1\nabla f_{\vxi}(\vz+t\vh)^\top\vh\,dt.
\end{align*}
It follows that
\begin{equation}\begin{aligned}
\int_{G_{\vh}}(f_{\vxi}(\vz+\vh)-f_{\vxi}(\vz))^2\,d\vz
&=\int_{G_{\vh}}\left|\int_0^1\nabla f_{\vxi}(\vz+t\vh)^\top\vh\,dt\right|^2\,d\vz\\
&\leq\int_{G_{\vh}}\int_0^1\left|\nabla f_{\vxi}(\vz+t\vh)^\top\vh\right|^2\,dt\,d\vz\\
&\leq\|\vh\|_2^2\int_0^1\int_{G_{\vh}}\|\nabla f_{\vxi}(\vz+t\vh)\|_2^2\,d\vz\,dt\\
&\leq\|\vh\|_2^2\|\nabla f_{\vxi}\|_{L^2(A)}^2\\
&\leq\|\vh\|_2^2\min\left\{\|\nabla f_{\vxi}\|_{L^2(A)}^2,\|\nabla f_{\vxi}\|_{L^\infty(A)}^2\Vol(A)\right\},
\end{aligned}\end{equation}
where we used $G_{\vh}+t\vh\subseteq A$ for $t\in[0,1]$ and $\|\nabla f_{\vxi}\|_{L^2(A)}^2\leq\|\nabla f_{\vxi}\|_{L^\infty(A)}^2\Vol(A)$.

Next, define the bad set
\begin{align*}
B_{\vh}:=\{\vz:\text{exactly one of }\vz\text{ and }\vz+\vh\text{ belongs to }A\}.
\end{align*}
Since $f_{\vxi}$ vanishes almost everywhere outside $A$,
\begin{equation}\begin{aligned}
\int_{B_{\vh}}(f_{\vxi}(\vz+\vh)-f_{\vxi}(\vz))^2\,d\vz
&=\int_{B_{\vh}}\left(f_{\vxi}(\vz)^2+f_{\vxi}(\vz+\vh)^2\right)\,d\vz\\
&\leq2\|f_{\vxi}\|_{L^\infty(A)}^2\Vol(B_{\vh}).
\end{aligned}\end{equation}
The translation bound for sets of finite perimeter gives
\begin{align*}
\Vol(B_{\vh})=\int_{\mathbb R^d}|\mathbf1_A(\vz+\vh)-\mathbf1_A(\vz)|\,d\vz\leq\Per(A)\|\vh\|_2.
\end{align*}
Consequently,
\begin{align*}
\int_{B_{\vh}}(f_{\vxi}(\vz+\vh)-f_{\vxi}(\vz))^2\,d\vz\leq2\|f_{\vxi}\|_{L^\infty(A)}^2\Per(A)\|\vh\|_2.
\end{align*}
The integrand vanishes almost everywhere outside $G_{\vh}\cup B_{\vh}$. Combining the two bounds therefore proves the result.
\end{proof}

\begin{lemma}\label{lem:general_l2projected}
Assume that the common density $f_{\vxi}=f_{\vxi'}$ satisfies Assumption~\ref{ass:general-smooth}, and let $\max\{\E\|\vu\|^2,\E\|\vv\|^2\}\leq\mk^2$. Then, for any $\widehat\vM\in\R^{d\times r}$ with orthonormal columns such that $\|\widehat\vM-\vM\vO\|\leq\epsilon$ for some orthogonal matrix $\vO\in\R^{r\times r}$,
\begin{equation}\begin{aligned}
\ell_2(\widehat\vM^\top\vx,\widehat\vM^\top\vy)
&\geq\ell_2(\vO^\top\vM^\top\vx,\vO^\top\vM^\top\vy)\\
&\quad-3\sqrt{L^{2r}\epsilon^2\mk^2+2\ell^{2r}P_r\epsilon\mk+C^2\epsilon^2},
\end{aligned}\end{equation}
where $P_r$ is the uniform projected-perimeter bound in Assumption~\ref{ass:general-smooth}.
\end{lemma}

\begin{proof}
First, by the triangle inequality,
\begin{equation}\label{eq:triangle-lower}\begin{aligned}
\ell_2(\widehat\vM^\top\vx,\widehat\vM^\top\vy)
&\geq\ell_2(\vO^\top\vM^\top\vx,\vO^\top\vM^\top\vy)\\
&\quad-\ell_2(\vO^\top\vM^\top\vx,\widehat\vM^\top\vx)-\ell_2(\vO^\top\vM^\top\vy,\widehat\vM^\top\vy).
\end{aligned}\end{equation}
We bound the last two terms on the right-hand side of \eqref{eq:triangle-lower}. We have
\begin{align*}
\widehat\vM^\top\vx=\vO^\top\vM^\top\vx+(\widehat\vM-\vM\vO)^\top\vx=\vO^\top\vu+\vO^\top\vM^\top\vxi+(\widehat\vM-\vM\vO)^\top\vx.
\end{align*}
First, note that independence of $\vu$ and $\vxi$ gives
\begin{align*}
f_{\vM^\top\vx}(\vz)=\E_{\vu}\big[f_{\vM^\top\vxi}(\vz-\vu)\big].
\end{align*}
Using the corresponding identities for the two projections and Jensen's inequality, we obtain
\begin{equation}\begin{aligned}
&\ell_2(\vO^\top\vM^\top\vx,\widehat\vM^\top\vx)^2\\
&=\int_{\mathbb R^r}\left(\E_{\vu}[f_{\vO^\top\vM^\top\vxi}(\vz-\vO^\top\vu)]-\E_{\vu}[f_{\widehat\vM^\top\vxi}(\vz-\widehat\vM^\top\vM\vu)]\right)^2\,d\vz\\
&\leq\E_{\vu}\int_{\mathbb R^r}\left(f_{\vO^\top\vM^\top\vxi}(\vz-\vO^\top\vu)-f_{\widehat\vM^\top\vxi}(\vz-\widehat\vM^\top\vM\vu)\right)^2\,d\vz\\
&\leq2\E_{\vu}\int_{\mathbb R^r}\left(f_{\vO^\top\vM^\top\vxi}(\vz-\vO^\top\vu)-f_{\vO^\top\vM^\top\vxi}(\vz-\widehat\vM^\top\vM\vu)\right)^2\,d\vz\\
&\quad+2\E_{\vu}\int_{\mathbb R^r}\left(f_{\vO^\top\vM^\top\vxi}(\vz-\widehat\vM^\top\vM\vu)-f_{\widehat\vM^\top\vxi}(\vz-\widehat\vM^\top\vM\vu)\right)^2\,d\vz\\
&\leq2L^{2r}\|\vO^\top-\widehat\vM^\top\vM\|^2\E\|\vu\|^2\\
&\quad+4\ell^{2r}P_r\|\vO^\top-\widehat\vM^\top\vM\|\E\|\vu\|+2C^2\|\vM\vO-\widehat\vM\|^2\\
&\leq2\left(L^{2r}\epsilon^2\mk^2+2\ell^{2r}P_r\epsilon\mk+C^2\epsilon^2\right).
\end{aligned}\end{equation}
For the first integral in the split, we applied Lemma~\ref{lem:generalgradbound} to the projected noise density on $A_{\vM\vO}$, using $\Per(A_{\vM\vO})\leq P_r$. For the second integral, the common translation cancels, so Assumption~\ref{ass:general-smooth} bounds it by $C^2\|\vM\vO-\widehat\vM\|^2$, without a latent moment factor. Finally, we used
\begin{align*}
\|\vO^\top-\widehat\vM^\top\vM\|=\|(\vM\vO-\widehat\vM)^\top\vM\|\leq\epsilon,\qquad \E\|\vu\|\leq\mk.
\end{align*}
An analogous bound holds for the two projections of $\vy$. Substituting both bounds into \eqref{eq:triangle-lower} and using $2\sqrt2\leq3$ proves the result.
\end{proof}

\begin{corollary}\label{cor:l2projected}
Assume that the common density $f_{\vxi}=f_{\vxi'}$ satisfies Assumption~\ref{ass:general-smooth} and has full support on $\R^d$. Let $\max\{\E\|\vu\|^2,\E\|\vv\|^2\}\leq\mk^2$. Then, for any $\widehat\vM\in\R^{d\times r}$ with orthonormal columns such that $\|\widehat\vM-\vM\vO\|\leq\epsilon$ for some orthogonal matrix $\vO\in\R^{r\times r}$,
\begin{align*}
\ell_2(\widehat\vM^\top\vx,\widehat\vM^\top\vy)\geq\ell_2(\vO^\top\vM^\top\vx,\vO^\top\vM^\top\vy)-3\epsilon\sqrt{L^{2r}\mk^2+C^2}.
\end{align*}
\end{corollary}

\begin{proof}[Proof of Corollary~\ref{cor:l2projected}]
This follows directly from Lemma~\ref{lem:general_l2projected} with $A=\R^d$, since every projected support is $\R^r$ and hence $P_r=0$.
\end{proof}

\paragraph{Verification of Assumption~\ref{ass:general-smooth} for isotropic Gaussian noise.}
Suppose $\vxi\sim\mathcal N(0,\sigma^2I_d)$ with $\sigma>0$. For any $\vM\in\mathbb R^{d\times r}$ satisfying $\vM^\top\vM=I_r$,
\begin{align*}
\vM^\top\vxi\sim\mathcal N(0,\sigma^2I_r).
\end{align*}
Hence
\begin{align*}
f_{\vM^\top\vxi}(\vz)=(2\pi\sigma^2)^{-r/2}\exp\left(-\frac{\|\vz\|_2^2}{2\sigma^2}\right),\qquad \vz\in\mathbb R^r.
\end{align*}
Therefore,
\begin{align*}
\|f_{\vM^\top\vxi}\|_\infty=(2\pi\sigma^2)^{-r/2}=\left(\frac1{\sqrt{2\pi}\sigma}\right)^r.
\end{align*}
Moreover,
\begin{align*}
\nabla f_{\vM^\top\vxi}(\vz)=-\frac{\vz}{\sigma^2}f_{\vM^\top\vxi}(\vz),
\end{align*}
and hence
\begin{equation}\begin{aligned}
\|\nabla f_{\vM^\top\vxi}\|_{L^2(\mathbb R^r)}^2
&=\int_{\mathbb R^r}\frac{\|\vz\|_2^2}{\sigma^4}f_{\vM^\top\vxi}(\vz)^2\,d\vz\\
&=\frac{r}{2\sigma^2}(4\pi\sigma^2)^{-r/2}
=\frac{r}{2\sigma^2}\left(\frac1{2\sqrt{\pi}\sigma}\right)^r.
\end{aligned}\end{equation}
Thus the density and gradient bounds in Assumption~\ref{ass:general-smooth} hold with
\begin{align*}
\ell=\frac1{\sqrt{2\pi}\sigma},\qquad L=(2\sqrt{\pi}\sigma)^{-1/2}\left(\frac{r}{2\sigma^2}\right)^{1/(2r)}.
\end{align*}
The projected densities belong to $W^{1,2}(\mathbb R^r)$, and taking $A=\mathbb R^d$ gives $A_{\vM}=\mathbb R^r$ for every orthonormal $\vM$, so $P_r=0$.

Finally, for any two orthonormal matrices $\vM,\vN\in\mathbb R^{d\times r}$, both $\vM^\top\vxi$ and $\vN^\top\vxi$ have law $\mathcal N(0,\sigma^2I_r)$. Hence
\begin{align*}
\ell_2(\vM^\top\vxi,\vN^\top\vxi)=0,
\end{align*}
so the Lipschitz condition
\begin{align*}
\ell_2(\vM^\top\vxi,\vN^\top\vxi)\leq C\|\vM-\vN\|
\end{align*}
holds with $C=0$. This verifies Assumption~\ref{ass:general-smooth}.
\begin{proof}[Proof of Lemma~\ref{lem:pca}]
We first control the error in the pooled covariance estimate, then bound the resulting loss in projected $L_2$ separation. Let $n_{\rm pca}:=|\vX^{\rm pca}|$, $m_{\rm pca}:=|\vY^{\rm pca}|$, $N_{\rm pca}:=n_{\rm pca}+m_{\rm pca}$, and $w:=n_{\rm pca}/N_{\rm pca}$. Write $\mu_\vu:=\E[\vu]$, $\mu_\vv:=\E[\vv]$, $\Sigma_\vu:=\operatorname{Cov}(\vu)$, and $\Sigma_\vv:=\operatorname{Cov}(\vv)$. Since the noise is standard Gaussian, the population covariance of the pooled distribution is
\begin{align*}
\Sigma_{\rm pool}=I_d+\vM\Big[w\Sigma_\vu+(1-w)\Sigma_\vv+w(1-w)(\mu_\vu-\mu_\vv)(\mu_\vu-\mu_\vv)^\top\Big]\vM^\top.
\end{align*}
The assumptions $\Sigma_\vu,\Sigma_\vv\succeq\gamma I_r$ imply that $\lambda_{r+1}(\Sigma_{\rm pool})=1$ and $\lambda_r(\Sigma_{\rm pool})\geq1+\gamma$. Thus its leading $r$-dimensional eigenspace is the column space of $\vM$, with eigengap at least $\gamma$.

Let $\bar\vX^{\rm pca}$ and $\bar\vY^{\rm pca}$ denote the sample means of the two PCA subsamples, and let $\hat\Sigma_1$ and $\hat\Sigma_2$ denote their centered empirical covariance matrices, with denominators $n_{\rm pca}$ and $m_{\rm pca}$, respectively. Using denominator $N_{\rm pca}$ for the pooled empirical covariance, we have
\begin{equation*}\begin{aligned}
\hat\Sigma
&=w\hat\Sigma_1+(1-w)\hat\Sigma_2\\
&\quad+w(1-w)(\bar\vX^{\rm pca}-\bar\vY^{\rm pca})(\bar\vX^{\rm pca}-\bar\vY^{\rm pca})^\top.
\end{aligned}\end{equation*}
To control the last term, write $\mu_\vx:=\vM\mu_\vu$, $\mu_\vy:=\vM\mu_\vv$, $\Delta_\mu:=\mu_\vx-\mu_\vy$, and $e:=(\bar\vX^{\rm pca}-\mu_\vx)-(\bar\vY^{\rm pca}-\mu_\vy)$. The population covariances satisfy
\begin{equation*}\begin{aligned}
\Sigma_\vx&:=\operatorname{Cov}(\vx)=\vM\Sigma_\vu\vM^\top+I_d,\\
\Sigma_\vy&:=\operatorname{Cov}(\vy)=\vM\Sigma_\vv\vM^\top+I_d.
\end{aligned}\end{equation*}
By independence of the two PCA subsamples and the assumed latent second-moment bound,
\begin{equation*}\begin{aligned}
\E\|e\|^2
&=\frac{\operatorname{tr}(\Sigma_\vx)}{n_{\rm pca}}+\frac{\operatorname{tr}(\Sigma_\vy)}{m_{\rm pca}}\\
&\leq d(1+\lambda)\left(\frac1{n_{\rm pca}}+\frac1{m_{\rm pca}}\right),\\
\|\Delta_\mu\|&=\|\mu_\vu-\mu_\vv\|\leq2\mk.
\end{aligned}\end{equation*}
Since $\bar\vX^{\rm pca}-\bar\vY^{\rm pca}=\Delta_\mu+e$, expanding the between-group term and applying the triangle and Cauchy--Schwarz inequalities gives
\begin{equation*}\begin{aligned}
\E\|\hat\Sigma-\Sigma_{\rm pool}\|
&\leq w\E\|\hat\Sigma_1-\Sigma_\vx\|+(1-w)\E\|\hat\Sigma_2-\Sigma_\vy\|\\
&\quad+w(1-w)\left(2\|\Delta_\mu\|\sqrt{\E\|e\|^2}+\E\|e\|^2\right).
\end{aligned}\end{equation*}

To bound the within-group covariance errors, set $a:=\eta/(2\eta+2)$, the exponent in the covariance-concentration rate. Applying \citet[Corollary~1.2]{srivastava2013covariance} to the population-centered observations under Assumption~\ref{ass:strong-regularity}, and accounting for empirical centering, yields
\begin{equation*}\begin{aligned}
\E\|\hat\Sigma_1-\Sigma_\vx\|
&\leq C_{\rm cov}(1+\lambda)\left(\frac d{n_{\rm pca}}\right)^a+\frac{d(1+\lambda)}{n_{\rm pca}},\\
\E\|\hat\Sigma_2-\Sigma_\vy\|
&\leq C_{\rm cov}(1+\lambda)\left(\frac d{m_{\rm pca}}\right)^a+\frac{d(1+\lambda)}{m_{\rm pca}},
\end{aligned}\end{equation*}
where $C_{\rm cov}>0$ depends only on the strong-regularity constants. The additional terms account for replacing the population means by their empirical counterparts. Since $0<a<1/2$, when $n_{\rm pca}\wedge m_{\rm pca}\geq d$, all sample-mean contributions can be absorbed into the covariance-concentration rate. Consequently,
\begin{align*}
\E\|\hat\Sigma-\Sigma_{\rm pool}\|\leq C_\Sigma\left(\frac d{n_{\rm pca}\wedge m_{\rm pca}}\right)^a,
\end{align*}
where $C_\Sigma>0$ depends only on $C_{\rm cov}$, $\eta$, $\lambda$, and $\mk$, and is independent of $n$ and $d$. Fix $\zeta\in(0,1)$. Markov's inequality then implies that, with probability at least $1-\zeta$ over the PCA subsamples,
\begin{align*}
\|\hat\Sigma-\Sigma_{\rm pool}\|\leq\frac{C_\Sigma}{\zeta}\left(\frac d{n_{\rm pca}\wedge m_{\rm pca}}\right)^a.
\end{align*}

We next translate this covariance error into a loss in projected separation. By the eigengap established above and Theorem~2 of \citet{yu2015useful}, there exists an orthogonal matrix $\vO\in\mathbb R^{r\times r}$ such that, on the same event,
\begin{align*}
\|\hat\vM-\vM\vO\|\leq\frac{2\sqrt{8r}}{\gamma}\|\hat\Sigma-\Sigma_{\rm pool}\|\leq\frac{2\sqrt{8r}C_\Sigma}{\zeta\gamma}\left(\frac d{n_{\rm pca}\wedge m_{\rm pca}}\right)^a.
\end{align*}
To apply Corollary~\ref{cor:l2projected}, recall that the Gaussian verification of Assumption~\ref{ass:general-smooth} has vanishing projected-noise Lipschitz constant and, for $\sigma=1$,
\begin{align*}
L=(2\sqrt{\pi})^{-1/2}(r/2)^{1/(2r)},\qquad L^r=\sqrt{r/2}\,(2\sqrt{\pi})^{-r/2}.
\end{align*}
Combining the corollary with the preceding subspace bound therefore gives
\begin{equation*}\begin{aligned}
\ell_2(\hat\vM^\top\vx,\hat\vM^\top\vy)
&\geq\|p_M-q_M\|_2-A\left(\frac d{n_{\rm pca}\wedge m_{\rm pca}}\right)^a,\\
A&:=\frac{12C_\Sigma\mk\sqrt{2r}\,L^r}{\zeta\gamma}
=\frac{12C_\Sigma\mk r}{\zeta\gamma(2\sqrt{\pi})^{r/2}}.
\end{aligned}\end{equation*}
Here we use the invariance of $L_2$ distance under orthogonal rotations, and the projected densities are understood conditionally on the PCA subsamples. The common centering by $\bar\vZ^{\rm pca}$ in Algorithm~\ref{alg:pca-mmd} also leaves this distance unchanged.

It remains to make the projection loss smaller than half the oracle separation. Set $b:=2s/(4s+r)$, so that the assumed separation is $\|p_M-q_M\|_2\geq C_rN^{-b}$. It suffices to require
\begin{align*}
A\left(\frac d{n_{\rm pca}\wedge m_{\rm pca}}\right)^a\leq\frac{C_r}{2}N^{-b}.
\end{align*}
With $n_{\rm pca}=n/2$, $m_{\rm pca}=m/2$, and the balanced-sample assumption $n\leq m\leq Cn$, we have $n_{\rm pca}\wedge m_{\rm pca}=n/2$ and $N\leq(1+C)n$. Hence a sufficient condition, together with its equivalent rearrangement, is
\begin{equation*}\begin{aligned}
A\left(\frac{2d}{n}\right)^a&\leq\frac{C_r}{2}(1+C)^{-b}n^{-b},\\
n^{a-b}&\geq\frac{2^{a+1}(1+C)^bA}{C_r}d^a.
\end{aligned}\end{equation*}
The assumption $\eta>4s/r$ ensures that the covariance-error exponent exceeds the separation exponent:
\begin{align*}
a-b=\frac{\eta r-4s}{(2\eta+2)(4s+r)}>0,\qquad \frac{a}{a-b}=\frac{\eta(4s+r)}{\eta r-4s}.
\end{align*}
Thus the preceding conditions hold whenever
\begin{align*}
n\geq C_{\rm PCA}d^{\eta(4s+r)/(\eta r-4s)},
\end{align*}
where $C_{\rm PCA}>0$ depends only on $r,s,\eta,C_\Sigma/\gamma,\mk,C_r,\zeta$ and the fixed sample-size balance constant. Taking $C_{\rm PCA}$ sufficiently large also ensures $n_{\rm pca}\wedge m_{\rm pca}\geq d$; integer rounding in the half-splits changes only this constant. Under this sample-size condition, the preceding high-probability event implies
\begin{align*}
\ell_2(\hat\vM^\top\vx,\hat\vM^\top\vy)\geq\|p_M-q_M\|_2-\frac{C_r}{2}N^{-b}\geq\frac12\|p_M-q_M\|_2.
\end{align*}
Therefore,
\begin{align*}
\Pr\left(\ell_2(\hat\vM^\top\vx,\hat\vM^\top\vy)\geq\frac12\|p_M-q_M\|_2\right)\geq1-\zeta,
\end{align*}
which completes the proof.
\end{proof}

\subsection{Algorithm pseudocode}
\begin{algorithm}[H]
\caption{\label{alg:pca-mmd}Sample-splitting PCA-MMD test}
\begin{algorithmic}[1]
\Require Samples $X=(X_1,\ldots,X_n)$, $Y=(Y_1,\ldots,Y_m)$; projection dimension $r$;
kernel $\kappa_\lambda$; level $\alpha$; permutations $B$.
\Ensure Test decision $\Delta_\alpha^{\rm PCA}$.

\State Randomly split
$\vX=\vX^{\rm pca}\sqcup \vX^{\rm test}$ and
$\vY=\vY^{\rm pca}\sqcup \vY^{\rm test}$.
\State Let $\vZ^{\rm pca}=\vX^{\rm pca}\cup \vY^{\rm pca}$ and compute its mean
$\bar \vZ^{\rm pca}$ and covariance $\widehat\Sigma$.
\State Let $\widehat \vM\in\mathbb{R}^{d\times r}$ be the top $r$ eigenvectors of
$\widehat\Sigma$.
\State Project the held-out data:
\[
\widetilde \vX=\{\widehat \vM^\top(x-\bar \vZ^{\rm pca}):x\in X^{\rm test}\},
\qquad
\widetilde \vY=\{\widehat \vM^\top(y-\bar \vZ^{\rm pca}):y\in Y^{\rm test}\}.
\]
\State Compute
\[
T_0=\widehat{\mathrm{MMD}}^2(\widetilde \vX,\widetilde \vY;\kappa_\lambda),
\]
where all kernel sums in $\widehat{\mathrm{MMD}}^2$ are computed using
Algorithm~\ref{alg:fast-kernel-sum}.
\For{$b=1,\ldots,B$}
    \State Randomly permute the labels of the pooled projected sample
    $\widetilde \vZ=\widetilde \vX\cup \widetilde \vY$ to obtain
    $(\widetilde \vX^{\pi_b},\widetilde \vY^{\pi_b})$.
    \State Compute
    $T_b=\widehat{\mathrm{MMD}}^2
    (\widetilde \vX^{\pi_b},\widetilde \vY^{\pi_b};\kappa_\lambda),$
    again using Algorithm~\ref{alg:fast-kernel-sum}.
\EndFor
\State Let $q_{1-\alpha,B}$ be the
$\lceil(1-\alpha)(B+1)\rceil$-th order statistic of
$\{T_0,T_1,\ldots,T_B\}$.
\State \Return $\Delta_\alpha^{\rm PCA}=\mathbf{1}\{T_0>q_{1-\alpha,B}\}$.
\end{algorithmic}
\end{algorithm}

\newpage

\clearpage
\section{Additional experiments}
\label{sec:additional-experiments}

This section complements the experiments in Section~\ref{sec:exps}
with an application to MNIST, a study of dimension and approximation
budget, an evaluation of PCA-Fenwick under increasing ambient dimension,
and comparisons with additional baselines on a Gaussian-grid benchmark.
We use the median heuristic for bandwidth selection \citep{gretton2012kernel} throughout the experiments.

\subsection{MNIST experiments}
\label{sec:mnist}

\begin{figure}[h]
    \centering
    \includegraphics[width=1\textwidth]{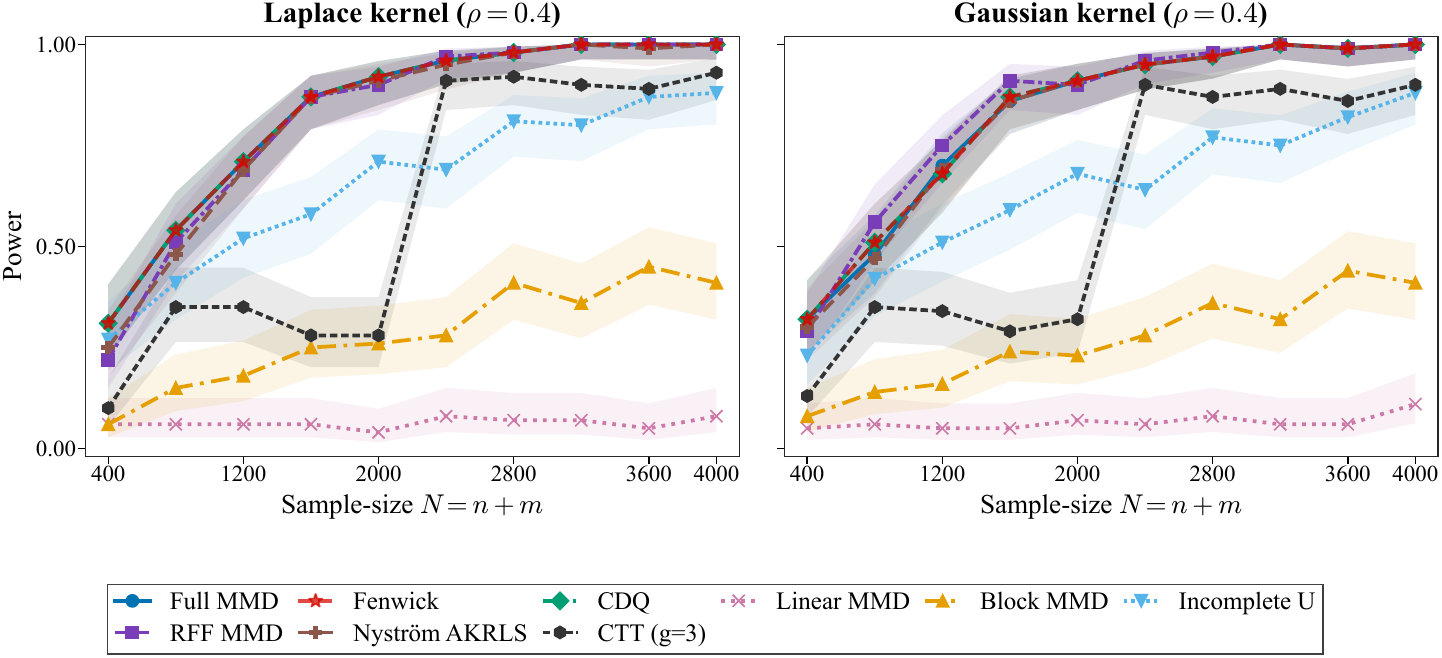}
    \caption{MMD permutation two-sample testing on MNIST after projection onto two principal components estimated from the pooled sample.}
    \label{fig:simulationMNIST}
\end{figure}
We apply PCA-MMD to test for a distributional difference between
mixtures of MNIST images with even and odd digit labels.
For pooled sample sizes $N$ ranging from $400$ to $4000$,
we draw balanced samples with $n=m=N/2$ from two mixtures: for $\rho=0.4$,
the $X$ group contains proportions $1-\rho$ and $\rho$
of even- and odd-labeled images, respectively, while
the $Y$ group contains the reversed proportions.
We retain $r=2$ principal components estimated from the pooled sample
$\mathbf X\cup\mathbf Y$, project both samples onto these components,
and apply the MMD permutation test to the resulting $r$-dimensional
data. As in the empirical PCA-MMD procedure in Section~\ref{sec:exps},
PCA is performed on the full pooled sample rather than on a separate
subsample as in Algorithm~\ref{alg:pca-mmd}.

Figure~\ref{fig:simulationMNIST} shows that the Fenwick-based test
closely matches the empirical power of Full MMD for both Laplace
and Gaussian kernels. Thus, in this experiment, the fast kernel-sum
computation introduces no noticeable additional loss of power after
dimension reduction.

\subsection{Dimension and approximation budget}

We next examine how dimension and approximation budget affect the
accuracy and power of the approximated Gaussian MMD test. This
experiment assesses the practical effect of accumulating
coordinatewise approximation errors in a product kernel. We use
balanced samples with $n=m=1024$ and dimensions
$d\in\{2,4,\ldots,20\}$. Under the null, both distributions are
$\mathcal N(0,I_d)$. Under the alternative,
\begin{align*}
P=\mathcal N(0,I_d),
\qquad
Q=\mathcal N(0.05\,\mathbf 1_d,I_d),
\end{align*}
so the mean shift affects every coordinate. We compare the AOS
approximation of the Gaussian MMD statistic with Full MMD computed
from the unapproximated Gaussian kernel matrix. We use per-coordinate
approximation budgets $R_i\in\{3,5,7\}$, with the same budget in every
coordinate. Tables~\ref{tab:additional-dimension-power}--\ref{tab:additional-dimension-pvalue}
report empirical power, relative error in the statistic, and
$p$-value error, respectively.

\begin{table}[!htbp]
    \centering
    \caption{Empirical power for the Gaussian mean-shift alternative with shift $0.05$ in every coordinate and $n=m=1024$. Column headings give the dimension $d$; $R_i$ is the approximation budget used in each coordinate.}
    \label{tab:additional-dimension-power}
    {\footnotesize
    \setlength{\tabcolsep}{3pt}
    \begin{tabular}{@{}l*{10}{r}@{}}
        \toprule
        Method & 2 & 4 & 6 & 8 & 10 & 12 & 14 & 16 & 18 & 20 \\
        \midrule
        $R_i=3$ & 0.180 & 0.360 & 0.350 & 0.600 & 0.610 & 0.720 & 0.670 & 0.770 & 0.830 & 0.810 \\
        $R_i=5$ & 0.190 & 0.360 & 0.370 & 0.600 & 0.630 & 0.750 & 0.670 & 0.760 & 0.830 & 0.830 \\
        $R_i=7$ & 0.190 & 0.360 & 0.370 & 0.600 & 0.620 & 0.750 & 0.670 & 0.760 & 0.830 & 0.830 \\
        Full MMD & 0.190 & 0.360 & 0.370 & 0.600 & 0.620 & 0.750 & 0.670 & 0.760 & 0.830 & 0.830 \\
        \bottomrule
    \end{tabular}%
    }
\end{table}

\begin{table}[!htbp]
    \centering
    \caption{Relative error of the approximated Gaussian MMD statistic compared with Full MMD in the mean-shift experiment with $n=m=1024$. Column headings give the dimension $d$.}
    \label{tab:additional-dimension-relative}
    {\footnotesize
    \setlength{\tabcolsep}{3pt}
    \begin{tabular}{@{}l*{10}{r}@{}}
        \toprule
        Method & 2 & 4 & 6 & 8 & 10 & 12 & 14 & 16 & 18 & 20 \\
        \midrule
        $R_i=3$ & 0.1552 & 0.1137 & 0.1440 & 0.1856 & 0.1876 & 0.2689 & 0.3606 & 0.4393 & 0.4906 & 0.5661 \\
        $R_i=5$ & 0.0073 & 0.0086 & 0.0118 & 0.0142 & 0.0181 & 0.0215 & 0.0267 & 0.0287 & 0.0332 & 0.0363 \\
        $R_i=7$ & 0.0012 & 0.0009 & 0.0009 & 0.0012 & 0.0008 & 0.0011 & 0.0019 & 0.0020 & 0.0022 & 0.0025 \\
        \bottomrule
    \end{tabular}%
    }
\end{table}

\begin{table}[!htbp]
    \centering
    \caption{Error in permutation $p$-values compared with the full Gaussian MMD test in the mean-shift experiment with $n=m=1024$. Column headings give the dimension $d$.}
    \label{tab:additional-dimension-pvalue}
    {\footnotesize
    \setlength{\tabcolsep}{3pt}
    \begin{tabular}{@{}l*{10}{r}@{}}
        \toprule
        Method & 2 & 4 & 6 & 8 & 10 & 12 & 14 & 16 & 18 & 20 \\
        \midrule
        $R_i=3$ & 0.0096 & 0.0092 & 0.0085 & 0.0062 & 0.0075 & 0.0049 & 0.0076 & 0.0057 & 0.0047 & 0.0041 \\
        $R_i=5$ & 0.0008 & 0.0004 & 0.0002 & 0.0004 & 0.0006 & 0.0000 & 0.0002 & 0.0005 & 0.0000 & 0.0000 \\
        $R_i=7$ & 0.0002 & 0.0000 & 0.0001 & 0.0001 & 0.0002 & 0.0000 & 0.0001 & 0.0002 & 0.0000 & 0.0000 \\
        \bottomrule
    \end{tabular}%
    }
\end{table}

Dimensional degradation is visible when the approximation budget is
small, but a modest increase in the budget substantially improves
accuracy over the tested range. At $d=20$, the relative statistic
error decreases from $0.5661$ for $R_i=3$ to $0.0363$ for $R_i=5$
and $0.0025$ for $R_i=7$. Nevertheless, even with $R_i=3$, empirical
power remains close to Full MMD: at $d=20$, the respective powers
are $0.810$ and $0.830$. With $R_i=7$, empirical power agrees with
Full MMD at every tested dimension to the precision displayed in
Table~\ref{tab:additional-dimension-power}, and the $p$-value errors
are small throughout.

A large relative error in the statistic need not translate into a
comparable discrepancy in permutation-test power or $p$-values.
For example, multiplying a kernel by a positive constant rescales
both the observed and permuted statistics by the same factor,
leaving their ordering, the permutation $p$-value, and the test
decision unchanged when the same permutations are used. This
illustrates why statistic approximation error alone need not
accurately reflect the difference between the resulting tests.
Our results provide empirical evidence that increasing the
approximation budget can mitigate dimensional degradation over
the tested range; they do not remove the worst-case exponential
dependence on $d$.

\subsection{PCA under increasing ambient dimension}

We next evaluate the power of PCA-Fenwick as the ambient dimension
increases, considering $d\in\{8,16,24,32,40\}$. Under the null,
both distributions are standard Gaussian. Under the alternatives,
$P$ remains standard Gaussian, while $Q$ has increased variance in
a subset of coordinates. PCA-Fenwick retains four principal
components in both settings. In the first setting, the alternative
increases the variance in the first three coordinates to
$\sigma^2=1.2$, so the retained dimension exceeds the signal
dimension. In the second setting, the variance increases to
$\sigma^2=1.1$ in the first eight coordinates, so the signal
dimension exceeds the number of retained components.
Tables~\ref{tab:additional-pca-variance12} and
\ref{tab:additional-pca-variance11} report empirical power for
the eight methods.

\begin{table}[!htbp]
    \centering
    \caption{Empirical power as the ambient dimension $d$ increases, with alternative variance $\sigma^2=1.2$ in the first three coordinates. PCA-Fenwick retains four principal components.}
    \label{tab:additional-pca-variance12}
    {\footnotesize
    \setlength{\tabcolsep}{5pt}
    \begin{tabular}{@{}l*{5}{r}@{}}
        \toprule
        Method & 8 & 16 & 24 & 32 & 40 \\
        \midrule
        Full MMD & 1.000 & 0.990 & 0.990 & 0.920 & 0.900 \\
        RFF MMD & 0.950 & 0.370 & 0.280 & 0.170 & 0.070 \\
        Nystr\"om AKRLS & 1.000 & 0.970 & 0.920 & 0.790 & 0.600 \\
        PCA-Fenwick & 1.000 & 1.000 & 1.000 & 0.980 & 0.970 \\
        CTT ($g=3$) & 1.000 & 0.950 & 0.950 & 0.850 & 0.730 \\
        Linear MMD & 0.060 & 0.050 & 0.080 & 0.060 & 0.120 \\
        Block MMD & 0.410 & 0.230 & 0.190 & 0.070 & 0.130 \\
        Incomplete $U$ & 0.630 & 0.330 & 0.280 & 0.250 & 0.220 \\
        \bottomrule
    \end{tabular}%
    }
\end{table}

\begin{table}[!htbp]
    \centering
    \caption{Empirical power as the ambient dimension $d$ increases, with alternative variance $\sigma^2=1.1$ in the first eight coordinates. PCA-Fenwick retains four principal components.}
    \label{tab:additional-pca-variance11}
    {\footnotesize
    \setlength{\tabcolsep}{5pt}
    \begin{tabular}{@{}l*{5}{r}@{}}
        \toprule
        Method & 8 & 16 & 24 & 32 & 40 \\
        \midrule
        Full MMD & 1.000 & 1.000 & 0.990 & 0.940 & 0.900 \\
        RFF MMD & 1.000 & 0.500 & 0.450 & 0.100 & 0.090 \\
        Nystr\"om AKRLS & 1.000 & 1.000 & 0.990 & 0.940 & 0.760 \\
        PCA-Fenwick & 1.000 & 0.920 & 0.710 & 0.570 & 0.380 \\
        CTT ($g=3$) & 1.000 & 0.980 & 0.910 & 0.860 & 0.770 \\
        Linear MMD & 0.100 & 0.070 & 0.050 & 0.030 & 0.120 \\
        Block MMD & 0.430 & 0.220 & 0.140 & 0.070 & 0.160 \\
        Incomplete $U$ & 0.860 & 0.400 & 0.250 & 0.210 & 0.220 \\
        \bottomrule
    \end{tabular}%
    }
\end{table}

In the first setting, PCA-Fenwick maintains high power throughout
the tested range, reaching $0.970$ at $d=40$, compared with $0.900$
for Full MMD. This is consistent with the retained subspace being
able to capture the low-dimensional distributional difference.
In the second setting, where four components cannot contain the
entire eight-dimensional signal subspace, the power of PCA-Fenwick
decreases more rapidly, reaching $0.380$ at $d=40$, compared with
$0.900$ for Full MMD. These results illustrate both the benefit
and the limitation of dimension reduction: its effectiveness
depends on how well the retained subspace captures the signal,
rather than on the ambient dimension alone. They do not establish
a uniform advantage of PCA-Fenwick over the competing methods.

\subsection{Gaussian-grid benchmark}

Finally, we compare the eight methods on the two-dimensional
Gaussian-grid benchmark of \citet{gretton2012optimal}.
Let $\mathcal G$ be a $3\times3$ grid with spacing $10$. The two
distributions are equally weighted mixtures with identical
component means,
\begin{align*}
P=\frac19\sum_{\mu\in\mathcal G}\mathcal N(\mu,I_2),
\qquad
Q=\frac19\sum_{\mu\in\mathcal G}\mathcal N(\mu,\Sigma),
\qquad
\Sigma=\begin{pmatrix}1&0.6\\0.6&1\end{pmatrix}.
\end{align*}
The alternative therefore changes only the local correlation
structure. We follow the bandwidth choice of the original
benchmark. Table~\ref{tab:additional-gaussian-grid} reports empirical
power for sample sizes $n=m\in\{500,1000,\ldots,4500\}$, where
these values denote the size of each sample rather than the
pooled size $N=n+m$.

\begin{table}[!htbp]
    \centering
    \caption{Empirical power on the two-dimensional Gaussian-grid benchmark. Column headings give the size of each sample, $n=m$, with pooled size $N=n+m$.}
    \label{tab:additional-gaussian-grid}
    {\footnotesize
    \setlength{\tabcolsep}{3pt}
    \begin{tabular}{@{}l*{9}{r}@{}}
        \toprule
        Method & 500 & 1000 & 1500 & 2000 & 2500 & 3000 & 3500 & 4000 & 4500 \\
        \midrule
        Full MMD & 0.230 & 0.530 & 0.470 & 0.580 & 0.620 & 0.670 & 0.610 & 0.640 & 0.760 \\
        RFF MMD & 0.090 & 0.290 & 0.250 & 0.360 & 0.450 & 0.400 & 0.390 & 0.370 & 0.500 \\
        Nystr\"om AKRLS & 0.030 & 0.220 & 0.260 & 0.410 & 0.480 & 0.450 & 0.460 & 0.440 & 0.550 \\
        Fenwick MMD & 0.250 & 0.550 & 0.480 & 0.570 & 0.640 & 0.670 & 0.620 & 0.650 & 0.760 \\
        CTT ($g=3$) & 0.136 & 0.145 & 0.422 & 0.516 & 0.513 & 0.490 & 0.445 & 0.393 & 0.660 \\
        Linear MMD & 0.040 & 0.080 & 0.060 & 0.070 & 0.070 & 0.040 & 0.070 & 0.070 & 0.140 \\
        Block MMD & 0.070 & 0.120 & 0.100 & 0.250 & 0.200 & 0.270 & 0.280 & 0.300 & 0.400 \\
        Incomplete $U$ & 0.160 & 0.370 & 0.290 & 0.400 & 0.480 & 0.420 & 0.360 & 0.430 & 0.540 \\
        \bottomrule
    \end{tabular}%
    }
\end{table}

Fenwick MMD closely tracks Full MMD throughout the benchmark,
whereas the RFF and Nystr\"om configurations used here exhibit a
power gap. For example, at $n=m=4500$, both Fenwick MMD and Full
MMD attain empirical power $0.760$, compared with $0.500$ for RFF
MMD and $0.550$ for Nystr\"om AKRLS.

These results illustrate the complementary strengths of the
approximation strategies. Nystr\"om may lose power when the
landmark budget is too small relative to the effective dimension,
while RFF may lose power when too few features are used to capture
the relevant spectrum. In contrast, our method computes the exact
statistic for OS kernels and provides deterministic
approximation-error control through $\delta$ for AOS kernels.
However, Nystr\"om and RFF apply to a broader class of kernels
and can be better suited to high-dimensional settings, where our
algorithm may be computationally expensive. Thus, the comparison
illustrates our method's ability to remain close to Full MMD in
this low-dimensional setting, rather than a uniform ordering of
the methods across approximation budgets and distributions.

\end{document}